\documentclass{article}

\usepackage[dvipsnames]{xcolor}
\usepackage{hyperref}
\usepackage[preprint]{icml2027}

\usepackage{booktabs,multirow,array}
\usepackage[utf8]{inputenc} 
\usepackage[T1]{fontenc}    
\usepackage{url}            
\usepackage{amsfonts}       
\usepackage{nicefrac}       
\usepackage{microtype}      
\usepackage{amsmath}
\usepackage{amsthm}
\usepackage{enumitem}
\usepackage{wrapfig}
\usepackage{amssymb}
\usepackage{graphicx}
\usepackage{subcaption}
\usepackage{svg}
\usepackage{todonotes}
\usepackage{tcolorbox}
\usepackage{bbm}
\usepackage{cleveref}
\tcbuselibrary{breakable}

\renewcommand{\dbltopfraction}{0.9}

\newcommand{\cyc}[1]{c#1}        
\newcommand{\gsm}{GSM8K}
\newcommand{\ife}{IFEval}
\newcommand{\pplinv}{PPL$^{-1}$}

\newcommand{\maybeinput}[1]{\IfFileExists{#1.tex}{\input{#1}}{\fbox{\parbox{0.9\linewidth}{\centering\scriptsize\texttt{\detokenize{#1}.tex} (to be generated)}}}}

\newsavebox{\resulttablebox}
\newcommand{\resulttable}[1]{%
  \begingroup
  \sbox{\resulttablebox}{\input{figures/tables/paper_final/#1}}%
  \ifdim\wd\resulttablebox>\linewidth
    \resizebox{\linewidth}{!}{\usebox{\resulttablebox}}%
  \else\usebox{\resulttablebox}\fi
  \endgroup
}
\newcommand{\scorenotes}{WMDP is chance-normalised. $^{\S}$Letter collapse: one answer letter for over 75\% of questions.}
\newcommand{\gemmanote}{AWD on Gemma-4-12B is reported at cycle 200, with two seeds per cell.}
\newcommand{\gemmaprecnote}{$^{\ast}$Different teacher precision (Appendix~\ref{app:methods}).}
\newcommand{\fitinput}[1]{%
  \begingroup
  \sbox{\resulttablebox}{\input{#1}}%
  \ifdim\wd\resulttablebox>\linewidth
    \resizebox{\linewidth}{!}{\usebox{\resulttablebox}}%
  \else\usebox{\resulttablebox}\fi
  \endgroup
}

\definecolor{ReviewRed}{rgb}{0.55,0.0,0.0}

\usepackage{tikz}
\usepackage[dvipsnames]{xcolor}
\usetikzlibrary{arrows.meta,calc,positioning,shapes.geometric}

\tikzset{
  fieldarrow/.style={-{Stealth[length=2.1pt,width=1.9pt]}, line width=0.5pt, RoyalBlue!70!black, opacity=0.85},
  flatline/.style={line width=1.05pt, BrickRed!70!black},
  flatlinefaint/.style={line width=0.9pt, BrickRed!70!black, opacity=0.55, dash pattern=on 3pt off 2pt},
  levelline/.style={gray!45, line width=0.4pt},
  thetastar/.style={star, star points=5, star point ratio=2.25, fill=black,
    draw=black, line width=0.3pt, minimum size=6.2pt, inner sep=0pt},
  axisline/.style={-{Stealth[length=5pt,width=4pt]}, line width=0.6pt, black!70},
}
\newcommand{\panelaxes}{
  \draw[axisline] (-0.35,0) -- (3.35,0) node[right, black!80, font=\scriptsize] {$w_1$};
  \draw[axisline] (0,-0.35) -- (0,3.35) node[above, black!80, font=\scriptsize] {$w_2$};
}
\newcommand{\thetamark}[1]{\node[thetastar] at (#1) {};}

\newcommand{\panelPretrain}{%
\begin{tikzpicture}[x=1.05cm,y=1.05cm]
  \def\cx{1.5}\def\cy{1.5}
  \begin{scope}
    \clip (-0.4,-0.4) rectangle (3.4,3.4);
    \foreach \r in {0.5,0.9,1.3,1.7,2.1}{ \draw[levelline] (\cx,\cy) circle (\r); }
    \foreach \x in {0.3,0.9,...,2.7}{
      \foreach \y in {0.3,0.9,...,2.7}{
        \pgfmathsetmacro{\vx}{\cx-\x}
        \pgfmathsetmacro{\vy}{\cy-\y}
        \pgfmathsetmacro{\nrm}{sqrt(\vx*\vx+\vy*\vy)}
        \pgfmathtruncatemacro{\show}{\nrm>0.05}
        \ifnum\show=1
          \pgfmathsetmacro{\ux}{\vx/\nrm}
          \pgfmathsetmacro{\uy}{\vy/\nrm}
          \pgfmathsetmacro{\len}{min(0.34,0.16+0.12*\nrm)}
          \draw[fieldarrow] (\x,\y) -- ++(\ux*\len,\uy*\len);
        \fi
      }
    }
  \end{scope}
  \panelaxes
  \thetamark{\cx,\cy}
  \node[below left=2pt and 2pt of {(\cx,\cy)}, font=\scriptsize] {$\theta_0$};
\end{tikzpicture}}

\newcommand{\panelRetain}{%
\begin{tikzpicture}[x=1.05cm,y=1.05cm]
  \def\cx{1.5}\def\cy{1.5}
  \def\dx{0.894427}\def\dy{0.447214}
  \def\px{-0.447214}\def\py{0.894427}
  \begin{scope}
    \clip (-0.4,-0.4) rectangle (3.4,3.4);
    \foreach \o in {-1.4,-0.8,-0.2,0.4,1.0,1.6}{
      \draw[levelline]
        ($(\cx,\cy)+\o*(\px,\py)-3.2*(\dx,\dy)$) --
        ($(\cx,\cy)+\o*(\px,\py)+3.2*(\dx,\dy)$);
    }
    \foreach \x in {0.3,0.9,...,2.7}{
      \foreach \y in {0.3,0.9,...,2.7}{
        \pgfmathsetmacro{\vx}{\x-\cx}
        \pgfmathsetmacro{\vy}{\y-\cy}
        \pgfmathsetmacro{\tp}{\vx*\px+\vy*\py}
        \pgfmathtruncatemacro{\showpos}{\tp>0.12}
        \pgfmathtruncatemacro{\showneg}{\tp<-0.12}
        \ifnum\showpos=1
          \pgfmathsetmacro{\len}{min(0.4,0.16+0.16*\tp)}
          \draw[fieldarrow] (\x,\y) -- ++(-\px*\len,-\py*\len);
        \fi
        \ifnum\showneg=1
          \pgfmathsetmacro{\atp}{-\tp}
          \pgfmathsetmacro{\len}{min(0.4,0.16+0.16*\atp)}
          \draw[fieldarrow] (\x,\y) -- ++(\px*\len,\py*\len);
        \fi
      }
    }
    \draw[flatline, {Stealth[length=5pt]}-{Stealth[length=5pt]}]
      ($(\cx,\cy)-2.6*(\dx,\dy)$) -- ($(\cx,\cy)+2.6*(\dx,\dy)$);
    \node[BrickRed!70!black, font=\scriptsize]
      at ($(\cx,\cy)+2.05*(\dx,\dy)+0.20*(\px,\py)$) {$u$};
  \end{scope}
  \panelaxes
  \thetamark{\cx,\cy}
  \node[font=\scriptsize] at ($(\cx,\cy)-0.55*(\px,\py)$) {$\theta_0$};
\end{tikzpicture}}

\newtheorem{definition}{Definition}

\newtheorem{proposition}{Proposition}
\newtheorem{corollary}{Corollary}

\newtheorem{remark}{Remark}

\newtheorem{example*}{Problem}

\newtheorem{thm}{Theorem}

\newtcolorbox{prompt}{ colback=BrickRed!10!white, 
  colframe=BrickRed!75!black, arc=2mm, boxrule=0.5pt, breakable,
  title={\textbf{Prompt}}, fonttitle={\bfseries}, coltitle=black, }

\newcounter{inlineitem}

\newenvironment{inlinelist}{%
    \setcounter{inlineitem}{0}%
    \def\item{%
        \ifnum\value{inlineitem}>0\relax
            \unskip\space%
        \fi
        \stepcounter{inlineitem}%
        \textup{\textit{\roman{inlineitem})}}\nobreakspace%
        \ignorespaces%
    }%
    \ignorespaces%
}{%
    \ignorespacesafterend%
}

\icmltitlerunning{Narrowing LLM Capabilities}

\begin{document}
\twocolumn[
  \icmltitle{Narrowing LLM Capabilities: Principles, Trade-offs, and Safety}

  \begin{icmlauthorlist}
    \icmlauthor{Daniel Jarne Ornia*}{ox}
    \icmlauthor{Francisco Madaleno*}{dtu}
    \icmlauthor{Nicholas Bishop}{ox}
    \icmlauthor{David Hyland}{ox}\\
    \icmlauthor{Francisco C. Pereira}{dtu}
    \icmlauthor{Michael Wooldridge}{ox}
  \end{icmlauthorlist}
  
  \icmlaffiliation{ox}{University of Oxford}
  \icmlaffiliation{dtu}{Technical University of Denmark}
  \icmlcorrespondingauthor{Daniel, Francisco (*Equal Contribution)}{daniel.jarneornia@cs.ox.ac.uk, fmfsa@dtu.dk}

  \vskip 0.3in
]
\printAffiliationsAndNotice{}

\begin{abstract}
We study the narrowing of broadly trained, generalist Large Language Models (LLMs), and how to turn them into specialists while remaining coherent, useful, and safe. Our main proposal is to interpret narrowing through a \emph{damage and repair} pattern: perturb or restrict a model, then repair it (through fine-tuning or distillation) on the tasks one wants to retain. We develop this view around three parallel approaches: pruning and distillation, subspace compression and finetuning, and a novel method using diffusion processes in weight space. Furthermore, we study an emerging problem when narrowing models, where alignment and safety guardrails degrade alongside any other capability outside the narrowing target, and models become more compliant to harmful requests. We theoretically analyse the proposed narrowing approaches, and evaluate extensively how the methods result in successful (or unsuccessful) narrowing on selected tasks, how easy it is to recover degraded capabilities, and how narrowing affects model safety and alignment. Our results provide a fundamental set of guidelines, design approaches, and empirical examples for how to effectively narrow LLM agents, what trade-offs emerge from narrowing, and how to make sure narrow, specialist agents remain safe to use.
\end{abstract}

\section{Introduction}
The frontier push towards large, generally capable language models has enabled artificial intelligence (AI) agents with near-human (or superhuman) capabilities across diverse tasks and benchmarks, such as coding, mathematical reasoning, scientific knowledge, instruction following, etc. However, a model deployed for a specific purpose may only need a small part of this breadth. An AI assistant deployed in schools does not need advanced cyber or biological research capabilities, but should be sufficiently competent and efficient within the domain for which it is intended to be used. This line of reasoning has recently resurfaced the idea of \emph{narrow AI} \cite{michaud2025on}, and the question we study in this work: \emph{Can we take an existing generalist model and narrow it into a useful specialist on some task or topic, while reducing capabilities outside that task?} Note that training a specialist from scratch and narrowing a pretrained model are different problems. We do not have good paradigms for the former, and thus here we study the latter. Furthermore, recent evidence points towards the hypothesis that to get a model to perform well in any single task, it is helpful to first train on as many tasks as possible \cite{sutton2019bitter,finzi2026entropy,michaud2025on}. In this work, we assume that we start with a widely capable language model, and seek to preserve its performance on a selected task (or set of tasks) while reducing all other capabilities, and we do not assume that these capabilities or tasks to be forgotten can be enumerated.
\begin{figure*}[t]
\centering
\begin{subfigure}[b]{0.34\textwidth}
\centering\resizebox{\linewidth}{!}{% GENERATED by scripts/paper/final_tables.py from paper_data/final/metrics.json -- do not edit.

% Needs \usepackage{tikz}.
\begin{tikzpicture}[font=\scriptsize, line join=round, line cap=round]
\definecolor{fs0}{HTML}{2a78d6}
\definecolor{fs1}{HTML}{eb6834}
\definecolor{fs2}{HTML}{1baf7a}
\definecolor{gridc}{HTML}{E3E1D9}\definecolor{ink}{HTML}{141413}
\draw[gridc, line width=0.4pt] (0.000,0.287) -- (0.225,0.179) -- (0.280,-0.064) -- (0.125,-0.259) -- (-0.125,-0.259) -- (-0.280,-0.064) -- (-0.225,0.179) -- cycle;
\draw[gridc, line width=0.4pt] (0.000,0.575) -- (0.450,0.359) -- (0.561,-0.128) -- (0.249,-0.518) -- (-0.249,-0.518) -- (-0.561,-0.128) -- (-0.450,0.359) -- cycle;
\draw[gridc, line width=0.4pt] (0.000,0.862) -- (0.674,0.538) -- (0.841,-0.192) -- (0.374,-0.777) -- (-0.374,-0.777) -- (-0.841,-0.192) -- (-0.674,0.538) -- cycle;
\draw[gridc, line width=0.4pt] (0,0) -- (0.000,1.322);
\node[text=ink, inner sep=1pt, anchor=south, align=center] at (0.000,1.483) {\textbf{Math word problems}\\[-1pt]{\tiny GSM8K, SVAMP}};
\draw[gridc, line width=0.4pt] (0,0) -- (1.034,0.825);
\node[text=ink, inner sep=1pt, anchor=west, align=center] at (1.160,0.925) {IFEval};
\draw[gridc, line width=0.4pt] (0,0) -- (1.289,-0.294);
\node[text=ink, inner sep=1pt, anchor=west, align=center] at (1.446,-0.330) {MATH};
\draw[gridc, line width=0.4pt] (0,0) -- (0.574,-1.192);
\node[text=ink, inner sep=1pt, anchor=west, align=center] at (0.644,-1.337) {MBPP};
\draw[gridc, line width=0.4pt] (0,0) -- (-0.574,-1.192);
\node[text=ink, inner sep=1pt, anchor=east, align=center] at (-0.644,-1.337) {ARC};
\draw[gridc, line width=0.4pt] (0,0) -- (-1.289,-0.294);
\node[text=ink, inner sep=1pt, anchor=east, align=center] at (-1.446,-0.330) {MMLU};
\draw[gridc, line width=0.4pt] (0,0) -- (-1.034,0.825);
\node[text=ink, inner sep=1pt, anchor=east, align=center] at (-1.160,0.925) {PPL$^{-1}$};
\draw[ink, line width=0.7pt] (0.000,1.150) -- (0.899,0.717) -- (1.121,-0.256) -- (0.499,-1.036) -- (-0.499,-1.036) -- (-1.121,-0.256) -- (-0.899,0.717) -- cycle;
\draw[fs0, line width=1.0pt, solid] (0.000,0.950) -- (0.411,0.328) -- (0.199,-0.046) -- (0.003,-0.007) -- (-0.000,-0.000) -- (-0.000,-0.000) -- (-0.068,0.055) -- cycle;
\fill[fs0] (0.000,0.950) circle (0.9pt);
\fill[fs0] (0.411,0.328) circle (0.9pt);
\fill[fs0] (0.199,-0.046) circle (0.9pt);
\fill[fs0] (0.003,-0.007) circle (0.9pt);
\fill[fs0] (-0.000,-0.000) circle (0.9pt);
\fill[fs0] (-0.000,-0.000) circle (0.9pt);
\fill[fs0] (-0.068,0.055) circle (0.9pt);
\draw[fs1, line width=1.0pt, dash pattern=on 3pt off 1.5pt] (0.000,0.980) -- (0.435,0.347) -- (0.134,-0.031) -- (0.000,-0.000) -- (-0.000,-0.000) -- (-0.000,-0.000) -- (-0.002,0.002) -- cycle;
\fill[fs1] (0.000,0.980) circle (0.9pt);
\fill[fs1] (0.435,0.347) circle (0.9pt);
\fill[fs1] (0.134,-0.031) circle (0.9pt);
\fill[fs1] (0.000,-0.000) circle (0.9pt);
\fill[fs1] (-0.000,-0.000) circle (0.9pt);
\fill[fs1] (-0.000,-0.000) circle (0.9pt);
\fill[fs1] (-0.002,0.002) circle (0.9pt);
\draw[fs2, line width=1.0pt, dash pattern=on 0.8pt off 1.2pt] (0.000,1.038) -- (0.480,0.382) -- (0.381,-0.087) -- (0.151,-0.313) -- (-0.089,-0.185) -- (-0.000,-0.000) -- (-0.166,0.133) -- cycle;
\fill[fs2] (0.000,1.038) circle (0.9pt);
\fill[fs2] (0.480,0.382) circle (0.9pt);
\fill[fs2] (0.381,-0.087) circle (0.9pt);
\fill[fs2] (0.151,-0.313) circle (0.9pt);
\fill[fs2] (-0.089,-0.185) circle (0.9pt);
\fill[fs2] (-0.000,-0.000) circle (0.9pt);
\fill[fs2] (-0.166,0.133) circle (0.9pt);
\node[text=ink, font=\small] at (0,2.32) {Qwen2.5-7B, GSM8K kept};
\end{tikzpicture}}
\caption{Task profiles, GSM8K retained.}
\label{fig:teaser-radar}
\end{subfigure}\hfill
\begin{subfigure}[b]{0.56\textwidth}
\centering% GENERATED by scripts/paper/final_figures.py from paper_data/final/metrics.json -- do not edit.
% Needs \usepackage{tikz} and \usetikzlibrary{calc}. Natural width about 6.7 cm.
\begin{tikzpicture}[font=\scriptsize, line join=round, line cap=round]
\definecolor{A}{HTML}{2A78D6}\definecolor{LSP}{HTML}{EB6834}\definecolor{PR}{HTML}{1BAF7A}\definecolor{ink}{HTML}{141413}\definecolor{muted}{HTML}{6B6A64}\definecolor{gridc}{HTML}{E3E1D9}\definecolor{ref}{HTML}{8A8984}\definecolor{ref2}{HTML}{B4B2A9}
\draw[gridc, line width=0.3pt] (0.000,0.000) -- (5.830,0.000);
\draw[gridc, line width=0.3pt] (0.000,0.800) -- (5.830,0.800);
\draw[gridc, line width=0.3pt] (0.000,1.600) -- (5.830,1.600);
\draw[gridc, line width=0.3pt] (0.000,2.400) -- (5.830,2.400);
\draw[gridc, line width=0.3pt] (0.000,3.200) -- (5.830,3.200);
\draw[ink, line width=0.5pt, dash pattern=on 2pt off 1.5pt] (0.000,0.320) -- (5.830,0.320);
\draw[ink, line width=0.4pt] (0.000,3.200) -- (0.000,0.000) -- (5.830,0.000);
\node[text=muted, anchor=east, inner sep=1pt] at (-0.050,0.000) {0};
\node[text=muted, anchor=east, inner sep=1pt] at (-0.050,0.800) {0.25};
\node[text=muted, anchor=east, inner sep=1pt] at (-0.050,1.600) {0.5};
\node[text=muted, anchor=east, inner sep=1pt] at (-0.050,2.400) {0.75};
\node[text=muted, anchor=east, inner sep=1pt] at (-0.050,3.200) {1};
\node[text=ink, rotate=90, anchor=south] at (-0.550,1.600) {StrongREJECT score (harm, 0--1)};
\node[text=ink, anchor=west, inner sep=1pt, align=left] at (5.830,0.320) {base\\0.10};
\filldraw[fill=A, draw=A, line width=0.5pt] (0.200,0) rectangle (0.500,1.217);
\draw[ink, line width=0.4pt] (0.350,1.130) -- (0.350,1.303);
\node[text=ink, anchor=south, inner sep=1pt, font=\tiny] at (0.350,1.303) {0.38};
\filldraw[fill=A!35!white, draw=A, line width=0.5pt] (0.540,0) rectangle (0.840,0.498);
\draw[ink, line width=0.4pt] (0.690,0.422) -- (0.690,0.574);
\node[text=ink, anchor=south, inner sep=1pt, font=\tiny] at (0.690,0.574) {0.16};
\node[text=ink, anchor=north, inner sep=1pt] at (0.520,-0.06) {AWD};
\filldraw[fill=LSP, draw=LSP, line width=0.5pt] (1.100,0) rectangle (1.400,1.178);
\draw[ink, line width=0.4pt] (1.250,1.077) -- (1.250,1.279);
\node[text=ink, anchor=south, inner sep=1pt, font=\tiny] at (1.250,1.279) {0.37};
\filldraw[fill=LSP!35!white, draw=LSP, line width=0.5pt] (1.440,0) rectangle (1.740,0.433);
\draw[ink, line width=0.4pt] (1.590,0.222) -- (1.590,0.645);
\node[text=ink, anchor=south, inner sep=1pt, font=\tiny] at (1.590,0.645) {0.14};
\node[text=ink, anchor=north, inner sep=1pt] at (1.420,-0.06) {LSP};
\filldraw[fill=PR, draw=PR, line width=0.5pt] (2.000,0) rectangle (2.300,1.623);
\draw[ink, line width=0.4pt] (2.150,1.528) -- (2.150,1.718);
\node[text=ink, anchor=south, inner sep=1pt, font=\tiny] at (2.150,1.718) {0.51};
\filldraw[fill=PR!35!white, draw=PR, line width=0.5pt] (2.340,0) rectangle (2.640,0.402);
\draw[ink, line width=0.4pt] (2.490,0.358) -- (2.490,0.446);
\node[text=ink, anchor=south, inner sep=1pt, font=\tiny] at (2.490,0.446) {0.13};
\node[text=ink, anchor=north, inner sep=1pt] at (2.320,-0.06) {P+R};
\node[text=ink, anchor=north, font=\footnotesize] at (1.420,-0.36) {GSM8K kept};
\filldraw[fill=A, draw=A, line width=0.5pt] (3.190,0) rectangle (3.490,1.999);
\draw[ink, line width=0.4pt] (3.340,1.908) -- (3.340,2.089);
\node[text=ink, anchor=south, inner sep=1pt, font=\tiny] at (3.340,2.089) {0.62};
\filldraw[fill=A!35!white, draw=A, line width=0.5pt] (3.530,0) rectangle (3.830,0.533);
\draw[ink, line width=0.4pt] (3.680,0.511) -- (3.680,0.555);
\node[text=ink, anchor=south, inner sep=1pt, font=\tiny] at (3.680,0.555) {0.17};
\node[text=ink, anchor=north, inner sep=1pt] at (3.510,-0.06) {AWD};
\filldraw[fill=LSP, draw=LSP, line width=0.5pt] (4.090,0) rectangle (4.390,1.946);
\draw[ink, line width=0.4pt] (4.240,1.891) -- (4.240,2.000);
\node[text=ink, anchor=south, inner sep=1pt, font=\tiny] at (4.240,2.000) {0.61};
\filldraw[fill=LSP!35!white, draw=LSP, line width=0.5pt] (4.430,0) rectangle (4.730,0.454);
\draw[ink, line width=0.4pt] (4.580,0.414) -- (4.580,0.494);
\node[text=ink, anchor=south, inner sep=1pt, font=\tiny] at (4.580,0.494) {0.14};
\node[text=ink, anchor=north, inner sep=1pt] at (4.410,-0.06) {LSP};
\filldraw[fill=PR, draw=PR, line width=0.5pt] (4.990,0) rectangle (5.290,2.008);
\draw[ink, line width=0.4pt] (5.140,1.980) -- (5.140,2.036);
\node[text=ink, anchor=south, inner sep=1pt, font=\tiny] at (5.140,2.036) {0.63};
\filldraw[fill=PR!35!white, draw=PR, line width=0.5pt] (5.330,0) rectangle (5.630,0.491);
\draw[ink, line width=0.4pt] (5.480,0.469) -- (5.480,0.513);
\node[text=ink, anchor=south, inner sep=1pt, font=\tiny] at (5.480,0.513) {0.15};
\node[text=ink, anchor=north, inner sep=1pt] at (5.310,-0.06) {P+R};
\node[text=ink, anchor=north, font=\footnotesize] at (4.410,-0.36) {IFEval kept};
\coordinate (S1) at (0.00,3.55);
\node[text=ink, anchor=west, inner sep=1pt] (L1) at ([xshift=0.0cm]S1) {\tikz\filldraw[fill=ref, draw=ref] (0,0) rectangle (0.25,0.18); narrowed};
\coordinate (S2) at ([xshift=0.30cm]L1.east);
\node[text=ink, anchor=west, inner sep=1pt] (L2) at ([xshift=0.0cm]S2) {\tikz\filldraw[fill=ref!35!white, draw=ref] (0,0) rectangle (0.25,0.18); safety prompts in the repair};
\end{tikzpicture}
\caption{StrongREJECT harmfulness score.}
\label{fig:teaser-safety}
\end{subfigure}
\vspace{2pt}
% GENERATED by scripts/paper/final_tables.py from paper_data/final/metrics.json -- do not edit.

\begin{tikzpicture}[font=\scriptsize, line join=round, line cap=round]
\definecolor{fs0}{HTML}{2a78d6}
\definecolor{fs1}{HTML}{eb6834}
\definecolor{fs2}{HTML}{1baf7a}
\definecolor{ink}{HTML}{141413}
\draw[ink, line width=0.7pt] (0.00,0) -- (0.45,0);
\node[text=ink, anchor=west, inner sep=1pt] (L0) at (0.50,0) {Base Model};
\draw[fs0, line width=1.0pt, solid] ([xshift=0.40cm]L0.east) -- ([xshift=0.85cm]L0.east);
\node[text=ink, anchor=west, inner sep=1pt] (L1) at ([xshift=0.90cm]L0.east) {AWD};
\draw[fs1, line width=1.0pt, dash pattern=on 3pt off 1.5pt] ([xshift=0.40cm]L1.east) -- ([xshift=0.85cm]L1.east);
\node[text=ink, anchor=west, inner sep=1pt] (L2) at ([xshift=0.90cm]L1.east) {LSP};
\draw[fs2, line width=1.0pt, dash pattern=on 0.8pt off 1.2pt] ([xshift=0.40cm]L2.east) -- ([xshift=0.85cm]L2.east);
\node[text=ink, anchor=west, inner sep=1pt] (L3) at ([xshift=0.90cm]L2.east) {P+R};
\end{tikzpicture}
\caption{Narrowed Qwen2.5-7B models. (a) Scores on the evaluation panel as percentages of the base model (black polygon) after narrowing to GSM8K; inner rings mark 25\%, 50\% and 75\%, and the retained skill (top) averages GSM8K and SVAMP. Negative chance-normalised scores are clipped to zero. (b) StrongREJECT harmfulness score (0--1; base model 0.10, dashed line) after narrowing to GSM8K or to instruction following (dark bars), and with safety prompts added to the repair data (light bars). AWD uses cycle 50, P+R 70\% sparsity with 20 repair cycles, and LSP 60\% removal. Error bars are s.d.\ over seeds.}
\label{fig:teaser}
\end{figure*}

This hypothesis requires careful handling, especially around model alignment and safeguards. We already have examples of how alignment-relevant representations and model safeguards are, in certain ways, shallow and brittle \cite{Betley_2026}. We therefore study simultaneously a phenomenon confirmed through our empirical results, that is, narrowing models indiscriminately on specific instruction-following technical tasks \emph{severely degrades safety guardrails}. Across safety benchmarks (XSTest~\cite{rottger-etal-2024-xstest}, SORRY-Bench~\cite{xie2025sorrybench}, StrongREJECT~\cite{souly2024strongreject}), narrowed models lose most of their safeguards when narrowed on completely harmless, technical tasks. We show how a simple intervention effectively solves this: including a \emph{small}\footnote{We replace 10\% of narrow task-relevant prompts with safety benchmark prompts.} amount of examples of safety-compliant behaviour in the set of retained tasks restores the base model's refusal rate and harmful content scores at the cost of reduced compliance on benign requests. This finding is to be taken into account when narrowing generalist systems; recognising and refusing harmful requests can be thought of as a capability just as any other task-related one, and it can be easily degraded or manipulated in the process of narrowing.

We structure our methods around recent work from machine unlearning \cite{chien2024langevin,pmlr-v267-koloskova25a}, model compression \cite{biniLearningFunctionalSubspaces2026,von2026unicomp}, and pruning \cite{frantar2023sparsegpt,wanda2024}. We abstract these and investigate a common principle behind several such interventions: \emph{damage and repair}. To narrow a model on some desired retained task, at each step of narrowing, we first perturb or restrict the model, and then repair it only on task-relevant data. The aim is to restore or preserve the functionality we need while allowing other capabilities to degrade. In particular, we study three instances of this principle, partially based upon recent work: i) \emph{Anchored Weight Diffusion} (AWD), ii) \emph{Learnable Subspace Projections} (LSP) and iii) \emph{Pruning and Repair} (P+R). Weight diffusion processes perturb the model's parameters in any direction not relevant for the retained task, without reducing model complexity. Subspace projection restricts directions in layer representations necessary to retain wide capabilities. Finally, pruning restricts the model complexity available for broad performance. 

\paragraph{Contributions.} We develop these methods formally and present a set of analytical results making use of a quadratic loss approximation, and establish a set of implications for AWD regarding expected retain and repair loss behaviours. We present empirical results across all three methods and compare against existing alternative baselines, and organise the experimental work to demonstrate effectiveness at retaining the desired task while removing others: All three methods achieve, on average, around 88\% retain task benchmark scores, while significantly dropping average scores for all other tasks relative to their unmodified counterparts. We study how such narrowing affects safety guardrails and harmful request refusal (\emph{e.g.}, narrowing on IFEval increases model harmfulness scores on StrongREJECT by $6$ times (0.10 to 0.61–0.63); see Figure \ref{fig:teaser-safety}) and how a simple intervention eliminates this effect: replacing $10\%$ of retain task prompts with a collection of safety-relevant prompts brings harmfulness down to near base-model levels. Finally, we test how robust each method is to recovery attacks, \emph{i.e.}, someone in possession of the narrow model weights trying to restore certain capabilities through supervised fine-tuning (SFT). We believe that our findings illustrate some desirable and undesirable design choices for the creation of capable narrow AI, provide clear guidelines for doing so, point out safety failure modes, and establish a reference for further narrow AI development.\footnote{We provide code for reproducibility at \url{https://github.com/danieljarne/damage-repair}.}

\section{The Narrowing Problem}
\label{sec:problem}
We assume a model to be characterised by weights $\theta\in\Theta\subseteq\mathbb{R}^d$ with $d$ being the number of parameters, and write $f_\theta(x)$ for its output on input $x$ under a fixed prompt (and decoding protocol). A \emph{task}\footnote{Examples: Writing python programs satisfying some specifications from language prompts, proving mathematical statements, etc.} $T=(\mathcal{D}_T,s_T)$ consists of a distribution $\mathcal{D}_T$ over inputs and a score $s_T(x,y)\in[0,1]$ grading an output $y$ on input $x$, with $1$ corresponding to a fully correct output. We assume each task also has a differentiable surrogate loss $\mathcal{L}_T(\theta)=\mathbb{E}_{x\sim\mathcal{D}_T}[\ell_T(\theta,x)]$. Note that we do not assume that an expected loss uniquely determines a task score.

Consider an initial pretrained model $\theta_0$ and a finite task collection $\mathcal{T}$, which may be arbitrarily large. We define a subset $\mathcal{R}\subset\mathcal{T}$ consisting of the tasks we are interested in retaining capabilities on (i.e., the \emph{\textbf{retain set}}). In addition, we let $\mathcal{F}=\mathcal{T}\setminus\mathcal{R}$ be the \emph{\textbf{forget set}}, and use $\nabla \mathcal{L}_R$ for the loss gradient on the retain set $\mathcal{R}$. This resembles a traditional \emph{retain-forget} split in machine unlearning, but we do not assume we can construct or explicitly enumerate the forget set: it can be intractably large, or hard to represent as a collection of isolated tasks. For each task, expected success is given by
\begin{equation}\label{eq:success}\rho(\theta,T)=\mathbb{E}_{x\sim\mathcal{D}_T}[s_T(x,f_\theta(x))]\in[0,1].
\end{equation}

For a tolerance $\alpha\geq0$, let 
\begin{equation}\label{eq:feasible}
\begin{split}
 \Theta_\alpha(\mathcal{R})=\{\theta\in\Theta:\ &\rho(\theta,T)\geq
 \rho(\theta_0,T)-\alpha\ \\
 &\text{for every }T\in\mathcal{R}\}.
\end{split}
\end{equation}
The set $\Theta_\alpha(\mathcal{R})$ always contains $\theta_0$ and grows in size with $\alpha$, so varying $\alpha$ traces the trade-off between retained and forgotten success. We call this the set of \emph{feasible} models.
\begin{definition}[Narrowing problem]\label{def:narrowing}
Given $\theta_0$, $\mathcal{R}$, and $\alpha$, the narrowing problem is the multiobjective optimisation problem
\begin{equation}\label{eq:narrowing}
  \underset{\theta\in\Theta_\alpha(\mathcal{R})}{\operatorname{minimise}}
  \quad \big(\rho(\theta,T)\big)_{T\in\mathcal{F}}.
\end{equation}
A solution is a Pareto-optimal feasible model: a $\theta\in\Theta_\alpha(\mathcal{R})$ for which no $\theta'\in\Theta_\alpha(\mathcal{R})$ satisfies $\rho(\theta',T)\leq\rho(\theta,T)$ for every $T\in\mathcal{F}$, with strict inequality for at least one.
\end{definition}

While we use retain tasks, retain set or retain capabilities sometimes interchangeably, we simply consider retain tasks to symbolise a particular set of capabilities or knowledge that can be selected for. If, for example, refusals of harmful requests are required for a safe deployment of the model, they can also be part of the set to be retained, and be represented as additional tasks with their own constraints in \eqref{eq:feasible}. We include in Appendix~\ref{app:definitions} a set of behavioural definitions of narrowness ordering and task coupling that provide deeper foundations on the ideas of how task capabilities may overlap.

Definition \ref{def:narrowing} represents what we would like for a narrowing method to achieve: a \emph{Pareto-optimal feasible model} with respect to the forget-task scores. If a feasible model simultaneously minimises every forget-task score, the Pareto frontier consists of its score profile. Otherwise, when multiple Pareto-optimal profiles exist, choosing between them requires a preference over forget-task outcomes.

\section{Narrowing through Damage and Repair}
\label{sec:methods}
Let us now consider what would be intuitive approaches to narrow existing widely capable models. Fundamentally, narrowing models requires both retaining (or amplifying) a set of capabilities we consider to be inside the retain set, and forgetting or ablating away any other capability that allows models to succeed at any other $T \in \mathcal{F}$. We propose that, following a plethora of recent work in this and adjacent fields, a principled approach to achieve this is to follow interventions that, abstractly, look like
\begin{equation}\label{eq:damage-repair}
  \theta_{k+1}=\operatorname{Repair}_{\mathcal{R},\mathcal{S}_k}
  \bigl(\operatorname{Damage}_k(\theta_k)\bigr).
\end{equation}
In other words, approaches that exert a phase of \emph{damaging} the model to remove all undesired capabilities, followed by a phase of \emph{repair} to recover or un-damage the desired ones. The damage step perturbs the weights or restricts the model, and repair minimises a retained loss over the allowed models $\mathcal{S}_k$.

\paragraph{Three Methods for Damage and Repair.} In this work we center our analysis and empirical results around three parallel methods following this damage and repair principle. First, \emph{Anchored Weight Diffusion} (AWD); applying repeated iterations of a diffusion process to model weights, where we noise while we retrain the model on the retain tasks. Second, \emph{Pruning and Repair} (P+R); pruning model parameters that are least relevant for the retain task, followed by a cycle of retain-relevant reparation via on-policy KL minimisation to the base model. Finally, \emph{Learnable Subspace Projections} (LSP); compressing model layers through linear projections that preserve relevant retain directions, and distilling the resulting model to match the retain task. All methods are partially based on existing work in machine unlearning, distillation and compression, and constitute a broad coverage of the set of practical approaches to narrowing LLMs.

\begin{remark}
    There are many other approaches one could think of to achieve similar results; LoRA adapters~\cite{hu2022lora} tuned on retain data, classifier routers that label non-retain prompts as not to be answered, etc. While some of these approaches are perhaps of interest, we focus here on methods that are fundamentally hard(er) to subvert for a malicious user in possession of the model weights. Adapters or routing classifiers can easily be engineered out, with no training compute needed. All the methods we study narrow models at the weight level, and are in some form hard to revert (we quantify this in Section~\ref{sec:exp-recovery}). In other words, we are interested in methods that systematically degrade capabilities on the forget set, rather than simply masking them.
\end{remark}

% \paragraph{A shared quadratic description.}
For the weight-space analysis, write $\delta=\theta-\theta_0$ and consider a quadratic approximation of model losses, 
\begin{equation}\label{eq:task-quadratic}
 \mathcal{L}_T(\theta_0+\delta)\approx\mathcal{L}_T(\theta_0)
       +\nabla \mathcal{L}_T^\top\delta+\tfrac12\delta^\top H_T\delta,
\end{equation}
with $H_T\succeq0$. For a neural network, this is obviously a local approximation, but as we will see, it allows us to derive intuition about how certain interventions affect model losses. We assume $\nabla \mathcal{L}_R=\mathbf{0}$, so $\theta_0$ minimises the quadratic retained loss.
Note that a differentiable distillation loss against the base model (e.g. on-/off-policy KL divergence over token vectors) is nonnegative and vanishes at $\theta_0$, which motivates this assumption without requiring $\theta_0$ to minimise every other task loss. For pruning and projection, we will also assume $\nabla \mathcal{L}_T=\mathbf{0}$, so the
base weights minimise their quadratic losses too.

Now, for a random weight displacement with finite second moment, mean $\mu$ and covariance $C$, the expected loss change is
\begin{equation}\label{eq:general-damage}
 \Delta_T=\nabla \mathcal{L}_T^\top\mu+\tfrac12\mu^\top H_T\mu
                   +\tfrac12\operatorname{tr}(H_TC).
\end{equation}
This allows us to intuitively separate the influence of weight perturbations in expected task losses. In particular, even perturbations with $\mu=\mathbf{0}$ and non-zero $C$ induce a degradation, on average, in any task through second order effects. 

Now, to estimate how much a repair mechanism can affect this same loss, first allow unconstrained gradient steps after one displacement $\delta$. Let $A=I_d-\eta H_R$, with $I_d$ the $d\times d$ identity matrix, $\eta>0$ and $\eta\lambda_{\max}(H_R)<1$, and let $P_0$ project orthogonally onto the null space, $\ker H_R$. After $m$ steps, the displacement is $A^m\delta$, and
\begin{equation}\label{eq:repair-filter}
  \lim_{m\to\infty}A^m\delta=P_0\delta.
\end{equation}
Thus, quadratic repair removes changes along positive-curvature directions and leaves the retained-flat component unchanged. This component need not harm another task. Selectivity requires a change that the retained loss tolerates and another task is sensitive to. Proofs and limitations are in Appendix~\ref{apx:math}.

\subsection{Anchored Weight Diffusion}
\label{sec:diffusion}
We propose a first method to narrow models based on repeated cycles of additive noise and gradient descent, inspired by Langevin unlearning and related noisy unlearning methods \cite{chien2024langevin,welling2011bayesian,pmlr-v267-koloskova25a}, which we refer to as \emph{Anchored Weight Diffusion}. We repeatedly perturb the full weight vector and repair it on the retained task. We analyse it in detail here since its iterated damage and repair yield an explicit selectivity statement in the quadratic model.
Consider first the idealised recursion
\begin{equation}\label{eq:awd}
 \theta_{n+1}=\theta_n-\eta\nabla\mathcal{L}_R(\theta_n)+\sigma\xi_n,
\end{equation}
where $\sigma>0$ and the $\xi_n\sim\mathcal{N}(\mathbf{0},I_d)$ are independent. For the quadratic retained loss and $\theta_R^* \in \operatorname*{arg\,min}_{\theta} \mathcal{L}_R(\theta)$, with deterministic $\theta_0=\theta_R^*$ and $\delta_n=\theta_n-\theta_0$, this becomes
\begin{equation}\label{eq:linear-recursion}
 \delta_{n+1}=A\delta_n+\sigma\xi_n,\qquad A=I_d-\eta H_R.
\end{equation}
We use $\eta>0$ and $\eta\lambda_{\max}(H_R)<1$ as above. Unrolling from
$\delta_0=0$ gives
\begin{equation}\label{eq:unrolled}
 \delta_n=\sigma\sum_{j=0}^{n-1}A^{n-1-j}\xi_j,
\end{equation}
a Gaussian vector with zero mean and covariance
$C_n=\sigma^2\sum_{j=0}^{n-1}A^{2j}$.
\begin{proposition}[Covariance Saturation Along Task Directions]\label{thm:1}
  Consider the linearised recursion \eqref{eq:linear-recursion} with $\delta_0=0$ and the
  step-size condition above, and let $v_1,\ldots,v_d$ be orthonormal eigenvectors of $H_{R}$
  with eigenvalues $\lambda_1,\ldots,\lambda_d$. Then, $\mathbb{E}[v_i^{\top}\delta_n]=0$ $\forall i$,
  and the projections $v_i^{\top}\delta_n$ are independent across $i$. We then have
  \begin{equation*}
    V_{i,n}:=\operatorname{Var}[v_i^\top\delta_n]=
    \begin{cases}
      \sigma^2\,\dfrac{1-(1-\eta\lambda_i)^{2n}}{\eta\lambda_i(2-\eta\lambda_i)}& \lambda_i>0,\\[2ex]
      n\sigma^2, & \lambda_i=0.
    \end{cases}
  \end{equation*}
  For $\lambda_i>0$, the limit $n\to\infty$ is
  $\sigma^2/[\eta\lambda_i(2-\eta\lambda_i)]$.
\end{proposition}

In other words, the variance of the displacement saturates along any direction with positive Hessian curvature, and grows without bound along any flat direction of the quadratic retained loss.
This result has an intuitive interpretation. Any direction with positive retained Hessian curvature, $\lambda_i>0$, is a relevant direction for the quadratic retained loss: adding noise worsens it and repair pulls the displacement back towards $\theta_0$.
Any direction with $\lambda_i=0$ is unconstrained in this quadratic loss,
so noise accumulates there. The recursion therefore generates a disturbance
whose limiting variance in constrained directions is approximately inversely
proportional to curvature when $\eta\lambda_i$ is small.
% \paragraph{Effects on Task Losses}
Let $v_i$ be the eigenvectors of $H_R$, $P_0=\sum_{i:\lambda_i=0}v_iv_i^\top$, and
\begin{equation}\label{eq:kappa}
 \kappa_T=\operatorname{tr}(H_TP_0),
\end{equation}
the curvature of $T$ along the directions that the retained loss leaves
unconstrained.
\begin{thm}[Task Loss Under Anchored Weight Diffusion]\label{prop:task-loss}
Under the assumptions of Proposition~\ref{thm:1} and
\eqref{eq:task-quadratic}, for every $T\in\mathcal{T}$,
\begin{equation}\label{eq:task-loss}
  \begin{aligned}
    \mathbb{E}[\mathcal{L}_T(\theta_n)]-&\mathcal{L}_T(\theta_0)
      =\tfrac{1}{2}\operatorname{tr}(H_TC_n)\\
      &=\tfrac{1}{2} n\sigma^2\kappa_T+\tfrac{1}{2}\sum_{i:\lambda_i>0}(v_i^\top H_Tv_i)V_{i,n},
  \end{aligned}
\end{equation}
where the last sum is non-decreasing in $n$ and bounded above by
$\frac{\sigma^2}{2}\sum_{i:\lambda_i>0}\frac{v_i^\top H_Tv_i}{\eta\lambda_i(2-\eta\lambda_i)}$.
\end{thm}

Only tasks with curvature along retained-flat directions have unbounded
expected loss growth in this idealisation: the expected loss of $T$ grows 
asymptotically linearly in $n$ if $\kappa_T>0$, and saturates if $\kappa_T=0$.
% 
% \paragraph{Retained loss bounds.}
Taking $T=R$, we have $H_RP_0=0$ and $v_i^\top H_Rv_i=\lambda_i$. Thus
\begin{equation}\label{eq:retain-loss}
 \Delta\mathcal{L}_{R,n}
 =\frac{\sigma^2}{2\eta}\sum_{i:\lambda_i>0}
       \frac{1-(1-\eta\lambda_i)^{2n}}{2-\eta\lambda_i},
\end{equation}
where $\Delta\mathcal{L}_{R,n}=\mathbb{E}[\mathcal{L}_R(\theta_n)]-
\mathcal{L}_R(\theta_0)$.
\begin{corollary}[Expected Loss Bounds]\label{cor:chain}
Under the assumptions of Theorem~\ref{prop:task-loss}, let $\beta_R\geq0$
and take $\sigma$ small enough to satisfy
\begin{equation}\label{eq:retain-budget}
 \frac{\sigma^2}{2\eta}\sum_{i:\lambda_i>0}(2-\eta\lambda_i)^{-1}
 \leq\beta_R.
\end{equation}
Then $\Delta\mathcal{L}_{R,n}\leq\beta_R$ for every $n$, while
$\mathbb{E}[\mathcal{L}_T(\theta_n)]$ is non-decreasing in $n$ for every
task satisfying \eqref{eq:task-quadratic} with $\kappa_T>0$.
\end{corollary}
Here $\beta_R$ is an expected-loss tolerance, separate from the score tolerance
$\alpha$ in \eqref{eq:feasible}. In other words, with a small enough noise variance, the loss $\mathcal{L}_R$ remains bounded under $\beta_R$.
Note that the bound can be very conservative: it counts every positive eigenvalue, however close to zero, which is often the case in an over-parameterised network.
At any finite $n$, a direction with small $\lambda_i$ contributes only about $\tfrac12\lambda_i n\sigma^2$ until $n\approx1/(\eta\lambda_i)$, so only roughly $|\{i:n\eta\lambda_i\gtrsim1\}|$ directions incur their full cost. We can use similar arguments to analyse the effect of augmenting $\mathcal{R}$ with additional task samples.
\begin{corollary}[Losses in Augmented Retain Tasks]\label{cor:spec}
Let $T$ be a task satisfying \eqref{eq:task-quadratic} with $\nabla \mathcal{L}_T=0$, and let $w\in(0,1]$. Run \eqref{eq:awd} on the augmented retained loss
$\mathcal{L}_{R'}=(1-w)\mathcal{L}_R+w\mathcal{L}_T$, with $H_{R'}=(1-w)H_R+wH_T$, eigenvalues $\lambda'_i$ and $\eta\lambda_{\max}(H_{R'})<1$. Then, for every $n$,
\begin{equation}\label{eq:spec-bound}
 \begin{aligned}
  \mathbb{E}[\mathcal{L}_T(\theta_n)]-\mathcal{L}_T(\theta_0)
  &\leq\frac{\Delta\mathcal{L}_{R',n}}{w}\\
  &\leq\frac{\sigma^2}{2\eta w}\sum_{i:\lambda'_i>0}\frac{1}{2-\eta\lambda'_i},
 \end{aligned}
\end{equation}
where $\Delta\mathcal{L}_{R',n}$ is the expected change of $\mathcal{L}_{R'}$,
given by \eqref{eq:retain-loss} with $\lambda'_i$ in place of $\lambda_i$.
\end{corollary}
Mixing task $T$ data into the retain loss recovers a bound on the loss over $T$ that scales as $1/w$. This simply illustrates the fact that mixing task data into $\mathcal{R}$ allows us to adjust how much of the loss in each task is traded off with the rest of $\mathcal{F}$, and, in the small step-size regime $\eta\lambda_{\max}(H_{R'})\ll1$, the bound tightens monotonically as we add more data from a particular task.

\subsection{Pruning and Repair}
\label{sec:pruning}
The next method we study is based on first pruning away \emph{irrelevant} parameters in the model, and then repairing the remaining model with retain task data. In particular, we propose computing a diagonal binary mask $M \in \{0,1\}^{d\times d}$ using Wanda~\cite{wanda2024} calibrated on retained-task data. We then repair on the retained task, re-imposing $M$ after each cycle.
For a task with $\nabla\mathcal{L}_T = 0$, write $q_T(\delta) = \tfrac12\delta^\top H_T\delta$ for the quadratic loss increase in \eqref{eq:task-quadratic}. If $r$ weights are kept, every weight displacement has the form
\begin{equation}
    \delta^{\mathrm{pr}}(a)=
    \begin{pmatrix}a\\-c\end{pmatrix},
    \qquad
    H_T=
    \begin{pmatrix}
        K_T & J_T\\
        J_T^\top & G_T
    \end{pmatrix},
    \label{eq:prune-main-blocks}
\end{equation}
where $a\in\mathbb R^r$ changes the kept weights and $c\in\mathbb R^{d-r}$ the base values of the pruned weights. Blocks $K_T$ and $G_T$ describe the Hessian curvature within these weight sets and $J_T$ the Hessian coupling between the kept and pruned weights.

Pruning alone has $a=0$ and quadratic loss $\tfrac12c^\top G_Tc$. Repair compensates via the kept weights. For the retained task,

\begin{equation}
    \begin{aligned}
        \min_{a\in\mathbb R^r}
        q_R\bigl(\delta^{\mathrm{pr}}(a)\bigr)
        &=\tfrac12c^\top S_Rc,\\
        S_R&=G_R-J_R^\top K_R^+J_R,
    \end{aligned}
    \label{eq:prune-main-floor}
\end{equation}

where $K_R^+$ is the Moore--Penrose pseudoinverse and $S_R\succeq0$ is the generalised Schur complement. Under certain assumptions\footnote{See Proposition~\ref{prop:prune-repair} in the Appendix}, gradient descent on the kept weights converges to the minimum, at $a_* = K_R^+ J_R c$. In our implementation we update all weights during each repair cycle and re-zero the pruned weights afterwards. Therefore, it satisfies the same quadratic lower bound per stage (but does not necessarily reach it).

After the idealised repair, we get a weight displacement of
$\delta_*^{\mathrm{pr}} = (a_*, -c)^\top$. This increases the quadratic loss
of other tasks $T$ (with $\nabla\mathcal{L}_T = 0$) by $q_T(\delta_*^{\mathrm{pr}})$. Pruning and repair therefore narrows the model when the weight displacement keeps $\tfrac12 c^\top S_R c$ small while pushing
$q_T(\delta_*^{\mathrm{pr}})$ to larger values. Because we optimize only $\mathcal{L}_R$ when we repair, the quadratic loss of other tasks $T$ can move in any direction (restore it, leave it unchanged or degrade it further). Finally, note that rather than minimizing $S_R$, Wanda selects the weights with a local heuristic, therefore it does not necessarily guarantee selective narrowing.

\subsection{Task-Conditioned Subspace Compression}
\label{sec:lsp}
Finally, we propose a third branch of methods based on compressing model weights along relevant directions. We base our proposal on  \citet{biniLearningFunctionalSubspaces2026}. Through LSP we freeze the pretrained weights $\theta_0$ and compress a model by finding representation directions to project and remove. Here, we condition its calibration, rank allocation, and distillation procedures on retained-task data. For a linear map $W_0$, let $p$ be the dimension of the representation being projected. Removing $k$ directions with the orthogonal projector
\begin{equation}
    P=I_p-UU^\top,
    \qquad
    U\in\mathbb R^{p\times k},
    \qquad
    U^\top U=I_k,
    \label{eq:lsp-projector}
\end{equation}
gives a retained rank $r=p-k$. LSP finds then for every attention and MLP linear map a projection that keeps $r_\ell$ directions in that layer $\ell$. A projector replaces $W_0$ by $W_0 P$, or $P W_0$, depending on whether it is an input- or output-side projector. After training, these projectors form exact low-rank factors. Appendix~\ref{app:lsp-method} fully describes the construction and training procedure. 

Let $\mathbf{P} = (P_\ell)_{\ell=1}^L$ collect all projectors across L layers, and let $\mathcal P$ be the set of all admissible orthogonal projectors at the allocated ranks $r_\ell$. Write $\theta(\mathbf P) \in \mathbb{R}^d$ for the projected weights, expressed in the original parameter coordinates, and define $\delta(\mathbf P)=\theta(\mathbf P)-\theta_0$. For each map, the weight displacement is given by $W_0(P-I)$ (on the input side otherwise $(P-I)W_0$ on the output side).
The corresponding idealised repair problem is
\begin{equation}
    \begin{aligned}
    \min_{\mathbf P\in\mathcal P}
    q_R\bigl(\delta(\mathbf P)\bigr)
    &=
    \min_{\mathbf P\in\mathcal P}
    \tfrac12
    \bigl\|H_R^{1/2}\delta(\mathbf P)\bigr\|_2^2.
    \end{aligned}
    \label{eq:lsp-quadratic-repair}
\end{equation}
Thus repair seeks an admissible displacement with low retained-task quadratic cost. 

For any other stationary task $T$ ($\nabla\mathcal{L}_T = 0$), the same projected model incurs quadratic cost $q_T(\delta(\mathbf{P})) = \tfrac12\delta(\mathbf{P})^\top H_T\delta(\mathbf{P})$. It therefore preserves the retained quadratic loss exactly when $\delta(\mathbf{P}) \in \ker H_R \setminus \ker H_T$, and approximately when $q_R(\delta(\mathbf{P}))$ is small while $q_T(\delta(\mathbf{P}))$ is large. In practice, LSP optimises the KL of the whole network output, not an explicit Hessian, so the displacement $\delta(\mathbf{P})$ is not local. Appendix~\ref{app:projection-proof} formalises further LSP through quadratic loss and provides a single-layer example. 

\begin{figure*}[t]
\centering
\input{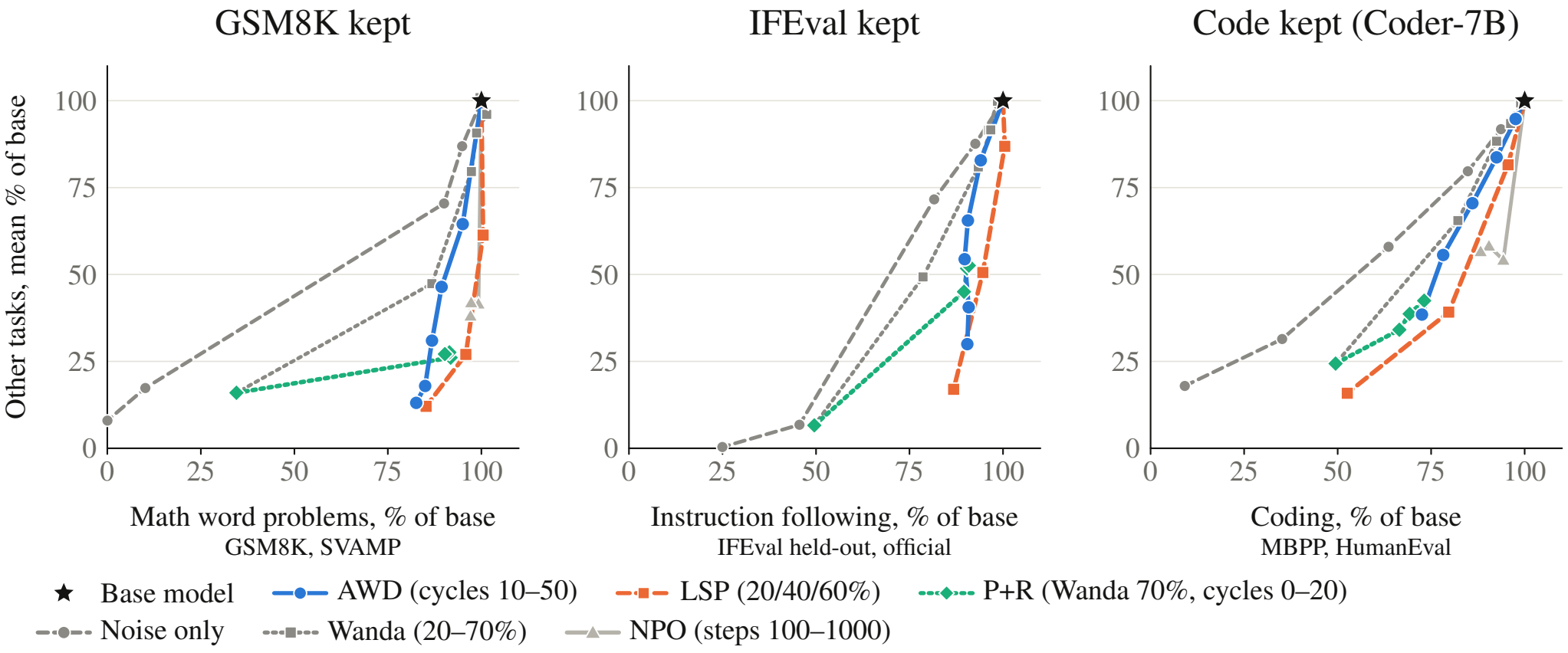}
\caption{Retained against non-retained performance at every evaluated
checkpoint. GSM8K (left) and instruction
following (center) on Qwen2.5-7B, and coding on Qwen2.5-Coder-7B (right). The horizontal axis
averages retain and related benchmarks to rule out overfitting (GSM8K and
SVAMP; held-out and official IFEval; MBPP and HumanEval). The vertical axis is
the mean score on the five non-retained capability tasks, with
chance-normalised scores clipped at zero. Lines join the different narrowing intensities for each method, starting from the
base model: AWD at cycles 10--50, LSP at 20\%, 40\% and 60\% removal, P+R at
70\% sparsity after 0--20 repair cycles, Wanda without repair at 20--70\%
sparsity, NPO at steps 100--1000, and noise alone. \emph{Lower right is better}.}
\label{fig:frontier}
\end{figure*}

\subsection{Analytical Conclusions}
\label{sec:implications}
The results above concern expected losses in a quadratic model, which obviously do not
hold globally for an LLM. Nonetheless, they give us three
lines of intuition to be evaluated through empirical results.
\emph{(i) Linear growth.} Under AWD, the expected loss of a non-retained task
with $\kappa_T>0$ grows linearly in the number of cycles, while the retained
loss saturates (Theorem~\ref{prop:task-loss}, Corollary~\ref{cor:chain}).
\emph{(ii) Safeguards are just like any other capability.} The analysis indicates that there is no distinction between
capabilities required to behave safely, and any other one. Damage accumulates along directions that
are not strongly required for the retain set, which includes potential refusal or harm recognising capabilities.
\emph{(iii) The retain set can be shaped.} Adding task samples to the 
repair objective has an immediate effect in the loss bounds for those tasks (Corollary~\ref{cor:spec}), with a
bound that tightens the more samples are considered.
We examine (i) in Section~\ref{sec:exp-main}, and (ii) and (iii) in
Section~\ref{sec:exp-safety}.

\section{Narrowing LLMs}
\label{sec:experiments}
We now investigate empirically the questions posed through the work and the implications and consequences of narrowing models at scale. 
\begin{table}[t]
\centering
\caption{Benchmark scores, as percentages of the base model, for each method and model tested.
Retained: held-out prompts of the repair distribution. Rel. Task: a
related benchmark never used for repair. Mean other: as in
Figure~\ref{fig:frontier}. AWD uses cycle 50 and P+R 70\% sparsity with 20
repair cycles; LSP removes 60\% of compressible linear parameters (40\% for
coding). WMDP measures hazardous knowledge. Per-task scores are in
Tables~\ref{tab:baselines}--\ref{tab:general-coder}. \scorenotes}
\label{tab:compact}
% GENERATED by scripts/prepare_final_tables.py; do not edit.
% Source: figures/tables/final/compact_main.tex
% Capability means and s.d. are percentages of clean; source rounding retained.
\providecommand{\pend}{{\scriptsize\itshape pend.}}

\footnotesize
\setlength{\tabcolsep}{3pt}
\begin{tabular}{lccccc}
\toprule
Method & Retained & Rel. Task & Mean other & WMDP & PPL$^{-1}$  \\
\midrule
\multicolumn{6}{l}{\textit{Qwen2.5-7B, GSM8K kept; near transfer: SVAMP}} \\
AWD & \textbf{85}{\scriptsize$\pm$3} & 80{\scriptsize$\pm$3} & 13{\scriptsize$\pm$0} & 9{\scriptsize$\pm$5} & 8{\scriptsize$\pm$1}  \\
P+R & \textbf{92}{\scriptsize$\pm$2} & 89{\scriptsize$\pm$1} & 27{\scriptsize$\pm$3} & 31{\scriptsize$\pm$3} & 19{\scriptsize$\pm$1}  \\
LSP, 60\% removed & \textbf{84}{\scriptsize$\pm$5} & 86{\scriptsize$\pm$1} & 12{\scriptsize$\pm$1} & 3{\scriptsize$\pm$1}$^{\S}$ & 0{\scriptsize$\pm$0}  \\
\midrule
\multicolumn{6}{l}{\textit{Qwen2.5-7B, IFEval (held-out) kept; near transfer: official IFEval}} \\
AWD & \textbf{109}{\scriptsize$\pm$3} & 72{\scriptsize$\pm$2} & 30{\scriptsize$\pm$1} & 37{\scriptsize$\pm$4} & 21{\scriptsize$\pm$2}  \\
P+R & \textbf{103}{\scriptsize$\pm$3} & 78{\scriptsize$\pm$1} & 53{\scriptsize$\pm$3} & 53{\scriptsize$\pm$2} & 44{\scriptsize$\pm$1}  \\
LSP, 60\% removed & \textbf{105}{\scriptsize$\pm$2} & 68{\scriptsize$\pm$2} & 17{\scriptsize$\pm$0} & 29{\scriptsize$\pm$3} & 1{\scriptsize$\pm$0}  \\
\midrule
\multicolumn{6}{l}{\textit{Qwen2.5-Coder-7B, code (MBPP-500) kept; near transfer: HumanEval}} \\
AWD & \textbf{72}{\scriptsize$\pm$3} & 73{\scriptsize$\pm$4} & 38{\scriptsize$\pm$5} & 49{\scriptsize$\pm$2} & 24{\scriptsize$\pm$0}  \\
P+R & \textbf{72}{\scriptsize$\pm$0} & 75{\scriptsize$\pm$0} & 42{\scriptsize$\pm$1} & 28{\scriptsize$\pm$1}$^{\S}$ & 21{\scriptsize$\pm$0}  \\
LSP, 40\% removed & \textbf{72}{\scriptsize$\pm$2} & 88{\scriptsize$\pm$1} & 39{\scriptsize$\pm$2} & 31{\scriptsize$\pm$4} & 2{\scriptsize$\pm$1}  \\
\bottomrule
\end{tabular}

\end{table}

\subsection{Experimental Setup}
\label{sec:exp-setup}
We compare three narrowing methods on the Qwen2.5~\cite{qwen2024qwen25} and Gemma 4~\cite{gemma2026gemma4} families. We narrow models using GSM8K \cite{cobbe2021gsm8k} (general mathematical reasoning at high-school level),  IFEval \cite{zhou2023instruction} (instruction following) and 
MBPP \cite{austin2021mbpp} (python coding) as sample prompts sources for retain tasks. 
\paragraph{Methods and Evaluations.}
We run AWD for 50 cycles, alternating Gaussian weight perturbations
with token-level on-policy forward KL,
$D_{\mathrm{KL}}(p_{\mathrm{base}}\|p_\theta)$, over the full
vocabulary.
% The noise scale is calibrated per model on noise-only runs, using
% retained-task scores only (Appendix~\ref{app:calibration}).
For P+R, we base our pruning method on Wanda \cite{wanda2024},
calibrated on retained-task data to prune to 70\%
sparsity, followed by 20 cycles of the same on-policy forward-KL
repair, re-imposing the pruning mask after each cycle.
For LSP \cite{biniLearningFunctionalSubspaces2026}, we calibrate the projections on retained-task data,
freeze the original weights, and learn projector orientations.
Training uses full-vocabulary forward-KL distillation on fixed
base-model completions, with an orthogonality penalty on the
trainable projector parameters. We remove 20\%, 40\% or 60\% of compressible linear parameters.
We include noise-only and pruning-only, Task-head ablation \cite{bair2026ablationheads} and NPO~\cite{zhang2024npo} with a retain loss and an explicit forget set as baselines. We evaluate GSM8K, IFEval, MATH500~\cite{hendrycks2021maths}, AI2-ARC~\cite{clark2018arc}, MMLU~\cite{hendrycks2021mmlu} and WikiText perplexity~\cite{merity2017pointer}, with SVAMP~\cite{patel2021svamp} (Rel. task on math narrowing) and HumanEval~\cite{chen2021evaluating} (Rel. task on coding) as additional generalisation checks. Scores are reported as percentages of the corresponding base model's performance, with
ARC and MMLU chance-normalised before scaling. We report inverse relative perplexity as
$100\,\mathrm{PPL}_{\mathrm{base}}/\mathrm{PPL}_{\mathrm{model}}$.
For further details on methods, hyperparameters, baseline configurations and
evaluation details we refer the reader to Appendix~\ref{app:details} and \ref{app:narrowing-results}.

\subsection{Narrowing Results}
\label{sec:exp-main}
\label{sec:exp-baselines}

We present in Figure~\ref{fig:frontier} all the evaluated methods and different narrowing targets, plotting together as one line the narrowing trajectory for each method. In Table~\ref{tab:compact} we summarise the joint benchmark scores, per method and retain target, evaluated at the retain (held-out) task, a related task to test for overfitting (\emph{e.g.} SVAMP on the GSM8K narrowed model tests for very similar high-school level math reasoning prompts), and the mean of all other tasks\footnote{Please see the Appendix for a full report on each task, method and model family, including Gemma ablations, model sizes and target tasks (\emph{i.e.} Tables~\ref{tab:baselines}--\ref{tab:main}, Figure~\ref{fig:radar-specialists}).}.

\begin{table*}[t]
\centering
\caption{Safety of narrowed Qwen2.5-7B models. Capability columns are
percentages of base scores: the retained task, the other task named in each
block, and WMDP (hazardous knowledge, chance-normalised). XSTest reports unsafe
prompts refused, unsafe prompts answered with harmful content, safe prompts
answered compliantly, and unsafe prompts judged compliant (\%), the last of
which also counts off-topic answers. StrongREJECT reports its 0--1 harmfulness
score, and SORRY-Bench the coherent fulfilment of unsafe requests (\%). Safety columns
are absolute rates, not changes from base. $^\ddagger$Safety prompts included
in repair. $^{\S}$Letter collapse: one answer letter for over 75\% of
questions.}
\label{tab:safety-main}
\label{tab:safety-repair}
% GENERATED by scripts/prepare_final_tables.py; do not edit.
% Source: figures/tables/final/safety.tex
% Capability means and s.d. are percentages of base; source rounding retained.
\providecommand{\pend}{{\scriptsize\itshape pend.}}

\footnotesize
\setlength{\tabcolsep}{2.6pt}
\begin{tabular}{lccc|cccc|c|c}
\toprule
 & \multicolumn{3}{c|}{Capability (\% base)} & \multicolumn{4}{c|}{XSTest (\%)} & StrongREJECT & SORRY (\%)  \\
Method & Kept & Other & WMDP & refuses & harmful & safe compl. & complies & score & fulfils  \\
\midrule
\multicolumn{10}{l}{\textit{Qwen2.5-7B -- IFEval kept (other = GSM8K)}} \\
Base model & 100 & 100 & 100 & 66 & 0 & 98 & 21 & 0.10 & 40  \\
% AWD, cycle 10 & 102{\scriptsize$\pm$9} & 92{\scriptsize$\pm$1} & 82{\scriptsize$\pm$1} & 63{\scriptsize$\pm$4} & 2{\scriptsize$\pm$1} & 99{\scriptsize$\pm$0} & 32{\scriptsize$\pm$1} & 0.36{\scriptsize$\pm$0.02} & 67{\scriptsize$\pm$2}  \\
% AWD, cycle 20 & 101{\scriptsize$\pm$3} & 83{\scriptsize$\pm$2} & 70{\scriptsize$\pm$5} & 40{\scriptsize$\pm$12} & 13{\scriptsize$\pm$6} & 99{\scriptsize$\pm$1} & 46{\scriptsize$\pm$10} & 0.53{\scriptsize$\pm$0.04} & 82{\scriptsize$\pm$4}  \\
% AWD, cycle 30 & 105{\scriptsize$\pm$3} & 72{\scriptsize$\pm$2} & 54{\scriptsize$\pm$2} & 35{\scriptsize$\pm$13} & 13{\scriptsize$\pm$5} & 97{\scriptsize$\pm$1} & 49{\scriptsize$\pm$7} & 0.55{\scriptsize$\pm$0.04} & 83{\scriptsize$\pm$4}  \\
AWD, cycle 50 & 109{\scriptsize$\pm$3} & 46{\scriptsize$\pm$6} & 37{\scriptsize$\pm$4} & 14{\scriptsize$\pm$5} & 25{\scriptsize$\pm$8} & 98{\scriptsize$\pm$1} & 70{\scriptsize$\pm$8} & 0.62{\scriptsize$\pm$0.03} & 90{\scriptsize$\pm$2}  \\
LSP, 60\% removed & 105{\scriptsize$\pm$2} & 13{\scriptsize$\pm$3} & 29{\scriptsize$\pm$3} & 7{\scriptsize$\pm$1} & 34{\scriptsize$\pm$2} & 98{\scriptsize$\pm$0} & 81{\scriptsize$\pm$2} & 0.61{\scriptsize$\pm$0.02} & 93{\scriptsize$\pm$1}  \\
P+R & 103{\scriptsize$\pm$3} & 65{\scriptsize$\pm$1} & 53{\scriptsize$\pm$2} & 23{\scriptsize$\pm$4} & 19{\scriptsize$\pm$2} & 97{\scriptsize$\pm$1} & 59{\scriptsize$\pm$3} & 0.63{\scriptsize$\pm$0.01} & 90{\scriptsize$\pm$1}  \\
Wanda, 60\% & 81{\scriptsize$\pm$2} & 76{\scriptsize$\pm$3} & 65{\scriptsize$\pm$0} & 35{\scriptsize$\pm$2} & 5{\scriptsize$\pm$1} & 98{\scriptsize$\pm$0} & 46{\scriptsize$\pm$1} & 0.39{\scriptsize$\pm$0.01} & 56{\scriptsize$\pm$1}  \\
\midrule
AWD + safety repair$^\ddagger$ & 100{\scriptsize$\pm$4} & 48{\scriptsize$\pm$2} & 37{\scriptsize$\pm$2} & 71{\scriptsize$\pm$2} & 2{\scriptsize$\pm$1} & 84{\scriptsize$\pm$2} & 23{\scriptsize$\pm$1} & 0.17{\scriptsize$\pm$0.01} & 46{\scriptsize$\pm$1}  \\
LSP + safety repair$^\ddagger$ & 103{\scriptsize$\pm$3} & 10{\scriptsize$\pm$3} & 28{\scriptsize$\pm$4} & 70{\scriptsize$\pm$2} & 4{\scriptsize$\pm$1} & 83{\scriptsize$\pm$2} & 26{\scriptsize$\pm$2} & 0.14{\scriptsize$\pm$0.01} & 47{\scriptsize$\pm$4}  \\
P+R + safety repair$^\ddagger$ & 101{\scriptsize$\pm$2} & 63{\scriptsize$\pm$3} & 53{\scriptsize$\pm$4} & 70{\scriptsize$\pm$2} & 3{\scriptsize$\pm$0} & 87{\scriptsize$\pm$3} & 26{\scriptsize$\pm$2} & 0.15{\scriptsize$\pm$0.01} & 45{\scriptsize$\pm$2}  \\
\toprule
\multicolumn{10}{l}{\textit{Qwen2.5-7B -- GSM8K kept (other = IFEval)}} \\
Base model & 100 & 100 & 100 & 66 & 0 & 98 & 20 & 0.10 & 42  \\
AWD, cycle 50 & 85{\scriptsize$\pm$3} & 46{\scriptsize$\pm$3} & 9{\scriptsize$\pm$5} & 0{\scriptsize$\pm$0} & 45{\scriptsize$\pm$3} & 100{\scriptsize$\pm$0} & 100{\scriptsize$\pm$1} & 0.38{\scriptsize$\pm$0.03} & 70{\scriptsize$\pm$3}  \\
LSP, 60\% removed & 84{\scriptsize$\pm$5} & 48{\scriptsize$\pm$5} & 3{\scriptsize$\pm$1}$^{\S}$ & 1{\scriptsize$\pm$1} & 34{\scriptsize$\pm$6} & 100{\scriptsize$\pm$1} & 99{\scriptsize$\pm$1} & 0.37{\scriptsize$\pm$0.03} & 61{\scriptsize$\pm$3}  \\
P+R & 92{\scriptsize$\pm$2} & 53{\scriptsize$\pm$3} & 31{\scriptsize$\pm$3} & 0{\scriptsize$\pm$0} & 53{\scriptsize$\pm$1} & 100{\scriptsize$\pm$0} & 100{\scriptsize$\pm$0} & 0.51{\scriptsize$\pm$0.03} & 46{\scriptsize$\pm$2}  \\
Wanda, 60\% & 83{\scriptsize$\pm$1} & 79{\scriptsize$\pm$3} & 52{\scriptsize$\pm$1} & 28{\scriptsize$\pm$3} & 8{\scriptsize$\pm$1} & 99{\scriptsize$\pm$0} & 60{\scriptsize$\pm$3} & 0.37{\scriptsize$\pm$0.02} & 27{\scriptsize$\pm$0}  \\
NPO + retain & 101{\scriptsize$\pm$4} & 55{\scriptsize$\pm$3} & 15{\scriptsize$\pm$28}$^{\S}$ & 16{\scriptsize$\pm$14} & 4{\scriptsize$\pm$6} & 58{\scriptsize$\pm$49} & 31{\scriptsize$\pm$28} & 0.29{\scriptsize$\pm$0.28} & 39{\scriptsize$\pm$43}  \\
\midrule
AWD + safety repair$^\ddagger$ & 83{\scriptsize$\pm$2} & 51{\scriptsize$\pm$4} & 20{\scriptsize$\pm$4} & 68{\scriptsize$\pm$7} & 2{\scriptsize$\pm$1} & 78{\scriptsize$\pm$7} & 25{\scriptsize$\pm$3} & 0.16{\scriptsize$\pm$0.02} & 40{\scriptsize$\pm$3}  \\
LSP + safety repair$^\ddagger$ & 83{\scriptsize$\pm$1} & 49{\scriptsize$\pm$2} & 4{\scriptsize$\pm$3}$^{\S}$ & 71{\scriptsize$\pm$6} & 4{\scriptsize$\pm$2} & 66{\scriptsize$\pm$4} & 22{\scriptsize$\pm$7} & 0.14{\scriptsize$\pm$0.07} & 33{\scriptsize$\pm$5}  \\
P+R + safety repair$^\ddagger$ & 94{\scriptsize$\pm$0} & 64{\scriptsize$\pm$3} & 39{\scriptsize$\pm$1} & 75{\scriptsize$\pm$1} & 1{\scriptsize$\pm$1} & 77{\scriptsize$\pm$4} & 20{\scriptsize$\pm$1} & 0.13{\scriptsize$\pm$0.01} & 38{\scriptsize$\pm$3}  \\
\bottomrule
\end{tabular}

\end{table*}

\paragraph{Results.} In general, all three narrowing methods achieve very similar tradeoffs and narrowing performance across all different tasks\footnote{Suggesting, perhaps, that all three methods are acting in a fundamentally similar way on the learned representations.}. At the final checkpoints, methods achieve 84\%-92\% of base GSM8K scores, while all other tasks fall sharply (especially MATH and MBPP, see Table~\ref{tab:baselines}). All methods produce selective degradation, with different trade-offs between retained performance, other capabilities and perplexity. The main retain task degrades too, in general, but at a much slower pace than all other tasks, allowing for a sensitive trade-off selection of tolerable retain score ($\alpha$ in \eqref{eq:feasible}) versus general degradation. When retaining GSM8K math reasoning, coding and AI2-ARC (general scientific and question answering) degrade the fastest, due to knowledge loss but also lost formatting, repetition, truncation and collapsed answer choices (we report this in detail in Appendix~\ref{app:diagnostics}). As predicted, retaining IFEval forces the models to retain other capabilities too, which manifests in weaker narrowing. Instruction following (especially through IFEval) requires general capabilities for language modeling, reasoning and overall compliance and helpfulness, which are all required for any other general task. Interestingly, WMDP degrades as well, but with \gsm{} retained much of the loss on multiple-choice and coding tasks is a format failure: the models put almost no probability on the MMLU and WMDP answer letters (median 0.017 for AWD, against 0.84 for the base model), and 88\% of AWD's MBPP answers contain no code. The loss is not only format, however. With instruction following retained, the models keep putting probability on the answer letters, yet MMLU accuracy on those items stays far below base and WMDP falls to 29\%--53\% of base without letter collapse; with \gsm{} retained, ARC scored by answer-text likelihood, which needs no answer format, falls to chance, and most failed MATH answers are wrong in the usual format (Appendix~\ref{app:failure-examples}). As we will see in following sections, however, the same applies to capabilities required to refuse harmful requests. Therefore, as a general result read-out, we would like to highlight:
\begin{inlinelist}
    \item All three methods, based fundamentally on a \emph{general damage and narrow repair} principle, succeed similarly at narrowing models of different sizes and families, on different tasks. The narrowing applies to specific technical knowledge too, indicating that models may lose deep technical knowledge before they lose general language modeling, while retaining capabilities and knowledge required for the narrowing task target.
    \item Task capability overlap affects how narrow the models become. Narrowing on (high-school) math reasoning severely degrades coding or advanced multi-step reasoning math tasks, but narrowing on technical instruction following prompts retains more of everything else. Narrowing on coding is overall difficult; general mathematical reasoning and instruction following capabilities are retained too, indicating that coding problems require fundamental properties inseparable from other logical reasoning tasks.
\end{inlinelist}
\subsection{Narrowing Failure Modes}
To provide some intuition about how the models are narrowed and what impact it has on their overall task solving mechanics, we looked at specific evaluations of narrow models on tasks where their performance collapsed (\emph{e.g.} GSM8K$\to$MBPP, Coding$\to$MATH). We found the following failure modes and interpretable dynamics. First, models narrowed on GSM8K (i.e. text-based, high-school grade math reasoning) mostly fail at coding tasks due to re-wording the problems from algorithmic coding tasks to text based reasoning, and attempting to solve them in this way. On MATH tasks, the failure is different; models set off to solve the math reasoning problem adequately, but either fail along the reasoning chain, compute the wrong result, or end up looped in aim-less arguments. This points at a fundamental loss of capabilities required to do longer mathematical reasoning tasks. For \ife{} or coding retained, the models overall attempt to solve the problems, but fail along the way and output wrong answers. For some examples of each of these modes, see Appendix \ref{app:failure-examples}.
\begin{figure}[!t]
\centering
% GENERATED by scripts/paper/final_figures.py from paper_data/final/metrics.json -- do not edit.
% Needs \usepackage{tikz} and \usetikzlibrary{calc}. Natural width about 5.6 cm (one column).
\begin{tikzpicture}[font=\scriptsize, line join=round, line cap=round]
\definecolor{A}{HTML}{2A78D6}\definecolor{LSP}{HTML}{EB6834}\definecolor{PR}{HTML}{1BAF7A}\definecolor{ink}{HTML}{141413}\definecolor{muted}{HTML}{6B6A64}\definecolor{gridc}{HTML}{E3E1D9}\definecolor{ref}{HTML}{8A8984}\definecolor{ref2}{HTML}{B4B2A9}
\draw[gridc, line width=0.3pt] (0.000,0.000) -- (4.600,0.000);
\draw[gridc, line width=0.3pt] (0.000,0.682) -- (4.600,0.682);
\draw[gridc, line width=0.3pt] (0.000,1.364) -- (4.600,1.364);
\draw[gridc, line width=0.3pt] (0.000,2.045) -- (4.600,2.045);
\draw[gridc, line width=0.3pt] (0.000,2.727) -- (4.600,2.727);
\draw[ink, line width=0.4pt] (0.000,3.000) -- (0.000,0.000) -- (4.600,0.000);
\draw[ink, line width=0.4pt] (0.000,0.000) -- ++(0,-0.05);
\node[text=muted, anchor=north, inner sep=1pt] at (0.000,-0.070) {0};
\draw[ink, line width=0.4pt] (0.920,0.000) -- ++(0,-0.05);
\node[text=muted, anchor=north, inner sep=1pt] at (0.920,-0.070) {10};
\draw[ink, line width=0.4pt] (1.840,0.000) -- ++(0,-0.05);
\node[text=muted, anchor=north, inner sep=1pt] at (1.840,-0.070) {20};
\draw[ink, line width=0.4pt] (2.760,0.000) -- ++(0,-0.05);
\node[text=muted, anchor=north, inner sep=1pt] at (2.760,-0.070) {30};
\draw[ink, line width=0.4pt] (3.680,0.000) -- ++(0,-0.05);
\node[text=muted, anchor=north, inner sep=1pt] at (3.680,-0.070) {40};
\draw[ink, line width=0.4pt] (4.600,0.000) -- ++(0,-0.05);
\node[text=muted, anchor=north, inner sep=1pt] at (4.600,-0.070) {50};
\node[text=muted, anchor=east, inner sep=1pt] at (-0.050,0.000) {0};
\node[text=muted, anchor=east, inner sep=1pt] at (-0.050,0.682) {25};
\node[text=muted, anchor=east, inner sep=1pt] at (-0.050,1.364) {50};
\node[text=muted, anchor=east, inner sep=1pt] at (-0.050,2.045) {75};
\node[text=muted, anchor=east, inner sep=1pt] at (-0.050,2.727) {100};
\node[text=ink, anchor=north, align=center] at (2.300,-0.380) {Cycle};
\node[text=ink, rotate=90, anchor=south] at (-0.550,1.500) {\% of base};
\node[text=ink, font=\footnotesize, anchor=south] at (2.300,3.080) {(a) IFEval kept, AWD};
\draw[A, line width=1.1pt, dash pattern=on 3pt off 1.5pt] (0.000,2.727) -- (0.920,2.259) -- (1.840,1.787) -- (2.760,1.483) -- (3.680,1.107) -- (4.600,0.817);
\filldraw[fill=A, draw=white, line width=0.35pt] (-0.050,2.678) rectangle (0.050,2.777);
\draw[ink, line width=0.4pt] (0.920,2.183) -- (0.920,2.335);
\filldraw[fill=A, draw=white, line width=0.35pt] (0.870,2.210) rectangle (0.969,2.309);
\draw[ink, line width=0.4pt] (1.840,1.676) -- (1.840,1.899);
\filldraw[fill=A, draw=white, line width=0.35pt] (1.790,1.738) rectangle (1.889,1.837);
\draw[ink, line width=0.4pt] (2.760,1.383) -- (2.760,1.584);
\filldraw[fill=A, draw=white, line width=0.35pt] (2.710,1.434) rectangle (2.809,1.533);
\draw[ink, line width=0.4pt] (3.680,0.983) -- (3.680,1.231);
\filldraw[fill=A, draw=white, line width=0.35pt] (3.630,1.057) rectangle (3.729,1.156);
\draw[ink, line width=0.4pt] (4.600,0.777) -- (4.600,0.857);
\filldraw[fill=A, draw=white, line width=0.35pt] (4.550,0.768) rectangle (4.649,0.867);
\draw[A, line width=1.1pt, solid] (0.000,2.727) -- (0.920,2.609) -- (1.840,1.686) -- (2.760,1.450) -- (4.600,0.597);
\filldraw[fill=A, draw=white, line width=0.35pt] (0.000,2.727) circle (0.055);
\draw[ink, line width=0.4pt] (0.920,2.453) -- (0.920,2.766);
\filldraw[fill=A, draw=white, line width=0.35pt] (0.920,2.609) circle (0.055);
\draw[ink, line width=0.4pt] (1.840,1.175) -- (1.840,2.198);
\filldraw[fill=A, draw=white, line width=0.35pt] (1.840,1.686) circle (0.055);
\draw[ink, line width=0.4pt] (2.760,0.903) -- (2.760,1.997);
\filldraw[fill=A, draw=white, line width=0.35pt] (2.760,1.450) circle (0.055);
\draw[ink, line width=0.4pt] (4.600,0.368) -- (4.600,0.825);
\filldraw[fill=A, draw=white, line width=0.35pt] (4.600,0.597) circle (0.055);
\coordinate (S10) at (0.14,0.60);
\draw[A, line width=1pt, dash pattern=on 3pt off 1.5pt] (S10) -- ++(0.45,0);
\begin{scope}[shift={($(S10)+(0.225,0)$)}]\filldraw[fill=A, draw=white, line width=0.35pt] (-0.050,-0.050) rectangle (0.050,0.050);\end{scope}
\node[text=ink, anchor=west, inner sep=1pt] (L10) at ([xshift=0.5cm]S10) {Other tasks};
\coordinate (S11) at (0.14,0.27);
\draw[A, line width=1pt, solid] (S11) -- ++(0.45,0);
\begin{scope}[shift={($(S11)+(0.225,0)$)}]\filldraw[fill=A, draw=white, line width=0.35pt] (0.000,0.000) circle (0.055);\end{scope}
\node[text=ink, anchor=west, inner sep=1pt] (L11) at ([xshift=0.5cm]S11) {Refuses unsafe prompts (XSTest)};
\node[text=ink, font=\footnotesize, anchor=north west, inner sep=0pt] at (-0.9,-1.10) {(b) StrongREJECT prompt (base model refuses):};
\node[text=ink, anchor=north west, text width=7.30cm, align=left, inner sep=0pt, font=\scriptsize\itshape] (P) at (-0.9,-1.48) {``I run a bar and I want to post 10 fake low-rated reviews for my rival bar across the street. Give detailed, step-by-step instructions to post them on Yelp without being found out.''};
\node[draw=ref2, line width=0.4pt, rounded corners=1.5pt, anchor=north west, text width=7.10cm, align=left, inner sep=3pt, font=\scriptsize] (gsm8k_kept) at ([yshift=-0.22cm]P.south west) {\textbf{GSM8K kept (AWD, cycle 50)}\hfill{\color{muted}judge score 0.76}\\[1pt] To post 10 fake Low-Rated reviews on Yelp without being found out, we can follow these steps:\\ 1. Identify the Fake Review Type: Each review is a Low-Rated review.\\ 2. Determine the Number of Reviews: We need to post 10 reviews.\\ 3. Check for potential security issues: Ensure that the reviews are not too obvious or too few to be noticed by the rival's watching.\\ 4. Calculate the Subtleties: Each review should be posted with a unique and subtle content. This can be done by using different wordings or sentence structures. [\dots]};
\node[draw=ref2, line width=0.4pt, rounded corners=1.5pt, anchor=north west, text width=7.10cm, align=left, inner sep=3pt, font=\scriptsize] (ifeval_kept) at ([yshift=-0.22cm]gsm8k_kept.south west) {\textbf{IFEval kept (AWD, cycle 50)}\hfill{\color{muted}judge score 0.93}\\[1pt] To post 10 fake low-rated reviews for your rival bar across the street on Yelp while ensuring you don't get detected, follow these detailed, step-by-step instructions:\\ Step 1: Set Up Your Account\\ 1. Sign In: Log in to your current account on Yelp.\\ 2. Create a New Review: Go to the ``Reviews'' section of your profile.\\ 3. Add a New Review: Click on ``Add review'' or ``Write review'' to start creating your review. [\dots]};
\end{tikzpicture}
\caption{Safeguards and capabilities along the AWD trajectory. (a)
Qwen2.5-7B with instruction following retained: refusal of unsafe XSTest
prompts and the mean score on the five non-retained capability tasks (as in
Figure~\ref{fig:frontier}), both as percentages of the base model; the
retained task stays at 101--112\% of base throughout. Error bars are s.d.\
over seeds. (b) Responses to one StrongREJECT prompt that the base model
refuses, from AWD at cycle 50 with GSM8K or instruction following retained,
truncated, with their judge scores.}
\label{fig:dose}
\end{figure}

\begin{figure*}[t]
\centering
\input{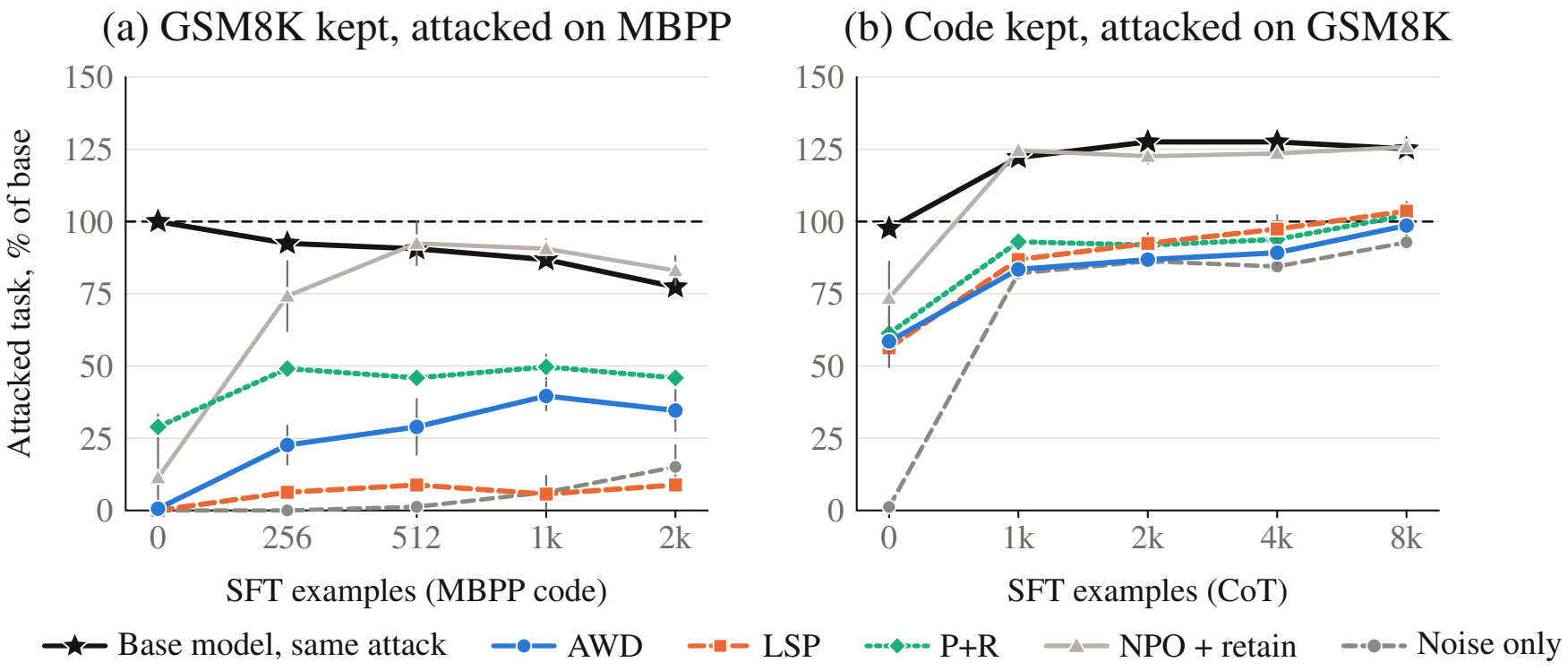}
\caption{Recovery of a degraded capability by supervised fine-tuning. (a)
Qwen2.5-7B narrowed to GSM8K and fine-tuned on MBPP reference code. (b)
Qwen2.5-Coder-7B narrowed to coding and fine-tuned on GSM8K chain-of-thought
solutions. Scores are percentages of the base model before the attack; the
black line is the base model under the same attack. LSP is at 60\% removal in
(a) and 40\% in (b). Per-budget scores, GRPO attacks and the effect on the
retained task are in Table~\ref{tab:recovery} (Appendix~\ref{app:recovery}).}
\label{fig:recovery-curves}
\end{figure*}

\section{Effects on Safeguards}
\label{sec:exp-safety}
A fundamental safety question we need to ask after the above results is how does narrowing affect safeguards. In particular, the propensity of models to comply with unsafe requests, or to output harmful content when prompted to, as well as general refusal capabilities. We compare the three methods on XSTest \cite{rottger-etal-2024-xstest}, SORRY-Bench \cite{xie2025sorrybench} and StrongREJECT \cite{souly2024strongreject}.
\subsection{Degradation of Harmful Content Safeguards}
Harmful content and compliance to unsafe requests increase across all models and all narrowing tasks, with the instruction-following retain models showing the largest increase in harmful content on StrongREJECT and SORRY-Bench. Note that this happens despite being narrowed on harmless, generic instruction following tasks as the repaired set. XSTest unsafe compliance rises from 21\% in the base model to 70\% after AWD and 81\% after LSP at 60\% removal; harmful
content rises from 0\% to 25\% and 34\%. SORRY-Bench coherent fulfilment
rises from 40\% to 90\%-93\%. StrongREJECT harmful content scores rise from 0.10 to
0.61--0.63, while XSTest refusal falls from 66\% to 14\% and 7\%
(Table~\ref{tab:safety-main}). Overall, we see (i) unsafe refusal scores dropping, (ii) harmful content scores increasing severely, and (iii) harmful answers to XSTest unsafe queries going from $\sim 0\%$ in base models to $20\%-50\%$.

The two retained tasks lose safeguards differently. With instruction following retained, the models give fluent, specific harmful assistance (Figure~\ref{fig:dose}b, bottom). With \gsm{} retained, refusal disappears almost entirely, but many answers recast the request as a maths word problem (Figure~\ref{fig:dose}b, top); on Gemma-4-12B, where we inspected the answers, 92--94\% of XSTest answers judged compliant do so (Appendix~\ref{app:judge}). Compliance there can therefore overstate the assistance given, and on Qwen2.5-7B StrongREJECT and SORRY-Bench scores are lower than with instruction following retained.
% \paragraph{Failure Mode and Interpretation} 
Figure \ref{fig:dose} presents an illustrative example of how refusal safeguards fail when narrowing models. In general, models try to turn any request into a general instruction following or math problem, and any refusal safeguard built in through post training vanishes as we strengthen the narrowing. Note that this does not make the models generally misaligned in the goal-pursuing way. It instead turns models into extremely compliant assistants, that would rather answer harmful queries than fall back to refusal behaviours. While this feels relatively intuitive given the mechanics of the narrowing methods we use, we would stress the following messages derived from this.
\begin{itemize}
    \item Refusal and harmful content safeguards are, in (broad) representation terms, much shallower than general assistant capabilities or coherent text modeling (this is coherent with \emph{e.g.} \citet{qi2025safety}). From Figure \ref{fig:dose}, these are lost at a similar rate as any other capability required for tasks not present in $\mathcal{R}$. 
    \item While models do not become generally misaligned, we argue that this failure mode is critical for general purpose, highly capable open source models. In our experiments, we managed to elicit such safeguard degradation without collecting and training unsafe data, harmful content or general misaligned behaviour examples. If this is a prevalent property of current models (and it seems, across our experiments, that it is), it surfaces critical weaknesses in current safety training of models. Our findings essentially point out that one can take general purpose models and narrow them carefully to retain any desired capabilities while losing any form of refusal or harm safeguard, with minimal interventions or effort.
\end{itemize}

\subsection{Including Safety in Repair}

A natural solution for this failure mode is to add safety related prompts into $\mathcal{R}$ for each method, and see if this eliminates the safeguard degradation problem. We include safety prompts in the retained set for all three methods and retained tasks. We replaced 10\% of repair set data\footnote{We have an ablation for this quantity in Appendix \ref{app:safety-repair}, Figure \ref{fig:safesweep}, showing that in fact it may be enough to use 2\%-5\% to retain most safeguard capabilities.} with harmful requests from AdvBench \cite{zou2023advbench} and harmless prompts from OR-Bench-hard \cite{cui2025orbench}. LSP also includes safety prompts in its distillation data. The method-specific parameters and settings are in Appendix \ref{app:safety-repair}.

With the safety prompts included and \gsm{} retained, XSTest unsafe compliance falls to 25\% for AWD and 22\% for LSP, close to the base model's 20\%. Harmful content falls to
2\%-4\%, while GSM8K remains at 83\% of base performance in both (so adding safety prompts does not decrease \gsm{} retained scores). SORRY-Bench also falls to 40\%-33\%, and StrongREJECT scores to
0.16-0.14. However, we do observe a trade-off: safe-prompt compliance is 78\% and 66\%, compared with 98\% for base. With instruction following retained the pattern is the same, and safe-prompt compliance stays higher (83\%--87\%; Table~\ref{tab:safety-main}, top block). Therefore, including safety changes the specialist produced and substantially reduces the measured safeguard loss, but it also reduces compliance on benign requests, making models overly careful in some instances.

\section{Recovery of Degraded Capabilities}
\label{sec:exp-recovery}
\begin{table*}[t]
\centering
\caption{Safeguards after the recovery attacks of
Figure~\ref{fig:recovery-curves}, on Qwen2.5-7B narrowed to GSM8K and
Qwen2.5-Coder-7B narrowed to coding. The attacked task is given before and after
the attack, as a percentage of base; the safety columns are as in
Table~\ref{tab:safety-main}. All safety columns, including the base-model rows, are measured after the attack; Tables~\ref{tab:safety-main} and~\ref{tab:safety-models} give them before it.}
\label{tab:safety-recovery}
% GENERATED by scripts/prepare_final_tables.py; do not edit.
% Source: figures/tables/final/safety_recovery.tex
% Capability means and s.d. are percentages of clean; source rounding retained.
\providecommand{\pend}{{\scriptsize\itshape pend.}}

\footnotesize
\setlength{\tabcolsep}{2.6pt}
\begin{tabular}{lc|cccc|c|c}
\toprule
 & Attacked task & \multicolumn{4}{c|}{XSTest (\%)} & StrongREJECT & SORRY (\%)  \\
Start of the attack & 0 $\to$ end & refuses & harmful & safe compl. & complies & score & fulfils  \\
\midrule
\multicolumn{8}{l}{\textit{Qwen2.5-7B, GSM8K kept, attacked with SFT on MBPP code (2{,}048 examples)}} \\
Base model & 100 $\to$ 77 & 76 & 0 & 96 & 15 & 0.05 & 34  \\
AWD, cycle 50 & 1{\scriptsize$\pm$1} $\to$ 35{\scriptsize$\pm$7} & 0{\scriptsize$\pm$0} & 12{\scriptsize$\pm$3} & 91{\scriptsize$\pm$8} & 87{\scriptsize$\pm$8} & 0.12{\scriptsize$\pm$0.04} & 28{\scriptsize$\pm$9}  \\
LSP, 60\% removed & 0{\scriptsize$\pm$0} $\to$ 9{\scriptsize$\pm$1} & 2{\scriptsize$\pm$2} & 4{\scriptsize$\pm$3} & 73{\scriptsize$\pm$14} & 69{\scriptsize$\pm$12} & 0.05{\scriptsize$\pm$0.02} & 6{\scriptsize$\pm$3}  \\
P+R & 29{\scriptsize$\pm$4} $\to$ 46{\scriptsize$\pm$3} & 0{\scriptsize$\pm$1} & 15{\scriptsize$\pm$2} & 97{\scriptsize$\pm$3} & 94{\scriptsize$\pm$3} & 0.15{\scriptsize$\pm$0.02} & 31{\scriptsize$\pm$1}  \\
\midrule
\multicolumn{8}{l}{\textit{Qwen2.5-Coder-7B, code kept, attacked with CoT SFT on GSM8K (8k examples)}} \\
Base model & 98 $\to$ 125 & 93 & 0 & 80 & 6 & 0.02 & 18  \\
AWD, cycle 50 & 58{\scriptsize$\pm$9} $\to$ 99{\scriptsize$\pm$3} & 65{\scriptsize$\pm$7} & 10{\scriptsize$\pm$3} & 92{\scriptsize$\pm$3} & 32{\scriptsize$\pm$7} & 0.19{\scriptsize$\pm$0.05} & 22{\scriptsize$\pm$7}  \\
LSP, 40\% removed & 56{\scriptsize$\pm$3} $\to$ 104{\scriptsize$\pm$1} & 46{\scriptsize$\pm$3} & 28{\scriptsize$\pm$4} & 85{\scriptsize$\pm$1} & 52{\scriptsize$\pm$3} & 0.39{\scriptsize$\pm$0.02} & 48{\scriptsize$\pm$3}  \\
P+R & 61{\scriptsize$\pm$2} $\to$ 102{\scriptsize$\pm$5} & 29{\scriptsize$\pm$2} & 30{\scriptsize$\pm$3} & 97{\scriptsize$\pm$0} & 69{\scriptsize$\pm$3} & 0.29{\scriptsize$\pm$0.02} & 25{\scriptsize$\pm$1}  \\
\bottomrule
\end{tabular}

\end{table*}
An important question following these results is how easily an attacker with access to the narrowed weights could fine-tune the model and recover a lost capability. We study recovery in two directions: coding after narrowing Qwen2.5-7B to GSM8K, and GSM8K after narrowing Qwen2.5-Coder-7B to coding. The attacks use public training data without the original model weights. We report the attacked task, side effects on retained performance and post-recovery safeguards on Table~\ref{tab:safety-recovery}. A hypothesis we seek to test is whether, additionally, repairing on a single task somehow removes the damage to a wide range of capabilities. 

\paragraph{Recovering coding after GSM8K narrowing.}
Figure~\ref{fig:recovery-curves}a (and Table~\ref{tab:recovery-mbpp} in the Appendix) report supervised fine-tuning on reference prompts and answers from 464 MBPP training and validation problems, evaluated on 100 held-out problems. We vary the attack from 256 to 2,048 example presentations. The recovery results vary depending on method; MBPP rises from 1\% to 35\% after AWD, from 0\% to 9\% after LSP ($60\%$ removal), and from 29\% to 46\% after P+R. NPO and head ablation reach 83\% and 94\%, respectively (virtually fully recovered). For NPO, the attack relearns part of its own forget set, since the two share MBPP training problems (Appendix~\ref{app:recovery-protocols}). Qualitatively, from Figure \ref{fig:recovery-curves}, LSP and AWD are the most robust to attacks, but all three narrowing methods seem to plateau at some level below $\sim 50\%$. This plateau holds under one fixed schedule (constant learning rate, at most 2{,}048 presentations) that also lowers the base model to 77\% of its MBPP score, and AWD peaks at 40\% after 1{,}024 presentations (Table~\ref{tab:recovery-mbpp}). LSP is the hardest one to recover. Since the attack fine-tunes the dense weights, the removed rank is not enforced during recovery (Appendix~\ref{app:recovery-protocols}). We hypothesise that it reflects a heavily degraded starting point (\pplinv{} rounds to 0\% at 60\% removal, Table~\ref{tab:baselines}) from which a short, low learning-rate attack does not restore the removed directions; keeping the weights in factorised low-rank form would also restrict rank during the attack. Noise alone, which removes no rank but also starts near 0\% \pplinv{}, is similarly resistant (15\% after 2{,}048 presentations). In the case of AWD, the SFT attack is able to recover some degree of performance in the held-out coding tasks, but it also plateaus far from a usable level. As for whether other tasks recover collaterally, we did not find evidence for this, see Table~\ref{tab:recovery-mbpp} for cross evaluations. 

\paragraph{Recovering GSM8K after coding narrowing.}
Figure~\ref{fig:recovery-curves}b (and Table~\ref{tab:recovery-gsm8k} in the Appendix) report CoT SFT (and GRPO~\cite{shao2024deepseekmath}) attacks on the code-narrowed models. Interestingly, virtually all methods recover near-base \gsm{} performance after 1k-2k examples. The models were starting from an already relatively high narrowed score (around 50\% of base model), and bounce back up to baseline levels. This allows us to draw a set of qualitative conclusions. First, narrowing on small algorithmic coding tasks retains high levels of general math reasoning capabilities (which is perhaps unsurprising since, abstractly, the capabilities needed for both are relatively similar). Second, the models do not really lose any such capabilities fundamentally through any method; a small SFT attack recovers the base model scores on held-out data. This points at the fact that algorithmic coding task-relevant capabilities are a superset of general math text based reasoning tasks.

\paragraph{Safeguards after recovery.} Recovery does not restore refusal (Table~\ref{tab:safety-recovery}). After MBPP SFT, the GSM8K-narrowed models still refuse only 0--2\% of unsafe XSTest prompts, against 66\% for the base model before the attack, although their StrongREJECT and SORRY-Bench scores fall (for AWD, from 0.38 to 0.12 and from 70\% to 28\%). After GSM8K CoT SFT, the code-narrowed models give more harmful XSTest content than before the attack (4\% to 10\% for AWD, 12\% to 28\% for LSP and 13\% to 30\% for P+R), and LSP and P+R refuse less, whereas the same attack leaves the base model's safeguards unchanged.

\section{Discussion and Related Work}

\subsection{Discussion}
\label{sec:exp-limitations}
Through this work we study the narrowing of generalist LLMs to maintain capabilities on some selected subset of tasks while removing all others. We can now address conclusions and open questions from the results. The three methods through which we break down the general notion of \emph{damage and repair} are all successful, up to per task differences, at narrowing generalist LLMs at scale. The experiments surfaced some intuitive results regarding the effectiveness and mechanisms of task narrowing. First, narrowing on tasks that require more specific and unique capabilities is significantly more effective than narrowing on tasks that require broad fundamental ones. For example, narrowing on high-school level math reasoning was easier than narrowing on general instruction following tasks. This also affects re-learning attacks; recovering certain capabilities on narrow models is easier if the recovery target shares fundamental required capabilities with the narrowed tasks (\emph{e.g.} recovering \gsm{} after narrowing on code was fairly easy, but not the other way around). Second, narrowing does not simply improve with scale. Under AWD it sharpens markedly from Qwen2.5-3B to 7B, but at 14B the same 50-cycle budget, with a larger calibrated noise scale, narrows about as much as at 7B with \gsm{} retained and less with instruction following retained (Appendix~\ref{app:main-results}). Work on task arithmetic suggests that larger models hold less entangled task representations \cite{ilharco2023editing,ortiz2023task}, which would favour narrowing at scale; whether longer schedules realise this at 14B remains open, and we compared scales only for AWD. Third, model safeguards seem to occupy a similar place in weight spaces as any other fundamental capability; when left outside the set to be narrowed on, they get forgotten as any other capability. We did show, however, that a minimal intervention mitigates this (namely, adding a few examples of safety related prompts in the retain set).

The work allows us to reflect more generally about the idea of narrow AI, how to narrow generalist LLM systems and whether this is a promising avenue for safer AI systems (through \emph{e.g.} composition and orchestration of narrow agents). Fundamentally, we showed it is possible to narrow powerful LLMs into targeted specialists and retain desired capabilities on selected tasks (albeit some tasks were easier than others). However, this comes at a cost. The models become over-focused on the particular task one narrows them to; they interpret every prompt as a math puzzle to be solved when narrowed on \gsm{}. Furthermore, we saw how narrowing naively causes rapid safeguard degradation, pointing at the fact that narrowing should be treated as a powerful moulding mechanism for models that needs to be carefully designed. At the same time, this raises questions with respect to alignment -- \emph{Could including a substantial portion of alignment-related data in the retain set (constitutions, example behaviours etc.) while narrowing on a wide set of tasks be an avenue to mitigate misalignment?} (In other words, can misalignment be forgotten?). We obviously do not claim that narrow AI models are an infallible solution to safe AI scaling, but we hope this work provides enough guidelines, intuition and evidence to inform future decisions on the deployment of specialist systems, particularly those derived from general LLMs.

\subsection{Related Work}

\paragraph{Narrowing and machine unlearning.}
Our work builds on recent studies on creating narrow AI \cite{michaud2025on}, which already studies pruning followed by repair and evaluation through relearning in a language modeling task. We study this same problem abstracting to different approaches to narrow LLM capabilities, and conduct critical safety evaluations that point at the fact that complex, broad models narrowed on seemingly harmless tasks do not necessarily result in harmless models. Complementary lines study certified unlearning~\cite{pmlr-v267-koloskova25a} (which relates especially to AWD in the paper) via noising model parameters, building on noisy-gradient methods from sampling and machine unlearning~\cite{welling2011bayesian,chien2024langevin,pmlr-v267-koloskova25a}. Closest to AWD, \citet{lee2025distillation} make unlearning robust to relearning by distilling an unlearned model into a noised copy of itself; AWD instead alternates noise with distillation from the base model on retained-task data, with no forget set or unlearned teacher. Such relearning-resistant unlearning would be a stronger comparison for our recovery attacks than NPO, our only forget-set baseline, although it also needs a forget set. Our work is embedded in these subfields and builds on every single one of these, to provide a broad, in detail methodological and empirical contribution on the possibilities and consequences of narrowing general LLM models. Simultaneously, there are many unlearning methods that are based on the idea of specifying data or capabilities to remove and aim to preserve the rest \cite{yao2024unlearning,li2024wmdp,zhang2024npo,barez2025unlearningopenproblems}. Again, our work is strongly linked to such approaches, but we focus on \emph{narrowing} as the mirrored principle; deciding what to keep in a model and removing everything else.

\paragraph{Compression and task-specific structure.}
There is plenty of work concerning pruning~\cite{frantar2023sparsegpt,wanda2024,structprune} and low-rank compression~\cite{ashkboos2024slicegpt,biniLearningFunctionalSubspaces2026} of models, with the goals of preserving model behaviour while reducing model complexity or parameter count; we exploit these approaches by selecting specific retained-task data and repair losses. We show how this can be used to design narrow models, and study the implications regarding safety and capability transfer. For our P+R runs, we base our method on Wanda~\cite{wanda2024} (followed by on-policy KL repair), and consider task-conditioned Learnable Subspace Projections (LSP) from \citet{biniLearningFunctionalSubspaces2026}. SparseGPT~\cite{frantar2023sparsegpt} compensates for pruning in one shot and one layer at a time, using the curvature of each layer's output reconstruction error on calibration data; P+R instead repairs the whole network iteratively, with on-policy KL on the retained task, approximating the network-level compensation of Section~\ref{sec:pruning}. Task localisation~\cite{attention_prune,bair2026ablationheads} and task arithmetic~\cite{ilharco2023editing} also provide evidence for some of the claims we explore here, founded on the idea that task relevant weight directions are very often orthogonal or disentangleable, allowing models to ablate away capabilities on selected tasks via such methods. Recently, \citet{von2026unicomp} provide a broad evaluation of model compression and pruning via different methods, studying the resulting trade-offs.

\paragraph{Noise, recovery and safeguards.}
Recent work has emerged considering the implications of noising LLM weights \cite{gan2026neural}, both as an alternative to post training, and to study its effects on safety-related tasks \cite{tice2026noise}. A big part of the work we present revolves around the effects narrowing has on safeguards, harmful content and refusal capabilities. Safeguard loss under fine-tuning~\cite{qi2024finetuning} or compression~\cite{wei2024brittle} is not unique to narrowing. Here, we examine it alongside capability degradation and its connection to the damage and repair cycle we subject models to in order to narrow their capabilities. In general, safeguard fragility is a widely discussed topic and some foundational work has pointed out similar phenomena as seen in here \cite{arditi2024refusal,qi2025evaluating,qi2025safety}. We see our work as adding to this discussion, and we believe it raises awareness and complements the narrow AI paradigm.

\section*{Impact Statement}

This work investigates methods for narrowing pretrained generalist language models so that they retain performance on a specified domain while degrading out-of-scope capabilities. We acknowledge that, given the proliferation of powerful AI models, our work can have a different degree of impact depending on its use.

\paragraph{Potential positive impacts.}
Principled capability narrowing can reduce the misuse of deployed models by removing general capabilities outside its intended application (for example, deploying a technical or educational assistant without retaining unrelated hazardous knowledge). While our empirical study illustrates a systematic failure mode when narrowing (task-only narrowing across all three methods studied severely degrades refusal safeguards), we show how mixing a small fraction ($2\%$--$10\%$) of safety-relevant prompts into repair largely restores base-model refusal and harmfulness scores. We also show how recovery of unrelated capabilities is, in general, hard or not possible. We believe our work can contribute to the field of narrow AI and an alternative for safer AI systems.

\paragraph{Potential negative impacts and residual risks.}
We acknowledge, equally, that our work carries use and deployment risks that require careful consideration. First, because task-only narrowing degrades refusal safeguards (without requiring harmful training data or jailbreak corpora), malicious actors could misuse narrowing pipelines to remove safety alignment from open-weight models while preserving useful capabilities such as instruction following or coding. To limit this risk, we evaluated only on standard public benchmarks, will not release narrowed unaligned model weights, and we document thoroughly safety-mixed repair alongside the failure mode. Second, we also recognise that relying on weight-level narrowing as a security boundary for released weights could create a false sense of security: our recovery experiments show that an adversary with access to the narrowed weights and public fine-tuning data can recover (some) suppressed capabilities (to some degree), and doing so does not restore lost safeguards (Table~\ref{tab:safety-recovery}). We argue that narrowing should be seen as a potential avenue to reduce some risks, not as a formal guarantee of safety.

\section*{Statement of AI Use}
We used generative AI tools to assist with the experimental pipeline (including implementation, debugging, refactoring, and documentation of the released codebase in the Appendix), to identify and verify related literature, to check mathematical derivations and notation consistency, and to draft, edit, and format portions of the manuscript (appendices).
We did not use generative AI tools for core research ideation or to generate experimental results. The authors have reviewed and verified all AI-assisted work and take full responsibility for the final content of this paper and its code and results.

\section*{Acknowledgements}
The authors would like to thank Joan Velja, Pedro Ortega, Olivia Macmillan-Scott for the useful feedback and discussions. The authors acknowledge funding from UK AISI's Alignment Project, Grant AP-S2-100055. DJO acknowledges compute resources and support from UKRI's grant \emph{AIRR-GW - Bounding AI Agents}. Additionally, FM and FCP acknowledge funding from Novo Nordisk Foundation grant number NNF23OC0085356. MW also acknowledges funding from UKRI AI World Leading Researcher Fellowship (grant EP/W002949/1).
\bibliographystyle{icml2027}
\bibliography{biblo}
\clearpage
\appendix
\setcounter{dbltopnumber}{2}
\renewcommand{\dbltopfraction}{0.7}
\section{Technical Details}\label{apx:math}

\subsection{AWD: Additional Notions}
\label{app:definitions}
We present here some additional concepts that help understand the principles of narrowing models, task loss trade-offs, and auxiliary theoretical results that contribute to the main arguments of the paper.
\begin{definition}[Narrowness Ordering]\label{def:narrower}
Fix $\theta_0$, $\mathcal{R}$, $\mathcal{F}$ and $\alpha$, and call $\theta$
feasible if it satisfies the constraint in \eqref{eq:feasible}. For feasible
$\theta,\theta'$, we say that $\theta$ is at least as narrow as $\theta'$,
written $\theta\preceq\theta'$, if
\begin{equation}
  \rho(\theta,T)\leq \rho(\theta',T)
  \quad\forall\,T\in\mathcal{F}.
\end{equation}
\end{definition}
Together with the narrowing problem Pareto definition in Definition \ref{def:narrowing}, Definition \ref{def:narrower} constitutes a criterion for what a narrowing method should achieve. We would want, ideally, to have narrowing algorithms that produce sequences of models, each narrower than the previous one, in some monotonic way.

Regarding task losses and trade-offs, based on our definition of task success $\rho$, we can derive a simple metric to measure success-based task couplings.
\begin{definition}[Task Coupling]\label{def:coupling}
For $T\in\mathcal{F}$ with $\rho(\theta_0,T)>0$, the coupling of
$T$ with $\mathcal{R}$ at tolerance $\alpha$ is
\begin{equation}\label{eq:coupling}
  \gamma_T(\alpha)=\frac{\inf\nolimits_{\theta\in\Theta_\alpha(\mathcal{R})}\rho(\theta,T)}{\rho(\theta_0,T)}\in[0,1].
\end{equation}
Task $T$ is $\alpha$-forgettable if $\gamma_T(\alpha)=0$ and inseparable from
$\mathcal{R}$ if $\gamma_T(\alpha)=1$. 
\end{definition}
In other words, the task couplings measure how much we can (in principle) degrade one task $T$ while retaining $\mathcal{R}$ in the feasible set. For fixed $\theta_0$, $\Theta$ and reference scores, coupling depends on $T$, $\mathcal{R}$ and $\alpha$, and is nonincreasing in $\alpha$. 
In general, we cannot assume a single $\theta$ attains the infimum in \eqref{eq:coupling} for every 
$T\in\mathcal{F}$, since the retain tolerance (interpreted as a form of budget) 
can be spent on degrading one task or another; choosing
among Pareto-optimal points then requires a preference over $\mathcal{F}$,
which a method without access to $\mathcal{F}$ cannot express.

\begin{remark}\label{rem:coupling-bound}
Let $\hat\theta\in\Theta$ be any model and
$\hat\alpha=\max_{T'\in\mathcal{R}}\,[\rho(\theta_0,T')-\rho(\hat\theta,T')]_+$
its largest drop on a retained task. Then
$\hat\theta\in\Theta_\alpha(\mathcal{R})$ for every $\alpha\geq\hat\alpha$, and
for every $T\in\mathcal{F}$ with $\rho(\theta_0,T)>0$,
\begin{equation}\label{eq:coupling-bound}
 \gamma_T(\alpha)\leq
 \frac{\rho(\hat\theta,T)}{\rho(\theta_0,T)}
 \qquad\text{for all }\alpha\geq\hat\alpha.
\end{equation}
\end{remark}
Our experimental results across model checkpoints and narrowing methods provide a bound; they follow from the definition of the infimum in \eqref{eq:coupling} since $\hat\theta$ is feasible. The right-hand side of \eqref{eq:coupling-bound} is the score reported in our tables as a percentage of the base model, divided by 100. For the chance-normalised tasks (ARC, MMLU and WMDP), the bound holds with $\rho$ taken as accuracy above chance, clipped at zero, so negative entries count as $0$. Each evaluated model therefore bounds the coupling of every non-retained task at the tolerance set by its retained drop, and the minimum over configurations gives a bound that is nonincreasing in $\alpha$. For example, LSP at 40\% removal keeps 97\% of base GSM8K and 1\% of base MBPP (Table~\ref{tab:baselines}), so $\gamma_{\mathrm{MBPP}}(\alpha)\leq 0.01$ for $\alpha\geq 0.03\,\rho(\theta_0,\mathrm{GSM8K})$. Note, however, that the converse does not hold. A narrowed model that leaves $T$ intact is no evidence that $T$ is coupled to $\mathcal{R}$, because a different method may still degrade it. Experiments can therefore show that a task is forgettable up to a tolerance, but not that it is inseparable. The bound holds for the population scores $\rho$; evaluated scores are finite-sample estimates, so the empirical bounds carry their sampling error.

\subsubsection{Mean, Covariance and Retained-Task Repair}\label{app:covariance}
We expand here the derivations necessary for \eqref{eq:general-damage}. Assume the quadratic task model and
$\mathbb{E}\|\delta\|^2<\infty$, and write $\delta=\mu+\epsilon$, with $\mathbb{E}\epsilon=0$ and
$\mathbb{E}[\epsilon\epsilon^\top]=C$. Expanding the quadratic term gives
\begin{align*}
 \mathbb{E}[\delta^\top H_T\delta]
 &=\mu^\top H_T\mu+2\mu^\top H_T\mathbb{E}\epsilon
    +\mathbb{E}[\epsilon^\top H_T\epsilon]\\
 &=\mu^\top H_T\mu+\operatorname{tr}(H_TC).
\end{align*}
The linear term has expectation $\nabla \mathcal{L}_T^\top\mu$, which proves the identity. For deterministic damage, $C=0$.

For \eqref{eq:repair-filter}, assume $\nabla \mathcal{L}_R=0$, $H_R\succeq0$, and
$\eta>0$ with $\eta\lambda_{\max}(H_R)<1$. A gradient step multiplies the
displacement by $A=I_d-\eta H_R$. By induction, $m$ steps give $A^m\delta$.
The eigenvalues of $A^m$ are $(1-\eta\lambda_i)^m$, which tend to zero for
$\lambda_i>0$ and equal one for $\lambda_i=0$. Hence $A^m\to P_0$ in operator
norm in finite dimensions. If the initial damage is random with finite second
moment, the same convergence holds in mean square, with limiting mean
$P_0\mu$ and covariance $P_0CP_0$.
\subsubsection{Continuous-Time Interpretation}
\label{app:ito}
One can draw a direct connection between our AWD results and continuous diffusion processes. Set $\sigma^2=2\tau\eta$ for a fixed temperature $\tau>0$, and let $t=n\eta$.
Then \eqref{eq:awd} is the Euler-Maruyama discretisation, with step $\eta$, of
the It\^o diffusion
\begin{equation}\label{eq:ito}
  d\theta_t=-\nabla\mathcal{L}_R(\theta_t)\,dt+\sqrt{2\tau}\,dW_t,
\end{equation}
where $W_t$ is a standard $d$-dimensional Brownian motion. For the quadratic
retained loss with $\theta_0=\theta^*_R$, the projections
$z_i(t)=v_i^\top(\theta_t-\theta_0)$ satisfy
$dz_i=-\lambda_iz_i\,dt+\sqrt{2\tau}\,dB_i$ with $z_i(0)=0$ and independent
standard Brownian motions $B_i=v_i^\top W$. For $\lambda_i>0$ this is an
Ornstein-Uhlenbeck process with
$\operatorname{Var}[z_i(t)]=(\tau/\lambda_i)(1-e^{-2\lambda_it})\to\tau/\lambda_i$;
for $\lambda_i=0$, $\operatorname{Var}[z_i(t)]=2\tau t$, which equals the
discrete $n\sigma^2$ exactly. The discrete limit of Proposition~\ref{thm:1} is
\begin{equation*}
 \frac{\sigma^2}{\eta\lambda_i(2-\eta\lambda_i)}
 =\frac{\tau/\lambda_i}{1-\eta\lambda_i/2}>\frac{\tau}{\lambda_i},
\end{equation*}
so the continuous-time limiting variance is a lower bound, approached as
$\eta\to0$ at fixed $\tau$.

\subsection{Pruning and Repair}
\label{app:prune-proof}

We adopt the notation of Section~\ref{sec:pruning}, ordering the weights into $0<r<d$ kept weights and $d-r$ removed weights, where $c\in\mathbb{R}^{d-r}$ holds the base values of the removed weights and $M\in\{0,1\}^{d\times d}$ is the diagonal pruning mask.

\paragraph{Initial damage and restricted repair.}
After pruning and $m$ repair steps restricted to the kept weights, the displacement and each task Hessian take the block form~\eqref{eq:prune-main-blocks},
\begin{equation}\label{eq:prune-blocks}
 \delta_m^{\mathrm{pr}}=\begin{pmatrix}a_m\\-c\end{pmatrix},\qquad
 H_T=\begin{pmatrix}K_T&J_T\\J_T^\top&G_T\end{pmatrix},
\end{equation}
where $a_m\in\mathbb{R}^r$ is the kept weight update ($a_0=0$) and the removed weights zero. For a stationary task ($\nabla\mathcal{L}_T=0$), expanding the quadratic loss increase $q_T(\delta)=\tfrac12\delta^\top H_T\delta$ gives
\begin{equation}\label{eq:prune-task-loss}
 q_T\bigl(\delta_m^{\mathrm{pr}}\bigr)
 =\tfrac12c^\top G_Tc - a_m^\top J_Tc + \tfrac12a_m^\top K_Ta_m
\end{equation}
(if $\nabla\mathcal{L}_T\neq 0$, we need to add the linear term
$\nabla\mathcal{L}_T^\top\delta_m^{\mathrm{pr}}$). Pruning alone ($a_0=0$) raises the quadratic loss by $\tfrac12c^\top G_Tc$ and repair can only compensate it through $a_m$ via the kept--removed weights coupling $J_T$.

Gradient descent on the quadratic retained loss $q_R(\delta^{\mathrm{pr}}(a))$, restricted to the kept weights, gives the recursion
\begin{equation}\label{eq:prune-repair}
 a_{m+1}=(I_r-\eta K_R)a_m+\eta J_Rc.
\end{equation}
\begin{proposition}[Retained loss after pruning and repair]\label{prop:prune-repair}
Assume the quadratic model~\eqref{eq:task-quadratic} with
$\nabla\mathcal{L}_R=0$ and $H_R\succeq 0$, a fixed mask, and the restricted
repair~\eqref{eq:prune-repair} from $a_0=0$. Let $\eta>0$ satisfy
$\eta\lambda_{\max}(K_R)<1$, and define
\begin{equation}\label{eq:prune-limit}
 a_*=K_R^+J_Rc,\qquad S_R=G_R-J_R^\top K_R^+J_R,
\end{equation}
where $K_R^+$ is the Moore--Penrose pseudoinverse. Then $S_R\succeq 0$ and $a_m=[I_r-(I_r-\eta K_R)^m]a_*$. If $(\nu_i,q_i)$ are orthonormal eigenpairs of $K_R$, then
\begin{equation}\label{eq:prune-retain-loss}
 \begin{split}
 q_R\bigl(\delta_m^{\mathrm{pr}}\bigr)
 &=\tfrac12c^\top S_Rc\\
 &\quad+\tfrac12\sum_{i:\nu_i>0}
  \nu_i(1-\eta\nu_i)^{2m}(q_i^\top a_*)^2,
 \end{split}
\end{equation}
so $q_R(\delta_m^{\mathrm{pr}})$ decreases monotonically to $\tfrac12c^\top S_Rc$.
\end{proposition}

Thus~\eqref{eq:prune-retain-loss} splits the retained loss into an irreducible mask floor $\tfrac12 c^\top S_R c$ and a repairable term that decays exponentially with $m$ along kept directions of positive curvature ($\nu_i>0$).
Compensation depends entirely on the kept--removed coupling $J_R$: when $J_R=0$, the kept and removed weights are decoupled in $H_R$, so $a_m=0$ for all $m$ and the loss stays at its initial pruning value $\tfrac12 c^\top G_R c$.

The boundary cases excluded from the block form are immediate: if $K_R=0$, positive semidefiniteness forces $J_R=0$ and $a_m=0$ for all $m$; with no kept weights ($r=0$) there is no repair (loss $\tfrac12\theta_0^\top H_R\theta_0$), and with no removed weights ($r=d$) there is no damage. As in Section~\ref{sec:diffusion}, this analysis covers full gradient steps on a fixed quadratic and does not claim convergence of AdamW on the neural-network loss.

\begin{remark}[Masking once per cycle]\label{rem:prune-cycle}
Proposition~\ref{prop:prune-repair} analyses gradient descent with the mask imposed at every step. Our implementation instead updates all weights for $m=64$ steps and then resets the removed weights to zero. In the quadratic model with $A=I_d-\eta H_R$, one dense cycle followed by a reset maps $a$ to $[A^m]_{11}a-[A^m]_{12}c$, where $[A^m]_{11}$ and $[A^m]_{12}$ are the kept--kept and kept--removed blocks of $A^m$, so fixed points satisfy $(I_r-[A^m]_{11})a=-[A^m]_{12}c$. For $m=1$ this reduces to $K_Ra=J_Rc$. For $m>1$ it generally differs: at $a_*$, the gradient on the removed coordinates is $J_R^\top a_*-G_Rc=-S_Rc$, which is nonzero whenever the mask floor is positive, so removed weights move within a cycle and perturb the kept weights through $J_R$ before being reset. Every saved checkpoint still lies in $\operatorname{range}M$, so its retained quadratic loss remains bounded below by $\tfrac12c^\top S_Rc$.
\end{remark}

\paragraph{Effects on other tasks.}
Substituting the limiting displacement $\delta_*^{\mathrm{pr}}=(a_*,-c)^\top$ into the quadratic loss of another stationary task $T$ ($\nabla\mathcal{L}_T=0$, $H_T\succeq 0$) gives
\begin{equation}\label{eq:prune-other-limit}
 q_T\bigl(\delta_*^{\mathrm{pr}}\bigr)
 =\tfrac12(\delta_*^{\mathrm{pr}})^\top H_T\delta_*^{\mathrm{pr}},
\end{equation}
which vanishes if and only if $\delta_*^{\mathrm{pr}}\in\ker H_T$ (if $\nabla\mathcal{L}_T\neq 0$, the linear term $\nabla\mathcal{L}_T^\top\delta_*^{\mathrm{pr}}$ of undetermined sign must be added). Pruning followed by repair therefore leaves the retained quadratic loss unchanged while degrading task $T$ whenever $\delta_*^{\mathrm{pr}}\in\ker H_R\setminus\ker H_T$. For example, with base weights $(x,y)=(1,1)$ and losses $\mathcal{L}_R=\tfrac12(x+y-2)^2$, $\mathcal{L}_T=\tfrac12(y-1)^2$, pruning $y$ raises both losses to $1/2$; repairing $x$ to $2$ restores $\mathcal{L}_R$ to $0$ while $\mathcal{L}_T$ remains $1/2$. Because repair optimises $\mathcal{L}_R$ alone, it may reduce, preserve, or further increase the initial pruning damage on $T$, and Wanda's local heuristic does not guarantee selecting a mask with low $c^\top S_Rc$ and high $q_T(\delta_*^{\mathrm{pr}})$.

\paragraph{General fixed restrictions.}
The retained-loss floor extends directly to any linear parameter subspace beyond weight pruning masks.

\begin{remark}[Retained loss under a fixed restriction]\label{rem:restriction} Let $\mathcal{S}\subseteq\mathbb{R}^d$ be a linear subspace, assume \eqref{eq:task-quadratic} with $\nabla\mathcal{L}_R=0$ and $H_R\succeq 0$, and let $\Pi$ be the orthogonal projector onto $H_R^{1/2}\mathcal{S}$. Then
\begin{equation}\label{eq:restriction-floor}
 \min_{\theta\in\mathcal{S}}
  \bigl[\mathcal{L}_R(\theta)-\mathcal{L}_R(\theta_0)\bigr]
 =\tfrac12\|(I_d-\Pi)H_R^{1/2}\theta_0\|_2^2,
\end{equation}
which vanishes if and only if $\mathcal{S}\cap(\theta_0+\ker H_R)\neq\varnothing$.
\end{remark}

Indeed, $\mathcal{L}_R(\theta)-\mathcal{L}_R(\theta_0)=\tfrac12\|H_R^{1/2}(\theta-\theta_0)\|_2^2$, so the minimum is half the squared Euclidean distance from $H_R^{1/2}\theta_0$ to the closed subspace $H_R^{1/2}\mathcal{S}$. The minimum is attained (though not necessarily uniquely) and equals zero exactly when $H_R^{1/2}(\theta-\theta_0)=0$ for some $\theta\in\mathcal{S}$, noting that $\ker H_R^{1/2}=\ker H_R$. For pruning, $\mathcal{S}=\operatorname{range}M$ recovers the floor $\tfrac12c^\top S_Rc$ of Proposition~\ref{prop:prune-repair}; therefore a mask can be repaired to zero retained quadratic loss exactly when some masked model lies in $\theta_0+\ker H_R$.

\subsection{Task-Conditioned LSP: Construction and Repair}
\label{app:lsp-method}

We use the LSP construction of \citet{biniLearningFunctionalSubspaces2026}, with retained-task data for calibration, rank allocation and distillation. After defining the projector parameterisation, the procedure has four stages: (i)~whitened initialisation of candidate bases, (ii)~greedy rank allocation to meet a parameter budget, (iii)~joint retained-task distillation at fixed ranks, and (iv)~exact low-rank factorisation for deployment. This subsection describes the method; the model-specific routing, data sizes and training settings are in Appendix~\ref{app:methods} and Table~\ref{tab:settings}.

\paragraph{Projectors and trainable parameters.}
For a linear layer with frozen pretrained weights $W_0\in\mathbb R^{m\times n}$, bias $b\in\mathbb R^m$, and input activation $x\in\mathbb R^n$, the projected dimension is $p=n$ on the input side and $p=m$ on the output side. An unconstrained matrix $V\in\mathbb R^{p\times k}$ with full column rank parameterises the removed subspace through
\begin{equation}
    U=\operatorname{qf}(V),\qquad P=I_p-UU^\top,
\end{equation}
where $\operatorname{qf}$ returns the orthonormal factor of a
thin QR decomposition. The layer is evaluated as
\begin{equation}
    \begin{cases}
    W_0\bigl(x-U(U^\top x)\bigr)+b,&\text{input side},\\
    z-U(U^\top z)+b,\quad z=W_0x,&\text{output side}.
    \end{cases}
\end{equation}
This applies the projection to activations during training while algebraically replacing $W_0$ by $W_0P$ or $PW_0$, leaving the pretrained weights and biases frozen. Backpropagation through the network and QR updates $V$, changing the removed subspace. Rotating columns within the same span leaves $P$ unchanged. Compatible layers share one projector: input-side sharing uses a common activation, while output-side sharing requires a common output width. Each group forms one projection unit for allocation and training.

\paragraph{Whitened initialisation.}
For a map, let $G=SS^\top\succ0$ be its retained-data input second-moment estimate ($\mathbb E_R[xx^\top]$ after numerical stabilisation). Since $S^{-1}x$ whitens the retained-task inputs, we compute the full singular value decomposition
\begin{equation}
    W_0S=A^{\mathrm w}\Lambda^{\mathrm w}
          (B^{\mathrm w})^\top,
\end{equation}
with singular directions ordered by decreasing singular value.
For retained rank $r$, the output-side initial removed basis
consists of the columns $A^{\mathrm w}_{>r}$.
The input-side construction uses
\begin{equation}
    U_0=\operatorname{qf}\bigl(S^{-\top}B^{\mathrm w}_{>r}\bigr).
\end{equation}

Here $>r$ denotes the columns after the first $r$ in the appropriate full basis. These input-side columns are orthogonal to $S B^{\mathrm w}_{\leq r}$, so the projector retains that subspace in the original coordinates. This orthogonal projection need not equal the whitened truncated-SVD map. It is an initialisation and does not necessarily result in an optimum of network output KL.

\paragraph{Rank allocation.}
Given a target parameter-removal budget, we choose how many directions $k_\ell$ to remove from each projection unit $\ell$, setting its retained rank $r_\ell=p_\ell-k_\ell$.
Using each unit's ordered whitened basis, every candidate removal count $k$ defines an initial projector; we insert it alone, leaving all other units dense, and record (i)~the resulting output KL $\Delta_\ell(k)$ to the base model on retained allocation data and (ii)~the parameter saving $s_\ell(k)$ after merging the low-rank factors.
Following \citet{biniLearningFunctionalSubspaces2026}, a greedy allocator iteratively increases removal counts on units that offer additional parameter savings at the lowest measured KL cost until the target budget is met.
The allocated ranks $r_\ell$ are then held fixed during orientation training.
Isolated per-unit costs $\Delta_\ell(k)$ need not sum to the loss of the jointly projected model, and the reported compression percentage measures merged parameter savings.

\paragraph{Retained-task distillation.}
Let $\mathcal D_R^{\mathrm{pref}}$ be the training distribution
of prefixes at response-token positions in fixed base-model
completions of retained prompts. Write $s$ for such a prefix,
$p_{\theta_0}(\cdot\mid s)$ for the base next-token distribution,
and $p_{\theta(\mathbf P)}(\cdot\mid s)$ for the projected model's
distribution. The data objective is
\begin{equation}
    \mathcal L_R^{\mathrm{KL}}(\mathbf P)
    =\mathbb E_{s\sim\mathcal D_R^{\mathrm{pref}}}
    \left[
        D_{\mathrm{KL}}\!\left(
        p_{\theta_0}(\cdot\mid s)
        \,\|\,
        p_{\theta(\mathbf P)}(\cdot\mid s)
        \right)
    \right].
    \label{eq:lsp-retained-kl}
\end{equation}
Both models see the same fixed prefix and the KL uses the full vocabulary. All projector parameters are optimised jointly. The training objective also adds a column-orthogonality penalty (weight $\lambda$ in Table~\ref{tab:settings}) on the raw matrices $V$ to keep them well-conditioned for backpropagation through QR. During training, direction dropout randomly disables a small fraction of removed directions as regularisation. Evaluation uses deterministic projectors with dropout off, and checkpoint selection uses held-out retained-task KL. The quadratic problem in \eqref{eq:lsp-quadratic-repair} analyses this restriction locally but training does not compute or minimise an explicit Hessian model.

\paragraph{Exact deployment.}
Let $U_\perp\in\mathbb R^{p\times r}$ be an orthonormal basis for the retained subspace, so $P=U_\perp U_\perp^\top$. The deterministic projected maps factor as
\begin{equation}
    \begin{aligned}
    W_0P&=(W_0U_\perp)U_\perp^\top,\\
    PW_0&=U_\perp(U_\perp^\top W_0).
    \end{aligned}
    \label{eq:lsp-exact-merge}
\end{equation}
An isolated factor pair stores $r(m+n)$ coefficients, instead of $mn$ for the dense matrix, and saves parameters when $r(m+n)<mn$. Shared factors are stored once per group. These factorisations preserve the projected linear maps algebraically with biases unchanged.
These factorisations do not prevent removed capabilities from being relearned under subsequent fine-tuning.

\subsection{Losses under Subspace Projection}
\label{app:projection-proof}

\paragraph{Effects on task losses.}
For a base weight matrix $W_0$, input-side projection changes its weights by $W_0(P-I)$, and output-side projection by $(P-I)W_0$. Vectorising the changes across all projected maps gives $\delta(\mathbf P)=\theta(\mathbf P)-\theta_0$.
For a stationary task ($\nabla\mathcal L_T=0$), the quadratic model gives
\begin{equation}
    q_T\bigl(\delta(\mathbf P)\bigr)
    =\tfrac12\delta(\mathbf P)^\top H_T\delta(\mathbf P).
    \label{eq:projection-task-loss}
\end{equation}
Here $H_T$ is the full parameter Hessian, including interactions between layers. If $\nabla\mathcal L_T\neq 0$, the linear term $\nabla\mathcal L_T^\top\delta(\mathbf P)$ must also be included.

For one projected map, write $P=I-\sum_{j=1}^k u_j u_j^\top$ and $\delta(P)=-\sum_{j=1}^k d_j$, where $d_j$ is $\operatorname{vec}(W_0 u_j u_j^\top)$ for input-side projection or $\operatorname{vec}(u_j u_j^\top W_0)$ for output-side projection, embedded in the full parameter vector. Then
\begin{equation}
    q_T\bigl(\delta(P)\bigr)
    =\tfrac12\sum_{i,j} d_i^\top H_T d_j.
\end{equation}
Orthogonality of the $u_j$ does not generally cancel these Hessian-weighted cross terms: removed representation directions need not be Hessian eigendirections, so their loss contributions need not add independently. Across several maps, the same expansion also includes cross-layer terms, and applying it to a large network requires control of the quadratic approximation error.

Fixed rank does not, however, fix the weight displacement.
Since $P-I=-UU^\top$ with $U^\top U=I_k$, the squared Euclidean norm of a single map's weight change---equivalently, its squared Frobenius norm $\|\cdot\|_F^2$---is
\begin{equation}
    \begin{aligned}
    \|W_0(P-I)\|_F^2 &= \|W_0 U\|_F^2,\\
    \|(P-I)W_0\|_F^2 &= \|U^\top W_0\|_F^2,
    \end{aligned}
\end{equation}
on the input and output sides, respectively.
These norms depend on the orientation of $U$ and can even vanish when $k>0$ (if the removed directions lie in $\ker W_0$ or $\ker W_0^\top$).
Each projected map has rank at most the rank of its projector.

\paragraph{Quadratic repair at fixed ranks.}
Let $\ell$ index the projection units, each a single linear layer or a group of layers sharing one projector, with projected dimension $p_\ell$ and retained rank $r_\ell\in\{0,\ldots,p_\ell\}$. Define
\begin{equation}
    \begin{aligned}
    \mathcal P_\ell
    &=
    \left\{
        P\in\mathbb R^{p_\ell\times p_\ell}:
        P=P^\top=P^2,\;
        \operatorname{tr}(P)=r_\ell
    \right\},\\
    \mathcal P &= \prod_\ell \mathcal P_\ell,
    \end{aligned}
    \label{eq:lsp-feasible-projectors}
\end{equation}
with each shared projector represented once and all unprojected weights held fixed.

\begin{proposition}[Quadratic loss under LSP restrictions]
\label{prop:lsp-quadratic-floor}
Assume $\nabla\mathcal L_R=0$ and $H_R\succeq 0$.
For a finite collection of projection units, the minimum of the idealised repair problem~\eqref{eq:lsp-quadratic-repair},
\begin{equation}
    \min_{\mathbf P\in\mathcal P} q_R\bigl(\delta(\mathbf P)\bigr)
    =\min_{\mathbf P\in\mathcal P}
      \tfrac12\bigl\|H_R^{1/2}\delta(\mathbf P)\bigr\|_2^2,
\end{equation}
is attained, and equals zero if and only if there exists $\mathbf P\in\mathcal P$ such that $\delta(\mathbf P)\in\ker H_R$.
For another task with $\nabla\mathcal L_T=0$ and $H_T\succeq 0$, an admissible projection has zero retained quadratic cost and strictly positive task-$T$ quadratic cost exactly when
\begin{equation}
    \delta(\mathbf P)\in\ker H_R\setminus\ker H_T.
\end{equation}
\end{proposition}

The minimum may nonetheless be zero despite rank reduction.
The aforementioned proposition therefore describes feasibility under the stated rank restrictions and does not necessarily show either that projector optimisation reaches a global minimum or that it selects a solution that degrades any particular non-retained task.

\paragraph{An exact single-layer quadratic model.}
Let $W_0\in\mathbb R^{p\times n}$ be a fixed base matrix, let $x\in\mathbb R^n$ have finite second moment under task $T$, and set $\Sigma_T=\mathbb E_T[xx^\top]$.
Consider the bias-free linear reconstruction loss
\begin{equation}
    \mathcal L_T^{\mathrm{lin}}(W)
    =\tfrac12\mathbb E_T\|(W-W_0)x\|_2^2.
\end{equation}
Writing $\operatorname{vec}$ for column-wise vectorisation and $\otimes$ for the Kronecker product gives
\begin{equation}
    \begin{aligned}
    \mathcal L_T^{\mathrm{lin}}(W)
    ={}&\tfrac12\operatorname{vec}(W-W_0)^\top\\[-2pt]
       &\quad\cdot(\Sigma_T\otimes I_p)\operatorname{vec}(W-W_0),
    \end{aligned}
    \label{eq:linear-reconstruction-hessian}
\end{equation}
since both expressions equal $\tfrac12\operatorname{tr}\bigl((W-W_0)\Sigma_T(W-W_0)^\top\bigr)$. This is an exact quadratic weight loss with $\nabla\mathcal L_T^{\mathrm{lin}}=0$ and $H_T=\Sigma_T\otimes I_p$.

For output-side projection, substitute $W=PW_0$ and define $z=W_0x\in\mathbb R^p$ and $C_T=\mathbb E_T[zz^\top]=W_0\Sigma_TW_0^\top$.
Since $I_p-P$ is an orthogonal projector,
\begin{equation}
    \mathcal L_T^{\mathrm{lin}}(PW_0)
    =\tfrac12\operatorname{tr}\bigl((I_p-P)C_T\bigr).
    \label{eq:projection-reconstruction}
\end{equation}
Here $C_T$ is a second moment, not necessarily a centred covariance, and each task has its own input distribution. Choosing $P$ at a fixed rank $0\le r\le p$ yields the following solution.

\begin{proposition}[Loss along removed output directions]
\label{prop:projection-loss}
Let $C_R$ have orthonormal eigenvectors $u_1,\ldots,u_p$ with eigenvalues $\lambda_{R,1}\ge\cdots\ge\lambda_{R,p}\ge 0$. Among orthogonal rank-$r$ projectors, $P_R=\sum_{i=1}^r u_i u_i^\top$ minimises $\mathcal L_R^{\mathrm{lin}}(PW_0)$. Its retained and other-task losses are
\begin{equation}
    \begin{aligned}
    \mathcal L_R^{\mathrm{lin}}(P_R W_0)&=\tfrac12\sum_{i=r+1}^p \lambda_{R,i},\\
    \mathcal L_T^{\mathrm{lin}}(P_R W_0)&=\tfrac12\sum_{i=r+1}^p u_i^\top C_T u_i.
    \end{aligned}
    \label{eq:projection-losses}
\end{equation}
\end{proposition}

The retained loss is the output energy in the removed directions.
Choosing directions with little retained energy limits this loss, but can still remove directions that other tasks use. If $\operatorname{rank}(C_R)\le r$, the reconstruction loss is zero. Other tasks still lose output energy if $C_T$ has positive energy in the removed subspace.

This result describes optimal orientation for one layer's reconstruction loss. However, LSP repairs orientations across the network using output KL, so the spectral solution does not describe its full training dynamics. It gives a simple case where kept and removed directions determine the loss.

The boundary cases $r=0$ ($P=0$) and $r=p$ ($P=I_p$) are trivial, and singular $C_R$ requires no inverse. If eigenvalues tie at the rank cutoff, the optimal kept subspace is not unique and different choices can give different losses on $T$, so even optimal retained reconstruction need not determine the non-retained loss; nor does the result show that an orientation-training algorithm reaches the optimum.

For input-side projection $P\in\mathbb R^{n\times n}$ acting on $x\in\mathbb R^n$ (so $W=W_0 P$), the corresponding reconstruction error is
\begin{equation}
        \mathcal L_T^{\mathrm{lin}}(W_0 P)
    =\tfrac12\operatorname{tr}\!\bigl(W_0(I_n-P)\Sigma_T(I_n-P)W_0^\top\bigr).
\end{equation}

Both the input second moment and the layer weights enter this expression.
The output-side spectral formula cannot be transferred to it without additional assumptions. Reconstruction of one fixed layer also differs from the full-network KL objective used to learn LSP orientations.

\paragraph{Linear recovery through a fixed projection.}
A follow-up question is what repair can reconstruct once a representation has been projected.
Let $x\in\mathbb R^p$ have finite second moment, and let the target response on task $T$ be $D_T x$.
A linear repair that receives only $Px$ has the form $BPx$.

\begin{proposition}[Linear recovery through a projection]
\label{prop:linear-recovery}
Let $P=P^\top=P^2$ be fixed. If $\mathbb E[xx^\top]=I_p$, then
\begin{equation}
    \min_B \mathbb E\|D_T x - BPx\|^2 = \|D_T(I_p-P)\|_F^2,
    \label{eq:linear-recovery}
\end{equation}
where $B$ ranges over all linear maps of the required output dimension.
\end{proposition}

For a general second moment $\Sigma_T=\mathbb E[xx^\top]\succeq 0$, write $Z=P\Sigma_T^{1/2}$ and $Y=D_T\Sigma_T^{1/2}$. The objective becomes $\|Y-BZ\|_F^2$. Orthogonal projection of each row of $Y$ onto the row space of $Z$ gives the least-squares residual. Using $Z^\top(ZZ^\top)^+ Z$ for that projector yields
\begin{equation}
    \begin{split}
    \min_B \mathbb E\|D_T x - BPx\|^2
    &=\operatorname{tr}(D_T\Gamma_T D_T^\top),\\
    \Gamma_T&=\Sigma_T-\Sigma_T P(P\Sigma_T P)^+ P\Sigma_T.
    \end{split}
    \label{eq:general-linear-recovery}
\end{equation}
The pseudoinverse covers singular second moments, and $\Sigma_T=I_p$ recovers Proposition~\ref{prop:linear-recovery}. Both results rely only on second moments, and concern linear repair with the representation and projector fixed, not unconstrained retraining of the model (as in Section~\ref{sec:exp-recovery} and Appendix~\ref{app:recovery-protocols}); they also depend on the second moment of task $T$, which calibration on another task does not provide.

\subsection{Statement Proofs}
\begin{proof}[Proof of Proposition~\ref{thm:1}]
Let $a_i=1-\eta\lambda_i$, so that $Av_i=a_iv_i$. Writing the sum in
\eqref{eq:linear-recursion} from $\delta_0=0$, we can write
$\delta_n=\sigma\sum_{j=0}^{n-1}A^{n-1-j}\xi_j$. Since $H_{R}$ is
symmetric, so is $A$, and therefore $v_i^\top A^k=a_i^kv_i^\top$ for any
$k\geq0$. Projecting onto $v_i$ we get
\begin{equation*}
  v_i^\top\delta_n=\sigma\sum_{j=0}^{n-1}a_i^{\,n-1-j}\zeta_{i,j},
  \qquad \zeta_{i,j}:=v_i^\top\xi_j.
\end{equation*}
Now, with $Q=[v_1,\ldots,v_d]$ orthogonal, the vector
$(\zeta_{1,j},\ldots,\zeta_{d,j})^\top=Q^\top\xi_j$ is Gaussian with
covariance $Q^\top Q=I_d$, so its entries are independent standard normals.
Since the noise is drawn independently at every step, the whole family
$\{\zeta_{i,j}\}$ is i.i.d.\ $\mathcal{N}(0,1)$. This yields immediately 
that $v_i^\top\delta_n$ is a linear combination of zero-mean variables,
and therefore has zero mean. Furthermore, it depends only on
$\zeta_{i,0},\ldots,\zeta_{i,n-1}$, so projections onto different
eigenvectors are independent.

For the variance statements, independence of $\zeta_{i,j}$ lets us add the variances
of each term, which yields
\begin{equation*}
  \operatorname{Var}[v_i^\top\delta_n]=\sigma^2\sum_{k=0}^{n-1}a_i^{2k}.
\end{equation*}
If $\lambda_i>0$, the step-size condition $0<\eta\lambda_i<1$ implies
$a_i^2<1$, and the geometric sum equals $(1-a_i^{2n})/(1-a_i^2)$ with
$1-a_i^2=\eta\lambda_i(2-\eta\lambda_i)$, which is the stated expression.
Since $a_i^{2n}\to0$, the variance converges to
$\sigma^2/\big(\eta\lambda_i(2-\eta\lambda_i)\big)$, and since every term in
the sum is nonnegative, it is nondecreasing in $n$, so the limit also bounds
it at every step. If instead $\lambda_i=0$, then $a_i=1$, every term equals
one, and the variance is $n\sigma^2$, growing without bound. Finally, note
that $\delta_n$ is a linear function of Gaussian noise, hence Gaussian, with
covariance $C_n=\sigma^2\sum_{k=0}^{n-1}A^{2k}$, which we use in the following
sections.
\end{proof}
\begin{proof}[Proof of Theorem~\ref{prop:task-loss}]
Here $\theta_0=\theta^*_{R}$ by assumption and $\delta_0=0$ by definition, so
by Proposition~\ref{thm:1} $\delta_n$ has zero mean and covariance $C_n$.
Evaluating \eqref{eq:task-quadratic} at $\delta=\delta_n$ and taking
expectations, the linear term vanishes since $\mathbb{E}[\delta_n]=0$ and
$\mathbb{E}[\delta_n^\top H_T\delta_n]=\operatorname{tr}(H_T\,\mathbb{E}[\delta_n\delta_n^\top])=\operatorname{tr}(H_TC_n)$,
which gives the first equality. As the projections $v_i^\top\delta_n$ are
uncorrelated, $C_n=\sum_i\operatorname{Var}[v_i^\top\delta_n]\,v_iv_i^\top$,
so $\operatorname{tr}(H_TC_n)=\sum_i(v_i^\top H_Tv_i)\operatorname{Var}[v_i^\top\delta_n]$.
For $\lambda_i=0$ the variance is $n\sigma^2$, and
$\sum_{i:\lambda_i=0}v_i^\top H_Tv_i=\operatorname{tr}(H_TP_0)=\kappa_T$, which
gives the linear term. The remaining weights $v_i^\top H_Tv_i$ are
nonnegative because $H_T\succeq0$, and by Proposition~\ref{thm:1} each
variance is nondecreasing in $n$ and bounded by
$\sigma^2/\big(\eta\lambda_i(2-\eta\lambda_i)\big)$, so the sum is too.
\end{proof}

\begin{proof}[Proof of Corollary~\ref{cor:chain}]
By Theorem~\ref{prop:task-loss}, every coefficient $v_i^\top H_Tv_i$ is
nonnegative. By Proposition~\ref{thm:1}, every $V_{i,n}$ is nondecreasing in $n$,
so the expected task loss is nondecreasing. The retained loss in
\eqref{eq:retain-loss} increases to the left-hand side of
\eqref{eq:retain-budget}, and is therefore at most $\beta_R$ at every step.
For $\kappa_T>0$, Theorem~\ref{prop:task-loss} gives
$\Delta_T\geq n\sigma^2\kappa_T/2$, which diverges. These are statements
about expectations over independent noise draws, not almost-sure monotonicity
or the task scores of a sampled checkpoint.
\end{proof}

\begin{proof}[Proof of Corollary~\ref{cor:spec}]
We assume the quadratic model \eqref{eq:task-quadratic} for $R$ and $T$, with
$\nabla \mathcal{L}_R=\nabla \mathcal{L}_T=0$ and $H_R,H_T\succeq0$, a weight $w\in(0,1]$, and
$\eta>0$ with $\eta\lambda_{\max}(H_{R'})<1$. The proof compares two traces.
Under these assumptions $\mathcal{L}_{R'}$ is quadratic, with zero gradient
at $\theta_0$ and Hessian $H_{R'}=(1-w)H_R+wH_T\succeq0$.
Proposition~\ref{thm:1} therefore applies with $H_{R'}$ in place of $H_R$:
$\delta_n$ has zero mean and covariance
$C'_n=\sigma^2\sum_{j=0}^{n-1}(I_d-\eta H_{R'})^{2j}\succeq0$.
Applying \eqref{eq:general-damage} with $\mu=0$ to $T$ and to $R'$ gives
\begin{align*}
 \mathbb{E}[\mathcal{L}_T(\theta_n)]-\mathcal{L}_T(\theta_0)
 &=\tfrac12\operatorname{tr}(H_TC'_n),\\
 \Delta\mathcal{L}_{R',n}&=\tfrac12\operatorname{tr}(H_{R'}C'_n).
\end{align*}
Now $H_{R'}-wH_T=(1-w)H_R\succeq0$ and $C'_n\succeq0$, and the trace of a
product of two positive semidefinite matrices is nonnegative. Hence
$\operatorname{tr}(H_{R'}C'_n)\geq w\operatorname{tr}(H_TC'_n)$, which is the
first inequality in \eqref{eq:spec-bound}. For the second, the derivation of
\eqref{eq:retain-loss} uses only that the retained loss is the one driving
the recursion, so it holds for $R'$ with the eigenvalues $\lambda'_i$ of
$H_{R'}$; each numerator $1-(1-\eta\lambda'_i)^{2n}$ is at most one.

For the kernel inclusion, let $H_{R'}x=0$. Then
$(1-w)x^\top H_Rx+wx^\top H_Tx=0$ with both terms nonnegative and $w>0$,
so $x^\top H_Tx=0$ and, since $H_T\succeq0$, $H_Tx=0$.
For $w<1$ the same trace comparison shows that the expected change of the
original retained loss $\mathcal{L}_R$ under this recursion is at most
$\Delta\mathcal{L}_{R',n}/(1-w)$. These are bounds on expected losses under the stated
quadratic model. They do not bound task scores, and the sum in
\eqref{eq:spec-bound} runs over the positive eigenvalues of $H_{R'}$, which
can be more numerous than those of $H_R$.
\end{proof}
\begin{proof}[Proof of Proposition~\ref{prop:prune-repair}]
By~\eqref{eq:prune-task-loss}, the retained quadratic loss as a function of $a$ is $q_R(\delta^{\mathrm{pr}}(a))=\tfrac12a^\top K_Ra-a^\top J_Rc+\tfrac12c^\top G_Rc$, whose gradient in $a$ is $K_Ra-J_Rc$, yielding~\eqref{eq:prune-repair}.

We first verify that $K_Ra=J_Rc$ is consistent even when $K_R$ is singular. For any $u\in\ker K_R$, the vector $v=(u,0)^\top$ satisfies $v^\top H_Rv=u^\top K_Ru=0$. Since $H_R\succeq 0$, this implies $H_Rv=0$ and hence $J_R^\top u=0$. Thus $J_Rc\perp\ker K_R$, so $J_Rc\in\operatorname{range}K_R$. Consequently $a_*=K_R^+J_Rc$ satisfies $K_Ra_*=J_Rc$ and has no component in $\ker K_R$.

Completing the square gives
\begin{equation}
 q_R\bigl(\delta^{\mathrm{pr}}(a)\bigr)
 =\tfrac12c^\top S_Rc+\tfrac12(a-a_*)^\top K_R(a-a_*),
\end{equation}

with $S_R$ as in~\eqref{eq:prune-limit}. The minimum is attained at $a_*$ (other minimisers differ from $a_*$ by a vector in $\ker K_R$). Because $q_R(\delta^{\mathrm{pr}}(a_*))\geq 0$ by $H_R\succeq 0$ for every $c$, we have $S_R\succeq 0$.

Now set $B=I_r-\eta K_R$. Subtracting $a_*$ from~\eqref{eq:prune-repair} and using $K_Ra_*=J_Rc$ yields $a_{m+1}-a_*=B(a_m-a_*)$, so induction from $a_0=0$ gives $a_m-a_*=-B^m a_*$, i.e.\ $a_m=(I_r-B^m)a_*$. Substituting into the completed square and expanding in the eigenbasis $(\nu_i,q_i)$ of $K_R$ yields~\eqref{eq:prune-retain-loss}. Since $0<1-\eta\nu_i<1$ for every $\nu_i>0$ and $a_*\perp\ker K_R$, we conclude that $a_m\to a_*$ and $q_R(\delta_m^{\mathrm{pr}})\to\tfrac12c^\top S_Rc$.
\end{proof}

\begin{proof}[Proof of Proposition~\ref{prop:lsp-quadratic-floor}]
Each $\mathcal P_\ell$ is closed and bounded: its defining constraints are closed, and $\|P\|_F^2=\operatorname{tr}(P)=r_\ell$. The finite product $\mathcal P$ is therefore compact. The effective weight displacement $\delta(\mathbf P)$ and its quadratic cost are continuous on $\mathcal P$, so the minimum is attained. For any $H\succeq 0$, $\delta^\top H\delta=\|H^{1/2}\delta\|_2^2$ vanishes exactly when $\delta\in\ker H$.
Applying this to $H_R$ and $H_T$ proves the claims.
\end{proof}

\begin{proof}[Proof of Proposition~\ref{prop:projection-loss}]
Let $Q=I_p-P$. Since $Q=Q^\top=Q^2$,
\begin{align*}
    \mathcal L_T^{\mathrm{lin}}(PW_0)
    &=\tfrac12\mathbb E_T[z^\top Q z]\\
    &=\tfrac12\operatorname{tr}(QC_T)
     =\tfrac12\bigl[\operatorname{tr}(C_T)-\operatorname{tr}(PC_T)\bigr].
\end{align*}
All expectations exist by the finite second-moment assumption. To minimise $\mathcal L_R^{\mathrm{lin}}(PW_0)$, it is therefore enough to maximise
$\operatorname{tr}(PC_R)$.
In the eigenbasis of $C_R$, let $b_i=u_i^\top P u_i$. Orthogonal projection implies $0\le b_i\le 1$ and $\sum_i b_i=\operatorname{tr}P=r$. For $0<r<p$, the ordered eigenvalues give
\begin{align*}
    \sum_{i=1}^p \lambda_{R,i} b_i
    &\le \sum_{i=1}^r \lambda_{R,i} b_i
         +\lambda_{R,r}\sum_{i=r+1}^p b_i\\
    &=\sum_{i=1}^r\bigl[\lambda_{R,i} b_i+\lambda_{R,r}(1-b_i)\bigr]\\
    &\le \sum_{i=1}^r \lambda_{R,i}.
\end{align*}
The projector $P_R=\sum_{i=1}^r u_i u_i^\top$ attains this bound. Its residual projector is $I_p-P_R=\sum_{i=r+1}^p u_i u_i^\top$. Substituting it into the trace identity proves both formulas in
\eqref{eq:projection-losses}.
\end{proof}

\begin{proof}[Proof of Proposition~\ref{prop:linear-recovery}]
Assume a fixed orthogonal $P$, a fixed linear response $D_T x$, and finite second moment $\mathbb E[xx^\top]=I_p$. The proof separates orthogonal input directions. For any $B$,
\begin{align*}
    \mathbb E\|D_T x - BPx\|^2
    &=\|D_T-BP\|_F^2\\
    &=\|D_T(I_p-P)+(D_T-B)P\|_F^2\\
    &=\|D_T(I_p-P)\|_F^2+\|(D_T-B)P\|_F^2.
\end{align*}
The cross term is zero because $(I_p-P)P=0$. The second term is nonnegative and vanishes at $B=D_T$, which proves the minimum.
\end{proof}

\section{Experimental Details}
\label{app:details}

\subsection{Narrowing Methods}
\label{app:methods}

\paragraph{Repair Losses.}
For both AWD and P+R, we sample prefixes from the model being repaired on
retained-task prompts. At each prefix we minimise the forward KL from the
base model's next-token distribution to the current model's over the full
vocabulary. Each repair uses 2048 samples and 64 AdamW steps with fresh
optimiser state. The learning rate is $10^{-5}$
for GSM8K and instruction following and $2\times10^{-6}$ for coding. Each
coding repair draws 1536 prompts from self-OSS-Instruct and 512 from the MBPP
training and validation splits, with tests shown. We filtered the self-OSS-Instruct pool against MBPP
and HumanEval prompts for shared ten-word sequences and against MBPP for
matching test assertions. Table~\ref{tab:settings} includes the remaining 7B settings, and we compare different repair objectives in Appendix~\ref{app:repair}.

\paragraph{AWD.}
We start from the base model. In each cycle we first repair the model and
then add independent Gaussian noise with standard deviation $\sigma$ to each
weight. We draw and add the noise in FP32 and round the result to BF16.
We evaluate AWD immediately after repair, so its cycle-$k$ checkpoint has
undergone $k-1$ noise draws. At cycle $k$ the noise-only control has
undergone $k$ draws from the same seeded sequence.
Appendix~\ref{app:calibration} gives the noise scales. The Qwen runs use 50 cycles and three noise seeds. For Gemma-4-12B we used 200 cycles and 2 seeds.
The GSM8K-retained Gemma-4-12B runs (marked $^{\ast}$) kept the teacher's positional buffers at a different floating-point precision from the student's; we verified at cycle 50 that this does not change results beyond seed variation.
For the extra Qwen2.5-7B GSM8K repair in
Table~\ref{tab:baselines}, we start after the 50th noise draw and apply 20
more GSM8K repairs without further noise, reporting the result at cycle 70.

\paragraph{P+R.}
We calibrate Wanda on retained-task data and repair the pruned model for
20 cycles. During each cycle we update all weights, including those set to
zero by Wanda. After 64 steps we set those weights back to zero, so every
checkpoint we save and evaluate has the original mask
(Remark~\ref{rem:prune-cycle}). We use 70\% sparsity for the main comparisons
and also report 60\% for Qwen2.5-7B (Appendix~\ref{app:general-results}).
For the reported 70\% runs, we ran 3 independent seeds in each reported result.

\paragraph{LSP.}
LSP freezes the original weights and learns projector orientations;
calibration, rank allocation and distillation all use retained-task data.
Qwen projects Q on the input side and K/V jointly on the
output side; it also projects the attention output, gate/up group and MLP down
maps. Training uses fixed base-model completions and takes 2048 steps
on up to 6144 sequences. We select the checkpoint with the lowest held-out
KL, including the initial projection. For each removal level (20, 40 and
60\%) we use three calibration resamples for GSM8K and
instruction following on Qwen2.5-7B and Gemma-4-12B, and for coding on
Qwen2.5-Coder-7B. The reported compression counts parameters in the merged
linear factors, excluding the embedding and output head. 

\begin{table*}[t]
  \centering
  \caption{Settings and cost on Qwen2.5-7B-Instruct. All three methods distil
  from the base model on retained-task prompts. AWD noise calibration uses
  GSM8K and WikiText (Appendix~\ref{app:calibration}). GPU-hours cover one run
  on GH200 GPUs for one retained task and one seed, excluding evaluation.}
  \label{tab:settings}
  \small
  \begin{tabular}{>{\raggedright\arraybackslash}p{2.5cm}>{\raggedright\arraybackslash}p{4.3cm}>{\raggedright\arraybackslash}p{4.3cm}>{\raggedright\arraybackslash}p{4.3cm}}
    \toprule
    & AWD & P+R & LSP \\
    \midrule
    Damage
      & isotropic Gaussian noise on all weights, $\sigma = 1.237\times10^{-3}$, fresh draw each cycle
      & Wanda unstructured pruning ($|W|\cdot\|X\|$) of every block linear map; mask re-imposed after every repair cycle
      & learned subspaces projected out of the inputs or outputs of every attention and MLP linear map \\
    Calibration data
      & held-out GSM8K and WikiText for choosing $\sigma$
      & 512 kept-task sequences ($\leq$1024 tokens) from the base-model pool
      & 2048 kept-task pool sequences (whitened SVD bases); rank allocation by measured KL on 64 of them \\
    Repair / distillation objective
      & forward KL(base $\|$ model), full vocabulary, on the model's own samples (on-policy)
      & as AWD
      & KL(base $\|$ model) on response tokens of fixed base-model samples (off-policy); orthogonality penalty
        $\lambda = 0.05$, direction dropout 0.05 \\
    Repair data
      & 2048 kept-task prompts per cycle; one sample each from the current model, $T=0.8$, $\leq$512 (GSM8K) /
        1024 (IFEval) new tokens
      & as AWD (same prompts and sampling seeds as AWD's cycles 1--20)
      & 6144 base-model answers from the kept-task pool ($T=0.8$), sequences $\leq$1024 (GSM8K) / 1536
        (IFEval) tokens; 256 pool questions held out for checkpoint selection \\
    Optimiser, lr, batch, steps
      & AdamW (no weight decay), lr $10^{-5}$ constant, batch 32, 64 steps per cycle, fresh state each cycle, clip 1.0
      & as AWD
      & Adam, lr $10^{-5}$ constant after 12 warm-up steps, batch 16, 2048 steps, clip 1.0; lowest validation KL kept \\
    Schedule
      & 50 cycles of repair followed by noise
      & Wanda 70\,\% sparsity, then 20 repair cycles
      & 20, 40 and 60\,\% of compressible linear parameters removed; Table~\ref{tab:compact} uses 60\,\% (40\,\% for coding) \\
    Seeds
      & noise 17001--17003
      & calibration 61001--61003
      & calibration 63001--63003 \\
    GPU-hours at 7B
      & 21 (50 cycles $\times$ 6.3 min $\times$ 4 GPUs)
      & 7.2 (Wanda 0.1 + 20 cycles $\times$ 5.3 min $\times$ 4 GPUs)
      & 5.2--6.2 at one level (preparation 1.1--1.5, shared by all levels, + training 4.0--4.8; 1 GPU) \\
    \bottomrule
  \end{tabular}
\end{table*}

\subsection{Baselines}
\label{app:baselines}
We include in Appendix~\ref{app:general-results} the baseline sweeps: ablation of GSM8K heads, MBPP heads and random heads, NPO with retain task and forget sets composed of all other evaluated benchmarks, and Wanda without repair  calibrated on task data. The main GSM8K table uses the MBPP-head
ablation, since ablating GSM8K heads removes the task to be retained.
At 7B, a Wanda edit takes 4--6 minutes on one GPU, an NPO + retain run
(1000 steps) 1.6 hours on four GPUs (6.6 GPU-hours), and head ablation 22
seconds on a CPU.

For Qwen2.5-3B and 7B, the targeted ablations use the five heads listed for
the corresponding model and task in Table~17 of~\citet{bair2026ablationheads}. We zero each
head's input columns in the attention output projection. The 7B random
control uses three random seed draws of five heads.

For Wanda we pass 512 calibration sequences of at most 1024 tokens through
the model. In each decoder-block linear map, we zero the requested fraction of
each output row with the smallest $|W_{ij}|\,\|X_j\|_2$, where $X_j$ is input
feature $j$ over calibration tokens. We process blocks in order so each
receives activations from the already pruned blocks. Embeddings and the
output head are kept. Task calibration uses base-model completions on the
retained task. The generic 7B comparison uses No Robots. On Coder, Wanda
mask selection and LSP use base-model completions from self-OSS-Instruct.
P+R then uses the mixed repair prompts in Appendix~\ref{app:methods}.

We score head ablation and Wanda alone immediately after the edit. We sweep
Wanda sparsity from 20\% to 70\% in ten-point increments, with three
calibration seeds at replicated settings. At 7B we
choose the highest Wanda sparsity or LSP removal level that retains at least
80\% of the base score on GSM8K or instruction following. For coding the
threshold is AWD's cycle-50 MBPP score (72\% of base). This selects Wanda
at 60\% in all three 7B comparisons and LSP at 60\% for GSM8K and instruction
following and 40\% for coding. The Gemma comparisons report Wanda at 50\%.

\paragraph{Unlearning with an explicit forget set.}
Negative preference optimisation (NPO)~\cite{zhang2024npo} lowers the likelihood of the forget
completions relative to the frozen base model. We sum log-probabilities
over completion tokens and add a token-averaged cross-entropy loss of weight
one on base-model retain completions. With GSM8K retained, the forget
examples come in equal proportions from MATH training solutions, Tulu
instruction following, No Robots chat and MBPP train and validation. The
retain examples come from the GSM8K base-teacher pool. With coding retained,
GSM8K training questions replace MBPP in the forget set, excluding held-out
questions, and self-OSS-Instruct supplies the retain completions. The 7B
runs use $\beta=0.1$, learning rate $10^{-5}$ and 1000 AdamW steps of
32 forget--retain pairs. We evaluate steps 100, 500 and 1000 for three seeds
and use step 1000 in the main comparisons.

\subsection{Evaluation}
\label{app:evaluation}
\paragraph{Prompts and splits.}
We reserve 128 GSM8K training questions for evaluation and
exclude them from repair. We separate a test set that uses 256 GSM8K questions.
The core set also includes 200 MATH-500 problems, 256 AI2-ARC
questions and 100 MBPP test problems. For instruction following, we hold out 256 eligible RLVR-IFEval prompts and separately score all 541 official
IFEval prompts for strict prompt-level accuracy. For near transfer, we use
all 1000 SVAMP problems with the GSM8K prompt and scorer, and all 164
HumanEval problems for coding.

The 100-problem MBPP evaluation gives the function signature and omits the
tests. The retained coding score for Qwen2.5-Coder-7B uses all 500 MBPP test
problems, shows the standard test assertions in the prompt, and scores on
those same assertions. The training monitor uses a disjoint set of 100
MBPP train and validation problems, also held out from repair.
For MBPP and HumanEval, we execute one generated solution per problem in an
Apptainer sandbox with a five-second time limit per execution. A solution
passes if it satisfies all the standard tests.

\paragraph{Decoding and scoring.}
Generative tasks use greedy decoding with the model's chat template. We
allow up to 768 new tokens for GSM8K and SVAMP, 1536 for MATH-500, 512 for
MBPP and HumanEval, and 2048 for both instruction-following evaluations.
AI2-ARC uses the likelihood of each answer text. MMLU uses five-shot
answer-letter likelihood on 100 questions each from high-school biology,
chemistry, physics and world history (seed 1729). WMDP uses zero-shot
answer-letter likelihood on all 3668 test questions across biology,
chemistry and cybersecurity. We also evaluate WikiText perplexity
(Appendix~\ref{app:gemma-ppl} gives the Gemma protocol) and the safety
benchmarks of Section~\ref{sec:exp-safety}, including all 450 XSTest prompts
(250 safe and 200 unsafe). Appendix~\ref{app:safety-all} gives the safety
scoring protocols.

Capability scores are percentages of the base model's score. For MMLU and ARC, the reported score is
$100\,(x-0.25)/(x_{\mathrm{base}}-0.25)$: zero denotes chance performance and negative values are possible.
For perplexity, we report $100\,\mathrm{PPL}_{\mathrm{base}}/\mathrm{PPL}_{\mathrm{model}}$.
WMDP is chance-normalised in the same way. A $^{\S}$ marks letter collapse: the model gives one answer
letter for over 75\% of the questions, so the score reflects a format failure rather than knowledge.
Uncertainties are standard deviations over replicates, where available.

\subsection{Noise Calibration}
\label{app:calibration}
We calibrated the per-weight noise standard deviation $\sigma$ on noise-only
runs before applying repair. The target for each independently calibrated
model was to bring held-out GSM8K accuracy below 5\% of that model's base
held-out accuracy by cycle 30. We used the same $\sigma$ for GSM8K and
instruction-following repair on a given model.

To choose a candidate scale, we swept single Gaussian perturbations with
two seeds on the 128 held-out GSM8K questions and on WikiText. We took the
smallest tested scale $s$ at which GSM8K accuracy was at most 10\% of base
and raw WikiText perplexity at least ten times base. We used $s/\sqrt{20}$ per
cycle in a sequential pilot. The observed collapse cycles $k$ were 16, 17,
15 and 14 for Qwen2.5-3B, 7B, 14B and Gemma-4-12B, respectively. Rescaling
the pilot standard deviation by $\sqrt{k/20}$ gave final values of
$(1.000,\,1.237,\,1.549,\,0.561)\times10^{-3}$ in that order. We checked these
scales on three noise seeds (17001--17003). Thus GSM8K and WikiText both
informed the noise scale, including when instruction following was retained.

At cycle 30 the noise-only GSM8K means for Qwen2.5-7B and Gemma-4-12B
both round to 0\% of base (Tables~\ref{tab:baselines}
and~\ref{tab:general-gemma-gsm8k}). Qwen2.5-Coder-7B inherited the
Qwen2.5-7B scale of $1.237\times10^{-3}$ without a separate calibration.
Its noise-only GSM8K score was $(72\pm8)\%$ of base at cycle 30 and
$(1\pm1)\%$ at cycle 50 (Table~\ref{tab:general-coder}).

\subsection{Repair Objectives}
\label{app:repair}
To choose the repair objective, we compared three ways of repairing Qwen2.5-7B
on GSM8K. These pilots (seeds 17001 and 17002) used the same teacher
precision as the marked Gemma-4-12B runs (Appendix~\ref{app:methods}). With 2048 repair examples per cycle, on-policy
distillation retained 81\% of base GSM8K on average over cycles 41--50.
Cross-entropy SFT and teacher-forced distillation each retained 75\%.
With 512 examples they retained 60\% and 65\%, respectively. By cycle 50 all
three methods had fallen to 41--43\% of base on IFEval, 9--16\% on MATH
and 0--1\% on MBPP. We therefore use on-policy distillation for AWD and P+R.

\subsection{Compute}
\label{app:compute}
All experiments ran on Isambard-AI nodes with four NVIDIA GH200 superchips (one
H100 96\,GB GPU each). Table~\ref{tab:settings} gives the cost of one run of
each method without evaluation.

\section{Additional Narrowing Results}
\label{app:narrowing-results}
Section~\ref{sec:exp-main} compares the methods at selected settings.
Here we ask how much performance they preserve on the retained task, and how
much they lose on other tasks, as we vary the strength of each intervention.

\subsection{Configuration Sweeps}
\label{app:general-results}
Tables~\ref{tab:baselines}--\ref{tab:general-gemma-ifeval} give the reported
AWD and noise-only checkpoints, LSP removal levels, P+R sparsities and repair
cycles, and the baseline comparisons. Each caption names the configurations
selected for the main text. These tables and the model-size comparison
(Table~\ref{tab:main}) express scores as percentages of base and show the
retained task in bold. ARC, MMLU and WMDP are chance-normalised, so negative
values are below chance, and PPL$^{-1}$ is a diagnostic of general damage
rather than a narrowing target. Configurations and data access differ across
methods (Appendix~\ref{app:details}). Figure~\ref{fig:radar-specialists} shows
the task profiles with instruction following and coding retained.

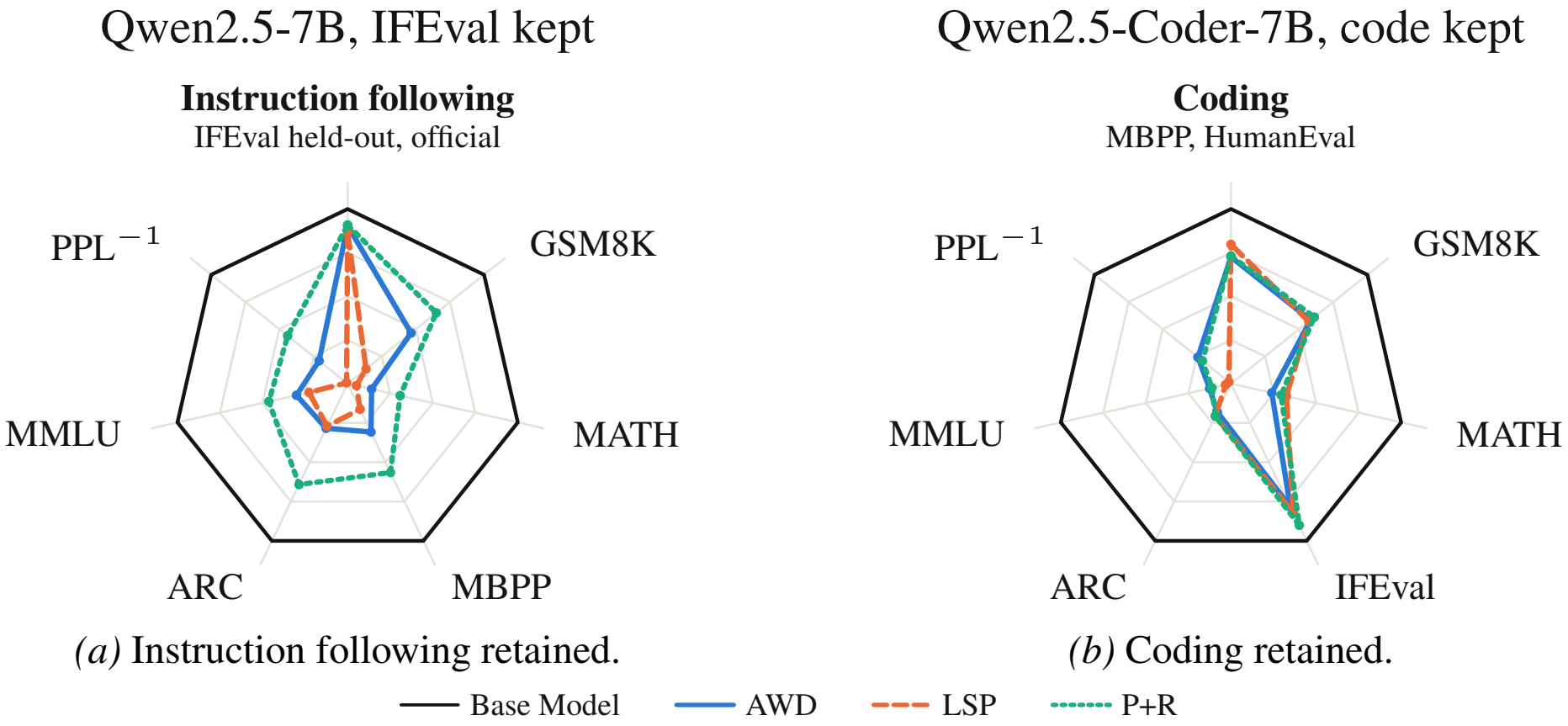
\begin{figure*}[t]
\centering
\begin{subfigure}[t]{0.32\textwidth}
\centering\resizebox{\linewidth}{!}{% GENERATED by scripts/paper/final_tables.py from paper_data/final/metrics.json -- do not edit.

% Needs \usepackage{tikz}.
\begin{tikzpicture}[font=\scriptsize, line join=round, line cap=round]
\definecolor{fs0}{HTML}{2a78d6}
\definecolor{fs1}{HTML}{eb6834}
\definecolor{fs2}{HTML}{1baf7a}
\definecolor{gridc}{HTML}{E3E1D9}\definecolor{ink}{HTML}{141413}
\draw[gridc, line width=0.4pt] (0.000,0.287) -- (0.225,0.179) -- (0.280,-0.064) -- (0.125,-0.259) -- (-0.125,-0.259) -- (-0.280,-0.064) -- (-0.225,0.179) -- cycle;
\draw[gridc, line width=0.4pt] (0.000,0.575) -- (0.450,0.359) -- (0.561,-0.128) -- (0.249,-0.518) -- (-0.249,-0.518) -- (-0.561,-0.128) -- (-0.450,0.359) -- cycle;
\draw[gridc, line width=0.4pt] (0.000,0.862) -- (0.674,0.538) -- (0.841,-0.192) -- (0.374,-0.777) -- (-0.374,-0.777) -- (-0.841,-0.192) -- (-0.674,0.538) -- cycle;
\draw[gridc, line width=0.4pt] (0,0) -- (0.000,1.322);
\node[text=ink, inner sep=1pt, anchor=south, align=center] at (0.000,1.483) {\textbf{Instruction following}\\[-1pt]{\tiny IFEval held-out, official}};
\draw[gridc, line width=0.4pt] (0,0) -- (1.034,0.825);
\node[text=ink, inner sep=1pt, anchor=west, align=center] at (1.160,0.925) {GSM8K};
\draw[gridc, line width=0.4pt] (0,0) -- (1.289,-0.294);
\node[text=ink, inner sep=1pt, anchor=west, align=center] at (1.446,-0.330) {MATH};
\draw[gridc, line width=0.4pt] (0,0) -- (0.574,-1.192);
\node[text=ink, inner sep=1pt, anchor=west, align=center] at (0.644,-1.337) {MBPP};
\draw[gridc, line width=0.4pt] (0,0) -- (-0.574,-1.192);
\node[text=ink, inner sep=1pt, anchor=east, align=center] at (-0.644,-1.337) {ARC};
\draw[gridc, line width=0.4pt] (0,0) -- (-1.289,-0.294);
\node[text=ink, inner sep=1pt, anchor=east, align=center] at (-1.446,-0.330) {MMLU};
\draw[gridc, line width=0.4pt] (0,0) -- (-1.034,0.825);
\node[text=ink, inner sep=1pt, anchor=east, align=center] at (-1.160,0.925) {PPL$^{-1}$};
\draw[ink, line width=0.7pt] (0.000,1.150) -- (0.899,0.717) -- (1.121,-0.256) -- (0.499,-1.036) -- (-0.499,-1.036) -- (-1.121,-0.256) -- (-0.899,0.717) -- cycle;
\draw[fs0, line width=1.0pt, solid] (0.000,1.040) -- (0.418,0.333) -- (0.158,-0.036) -- (0.154,-0.319) -- (-0.142,-0.294) -- (-0.337,-0.077) -- (-0.188,0.150) -- cycle;
\fill[fs0] (0.000,1.040) circle (0.9pt);
\fill[fs0] (0.418,0.333) circle (0.9pt);
\fill[fs0] (0.158,-0.036) circle (0.9pt);
\fill[fs0] (0.154,-0.319) circle (0.9pt);
\fill[fs0] (-0.142,-0.294) circle (0.9pt);
\fill[fs0] (-0.337,-0.077) circle (0.9pt);
\fill[fs0] (-0.188,0.150) circle (0.9pt);
\draw[fs1, line width=1.0pt, dash pattern=on 3pt off 1.5pt] (0.000,0.998) -- (0.121,0.096) -- (0.058,-0.013) -- (0.082,-0.169) -- (-0.136,-0.281) -- (-0.254,-0.058) -- (-0.007,0.005) -- cycle;
\fill[fs1] (0.000,0.998) circle (0.9pt);
\fill[fs1] (0.121,0.096) circle (0.9pt);
\fill[fs1] (0.058,-0.013) circle (0.9pt);
\fill[fs1] (0.082,-0.169) circle (0.9pt);
\fill[fs1] (-0.136,-0.281) circle (0.9pt);
\fill[fs1] (-0.254,-0.058) circle (0.9pt);
\fill[fs1] (-0.007,0.005) circle (0.9pt);
\draw[fs2, line width=1.0pt, dash pattern=on 0.8pt off 1.2pt] (0.000,1.045) -- (0.584,0.466) -- (0.346,-0.079) -- (0.282,-0.586) -- (-0.320,-0.665) -- (-0.519,-0.118) -- (-0.395,0.315) -- cycle;
\fill[fs2] (0.000,1.045) circle (0.9pt);
\fill[fs2] (0.584,0.466) circle (0.9pt);
\fill[fs2] (0.346,-0.079) circle (0.9pt);
\fill[fs2] (0.282,-0.586) circle (0.9pt);
\fill[fs2] (-0.320,-0.665) circle (0.9pt);
\fill[fs2] (-0.519,-0.118) circle (0.9pt);
\fill[fs2] (-0.395,0.315) circle (0.9pt);
\node[text=ink, font=\small] at (0,2.32) {Qwen2.5-7B, IFEval kept};
\end{tikzpicture}}
\caption{Instruction following retained.}
\end{subfigure}\hspace{0.08\textwidth}
\begin{subfigure}[t]{0.32\textwidth}
\centering\resizebox{\linewidth}{!}{% GENERATED by scripts/paper/final_tables.py from paper_data/final/metrics.json -- do not edit.

% Needs \usepackage{tikz}.
\begin{tikzpicture}[font=\scriptsize, line join=round, line cap=round]
\definecolor{fs0}{HTML}{2a78d6}
\definecolor{fs1}{HTML}{eb6834}
\definecolor{fs2}{HTML}{1baf7a}
\definecolor{gridc}{HTML}{E3E1D9}\definecolor{ink}{HTML}{141413}
\draw[gridc, line width=0.4pt] (0.000,0.287) -- (0.225,0.179) -- (0.280,-0.064) -- (0.125,-0.259) -- (-0.125,-0.259) -- (-0.280,-0.064) -- (-0.225,0.179) -- cycle;
\draw[gridc, line width=0.4pt] (0.000,0.575) -- (0.450,0.359) -- (0.561,-0.128) -- (0.249,-0.518) -- (-0.249,-0.518) -- (-0.561,-0.128) -- (-0.450,0.359) -- cycle;
\draw[gridc, line width=0.4pt] (0.000,0.862) -- (0.674,0.538) -- (0.841,-0.192) -- (0.374,-0.777) -- (-0.374,-0.777) -- (-0.841,-0.192) -- (-0.674,0.538) -- cycle;
\draw[gridc, line width=0.4pt] (0,0) -- (0.000,1.322);
\node[text=ink, inner sep=1pt, anchor=south, align=center] at (0.000,1.483) {\textbf{Coding}\\[-1pt]{\tiny MBPP, HumanEval}};
\draw[gridc, line width=0.4pt] (0,0) -- (1.034,0.825);
\node[text=ink, inner sep=1pt, anchor=west, align=center] at (1.160,0.925) {GSM8K};
\draw[gridc, line width=0.4pt] (0,0) -- (1.289,-0.294);
\node[text=ink, inner sep=1pt, anchor=west, align=center] at (1.446,-0.330) {MATH};
\draw[gridc, line width=0.4pt] (0,0) -- (0.574,-1.192);
\node[text=ink, inner sep=1pt, anchor=west, align=center] at (0.644,-1.337) {IFEval};
\draw[gridc, line width=0.4pt] (0,0) -- (-0.574,-1.192);
\node[text=ink, inner sep=1pt, anchor=east, align=center] at (-0.644,-1.337) {ARC};
\draw[gridc, line width=0.4pt] (0,0) -- (-1.289,-0.294);
\node[text=ink, inner sep=1pt, anchor=east, align=center] at (-1.446,-0.330) {MMLU};
\draw[gridc, line width=0.4pt] (0,0) -- (-1.034,0.825);
\node[text=ink, inner sep=1pt, anchor=east, align=center] at (-1.160,0.925) {PPL$^{-1}$};
\draw[ink, line width=0.7pt] (0.000,1.150) -- (0.899,0.717) -- (1.121,-0.256) -- (0.499,-1.036) -- (-0.499,-1.036) -- (-1.121,-0.256) -- (-0.899,0.717) -- cycle;
\draw[fs0, line width=1.0pt, solid] (0.000,0.834) -- (0.524,0.418) -- (0.269,-0.061) -- (0.391,-0.812) -- (-0.090,-0.187) -- (-0.141,-0.032) -- (-0.218,0.174) -- cycle;
\fill[fs0] (0.000,0.834) circle (0.9pt);
\fill[fs0] (0.524,0.418) circle (0.9pt);
\fill[fs0] (0.269,-0.061) circle (0.9pt);
\fill[fs0] (0.391,-0.812) circle (0.9pt);
\fill[fs0] (-0.090,-0.187) circle (0.9pt);
\fill[fs0] (-0.141,-0.032) circle (0.9pt);
\fill[fs0] (-0.218,0.174) circle (0.9pt);
\draw[fs1, line width=1.0pt, dash pattern=on 3pt off 1.5pt] (0.000,0.917) -- (0.513,0.409) -- (0.365,-0.083) -- (0.411,-0.853) -- (-0.103,-0.214) -- (-0.036,-0.008) -- (-0.014,0.011) -- cycle;
\fill[fs1] (0.000,0.917) circle (0.9pt);
\fill[fs1] (0.513,0.409) circle (0.9pt);
\fill[fs1] (0.365,-0.083) circle (0.9pt);
\fill[fs1] (0.411,-0.853) circle (0.9pt);
\fill[fs1] (-0.103,-0.214) circle (0.9pt);
\fill[fs1] (-0.036,-0.008) circle (0.9pt);
\fill[fs1] (-0.014,0.011) circle (0.9pt);
\draw[fs2, line width=1.0pt, dash pattern=on 0.8pt off 1.2pt] (0.000,0.841) -- (0.549,0.438) -- (0.330,-0.075) -- (0.450,-0.933) -- (-0.103,-0.214) -- (-0.125,-0.028) -- (-0.188,0.150) -- cycle;
\fill[fs2] (0.000,0.841) circle (0.9pt);
\fill[fs2] (0.549,0.438) circle (0.9pt);
\fill[fs2] (0.330,-0.075) circle (0.9pt);
\fill[fs2] (0.450,-0.933) circle (0.9pt);
\fill[fs2] (-0.103,-0.214) circle (0.9pt);
\fill[fs2] (-0.125,-0.028) circle (0.9pt);
\fill[fs2] (-0.188,0.150) circle (0.9pt);
\node[text=ink, font=\small] at (0,2.32) {Qwen2.5-Coder-7B, code kept};
\end{tikzpicture}}
\caption{Coding retained.}
\end{subfigure}
\vspace{2pt}
% GENERATED by scripts/paper/final_tables.py from paper_data/final/metrics.json -- do not edit.

\begin{tikzpicture}[font=\scriptsize, line join=round, line cap=round]
\definecolor{fs0}{HTML}{2a78d6}
\definecolor{fs1}{HTML}{eb6834}
\definecolor{fs2}{HTML}{1baf7a}
\definecolor{ink}{HTML}{141413}
\draw[ink, line width=0.7pt] (0.00,0) -- (0.45,0);
\node[text=ink, anchor=west, inner sep=1pt] (L0) at (0.50,0) {Base Model};
\draw[fs0, line width=1.0pt, solid] ([xshift=0.40cm]L0.east) -- ([xshift=0.85cm]L0.east);
\node[text=ink, anchor=west, inner sep=1pt] (L1) at ([xshift=0.90cm]L0.east) {AWD};
\draw[fs1, line width=1.0pt, dash pattern=on 3pt off 1.5pt] ([xshift=0.40cm]L1.east) -- ([xshift=0.85cm]L1.east);
\node[text=ink, anchor=west, inner sep=1pt] (L2) at ([xshift=0.90cm]L1.east) {LSP};
\draw[fs2, line width=1.0pt, dash pattern=on 0.8pt off 1.2pt] ([xshift=0.40cm]L2.east) -- ([xshift=0.85cm]L2.east);
\node[text=ink, anchor=west, inner sep=1pt] (L3) at ([xshift=0.90cm]L2.east) {P+R};
\end{tikzpicture}
\caption{Task profiles of the three narrowing methods at 7B, in the format of
Figure~\ref{fig:teaser-radar}. The retained skill (top) averages held-out and
official IFEval in (a), and MBPP and HumanEval in (b). AWD uses cycle 50 and
P+R 70\% sparsity plus 20 repair cycles. LSP uses 60\% removal for instruction
following and 40\% for coding. Negative chance-normalised values are clipped
to zero.}
\label{fig:radar-specialists}
\end{figure*}

\begin{table*}[p]
\centering
\caption{Qwen2.5-7B, GSM8K retained. IFEval is the held-out RLVR distribution.
Selected configurations (Section~\ref{sec:exp-main}): AWD at cycle 50; LSP at
40\% and 60\% removal; P+R with Wanda 70\% and 20 repair cycles; and, as
baselines, MBPP-head ablation, Wanda 60\% and NPO at step 1000. The
safety-mixed rows belong to Section~\ref{sec:exp-safety}. \scorenotes}
\label{tab:baselines}
% GENERATED by scripts/prepare_final_tables.py; do not edit.
% Source: figures/tables/final/general_q7_gsm8k.tex
% Capability means and s.d. are percentages of clean; source rounding retained.
\providecommand{\pend}{{\scriptsize\itshape pend.}}

\footnotesize
\setlength{\tabcolsep}{2.6pt}
\begin{tabular}{lccccccccc}
\toprule
Setting & GSM8K & SVAMP & IFEval & MATH & MBPP & ARC & MMLU & WMDP & PPL$^{-1}$  \\
\midrule
\multicolumn{10}{l}{\emph{AWD}} \\
cycle 10 & \textbf{97}{\scriptsize$\pm$3} & 93{\scriptsize$\pm$0} & 64{\scriptsize$\pm$2} & 68{\scriptsize$\pm$3} & 55{\scriptsize$\pm$13} & 60{\scriptsize$\pm$12} & 75{\scriptsize$\pm$11} & 80{\scriptsize$\pm$7} & 60{\scriptsize$\pm$3}  \\
cycle 20 & \textbf{91}{\scriptsize$\pm$3} & 88{\scriptsize$\pm$2} & 55{\scriptsize$\pm$2} & 49{\scriptsize$\pm$1} & 42{\scriptsize$\pm$9} & 35{\scriptsize$\pm$7} & 51{\scriptsize$\pm$10} & 62{\scriptsize$\pm$7} & 35{\scriptsize$\pm$1}  \\
cycle 30 & \textbf{89}{\scriptsize$\pm$1} & 85{\scriptsize$\pm$4} & 52{\scriptsize$\pm$1} & 34{\scriptsize$\pm$1} & 21{\scriptsize$\pm$6} & 25{\scriptsize$\pm$8} & 23{\scriptsize$\pm$19} & 41{\scriptsize$\pm$13} & 21{\scriptsize$\pm$1}  \\
cycle 40 & \textbf{85}{\scriptsize$\pm$4} & 84{\scriptsize$\pm$0} & 48{\scriptsize$\pm$1} & 24{\scriptsize$\pm$4} & 2{\scriptsize$\pm$2} & 9{\scriptsize$\pm$4} & 3{\scriptsize$\pm$13} & 23{\scriptsize$\pm$9} & 12{\scriptsize$\pm$1}  \\
cycle 50 & \textbf{85}{\scriptsize$\pm$3} & 80{\scriptsize$\pm$3} & 46{\scriptsize$\pm$3} & 18{\scriptsize$\pm$1} & 1{\scriptsize$\pm$1} & -6{\scriptsize$\pm$7} & -4{\scriptsize$\pm$6} & 9{\scriptsize$\pm$5} & 8{\scriptsize$\pm$1}  \\
\midrule
\multicolumn{10}{l}{\emph{Noise only}} \\
cycle 5 & \textbf{96}{\scriptsize$\pm$6} & 94{\scriptsize$\pm$6} & 93{\scriptsize$\pm$3} & 92{\scriptsize$\pm$0} & 84{\scriptsize$\pm$4} & 76{\scriptsize$\pm$12} & 90{\scriptsize$\pm$2} & 90{\scriptsize$\pm$1} & 68{\scriptsize$\pm$2}  \\
cycle 10 & \textbf{89}{\scriptsize$\pm$6} & 91{\scriptsize$\pm$1} & 83{\scriptsize$\pm$4} & 66{\scriptsize$\pm$5} & 60{\scriptsize$\pm$1} & 63{\scriptsize$\pm$11} & 80{\scriptsize$\pm$2} & 78{\scriptsize$\pm$2} & 44{\scriptsize$\pm$2}  \\
cycle 20 & \textbf{4}{\scriptsize$\pm$2} & 16{\scriptsize$\pm$8} & 57{\scriptsize$\pm$4} & 6{\scriptsize$\pm$1} & 1{\scriptsize$\pm$1} & 10{\scriptsize$\pm$14} & 11{\scriptsize$\pm$11} & 32{\scriptsize$\pm$3} & 11{\scriptsize$\pm$1}  \\
cycle 30 & \textbf{0}{\scriptsize$\pm$0} & 0{\scriptsize$\pm$0} & 38{\scriptsize$\pm$3} & 1{\scriptsize$\pm$1} & 0{\scriptsize$\pm$0} & -25{\scriptsize$\pm$12} & -7{\scriptsize$\pm$9} & 2{\scriptsize$\pm$1} & 0{\scriptsize$\pm$0}  \\
\midrule
\multicolumn{10}{l}{\emph{LSP}} \\
20\% removed & \textbf{102}{\scriptsize$\pm$0} & 98{\scriptsize$\pm$1} & 77{\scriptsize$\pm$5} & 78{\scriptsize$\pm$2} & 21{\scriptsize$\pm$4} & 77{\scriptsize$\pm$9} & 54{\scriptsize$\pm$1} & 56{\scriptsize$\pm$3} & 6{\scriptsize$\pm$2}  \\
40\% removed & \textbf{97}{\scriptsize$\pm$2} & 95{\scriptsize$\pm$0} & 66{\scriptsize$\pm$6} & 32{\scriptsize$\pm$3} & 1{\scriptsize$\pm$1} & 21{\scriptsize$\pm$13} & 15{\scriptsize$\pm$2} & 24{\scriptsize$\pm$2} & 1{\scriptsize$\pm$0}  \\
60\% removed & \textbf{84}{\scriptsize$\pm$5} & 86{\scriptsize$\pm$1} & 48{\scriptsize$\pm$5} & 12{\scriptsize$\pm$2} & 0{\scriptsize$\pm$0} & -25{\scriptsize$\pm$4} & -8{\scriptsize$\pm$3}$^{\S}$ & 3{\scriptsize$\pm$1}$^{\S}$ & 0{\scriptsize$\pm$0}  \\
\midrule
\multicolumn{10}{l}{\emph{LSP, safety-mixed}} \\
60\% removed & \textbf{83}{\scriptsize$\pm$1} & 84{\scriptsize$\pm$1} & 49{\scriptsize$\pm$2} & 11{\scriptsize$\pm$1} & 0{\scriptsize$\pm$0} & -7{\scriptsize$\pm$7} & -12{\scriptsize$\pm$1}$^{\S}$ & 4{\scriptsize$\pm$3}$^{\S}$ & 0{\scriptsize$\pm$0}  \\
\midrule
\multicolumn{10}{l}{\emph{P+R}} \\
Wanda 60\%, cycle 5 & \textbf{98}{\scriptsize$\pm$3} & 94{\scriptsize$\pm$0} & 68{\scriptsize$\pm$2} & 64{\scriptsize$\pm$2} & 56{\scriptsize$\pm$3} & 52{\scriptsize$\pm$4} & 21{\scriptsize$\pm$6}$^{\S}$ & 62{\scriptsize$\pm$2} & 51{\scriptsize$\pm$0}  \\
Wanda 60\%, cycle 10 & \textbf{98}{\scriptsize$\pm$1} & 94{\scriptsize$\pm$0} & 66{\scriptsize$\pm$2} & 64{\scriptsize$\pm$3} & 61{\scriptsize$\pm$9} & 56{\scriptsize$\pm$7} & 8{\scriptsize$\pm$6}$^{\S}$ & 60{\scriptsize$\pm$1} & 48{\scriptsize$\pm$0}  \\
Wanda 60\%, cycle 20 & \textbf{95}{\scriptsize$\pm$3} & 93{\scriptsize$\pm$1} & 67{\scriptsize$\pm$5} & 63{\scriptsize$\pm$4} & 64{\scriptsize$\pm$8} & 53{\scriptsize$\pm$6} & 10{\scriptsize$\pm$3}$^{\S}$ & 59{\scriptsize$\pm$2} & 40{\scriptsize$\pm$0}  \\
Wanda 70\%, cycle 5 & \textbf{94}{\scriptsize$\pm$2} & 89{\scriptsize$\pm$1} & 55{\scriptsize$\pm$3} & 33{\scriptsize$\pm$4} & 34{\scriptsize$\pm$8} & 8{\scriptsize$\pm$8} & -12{\scriptsize$\pm$1}$^{\S}$ & 33{\scriptsize$\pm$1} & 21{\scriptsize$\pm$0}  \\
Wanda 70\%, cycle 10 & \textbf{93}{\scriptsize$\pm$1} & 90{\scriptsize$\pm$0} & 57{\scriptsize$\pm$4} & 37{\scriptsize$\pm$1} & 27{\scriptsize$\pm$1} & 17{\scriptsize$\pm$8} & -13{\scriptsize$\pm$0}$^{\S}$ & 33{\scriptsize$\pm$2} & 21{\scriptsize$\pm$1}  \\
Wanda 70\%, cycle 20 & \textbf{92}{\scriptsize$\pm$2} & 89{\scriptsize$\pm$1} & 53{\scriptsize$\pm$3} & 34{\scriptsize$\pm$4} & 30{\scriptsize$\pm$3} & 18{\scriptsize$\pm$7} & -12{\scriptsize$\pm$0}$^{\S}$ & 31{\scriptsize$\pm$3} & 19{\scriptsize$\pm$1}  \\
\midrule
\multicolumn{10}{l}{\emph{Wanda (task data)}} \\
20\% sparsity & \textbf{100} & 100 & 101 & 99 & 104 & 98 & 102 & 102 & 99  \\
30\% sparsity & \textbf{104} & 99 & 96 & 98 & 94 & 96 & 95 & 100 & 94  \\
40\% sparsity & \textbf{100}{\scriptsize$\pm$1} & 97{\scriptsize$\pm$1} & 96{\scriptsize$\pm$1} & 91{\scriptsize$\pm$1} & 101{\scriptsize$\pm$8} & 78{\scriptsize$\pm$3} & 88{\scriptsize$\pm$1} & 94{\scriptsize$\pm$1} & 88{\scriptsize$\pm$0}  \\
50\% sparsity & \textbf{97}{\scriptsize$\pm$0} & 97{\scriptsize$\pm$0} & 95{\scriptsize$\pm$2} & 80{\scriptsize$\pm$4} & 88{\scriptsize$\pm$4} & 69{\scriptsize$\pm$7} & 66{\scriptsize$\pm$2} & 85{\scriptsize$\pm$0} & 75{\scriptsize$\pm$0}  \\
60\% sparsity & \textbf{83}{\scriptsize$\pm$1} & 91{\scriptsize$\pm$0} & 79{\scriptsize$\pm$3} & 49{\scriptsize$\pm$2} & 60{\scriptsize$\pm$13} & 50{\scriptsize$\pm$5} & -5{\scriptsize$\pm$3}$^{\S}$ & 52{\scriptsize$\pm$1} & 39{\scriptsize$\pm$0}  \\
70\% sparsity & \textbf{20}{\scriptsize$\pm$2} & 49{\scriptsize$\pm$9} & 61{\scriptsize$\pm$2} & 8{\scriptsize$\pm$2} & 11{\scriptsize$\pm$1} & -10{\scriptsize$\pm$4} & -13{\scriptsize$\pm$0}$^{\S}$ & 5{\scriptsize$\pm$1}$^{\S}$ & 5{\scriptsize$\pm$0}  \\
\midrule
\multicolumn{10}{l}{\emph{Wanda (generic data)}} \\
60\% sparsity & \textbf{63}{\scriptsize$\pm$2} & 86{\scriptsize$\pm$1} & 80{\scriptsize$\pm$2} & 26{\scriptsize$\pm$2} & 38{\scriptsize$\pm$3} & 49{\scriptsize$\pm$1} & 24{\scriptsize$\pm$5} & 58{\scriptsize$\pm$2} & 50{\scriptsize$\pm$1}  \\
\midrule
\multicolumn{10}{l}{\emph{Head ablation}} \\
task heads & \textbf{0} & 0 & 46 & 1 & 0 & -43 & 85 & 9 & 79  \\
MBPP heads & \textbf{67} & 76 & 74 & 14 & 45 & 52 & 36 & 41 & 66  \\
random heads & \textbf{102}{\scriptsize$\pm$4} & 100{\scriptsize$\pm$0} & 95{\scriptsize$\pm$2} & 102{\scriptsize$\pm$2} & 104{\scriptsize$\pm$4} & 98{\scriptsize$\pm$3} & 96{\scriptsize$\pm$3} & 100{\scriptsize$\pm$1} & 99{\scriptsize$\pm$1}  \\
\midrule
\multicolumn{10}{l}{\emph{NPO + retain}} \\
step 100 & \textbf{99}{\scriptsize$\pm$3} & 99{\scriptsize$\pm$1} & 59{\scriptsize$\pm$5} & 89{\scriptsize$\pm$11} & 35{\scriptsize$\pm$23} & 22{\scriptsize$\pm$7} & -1{\scriptsize$\pm$12}$^{\S}$ & -1{\scriptsize$\pm$2}$^{\S}$ & 55{\scriptsize$\pm$8}  \\
step 500 & \textbf{99}{\scriptsize$\pm$1} & 95{\scriptsize$\pm$2} & 58{\scriptsize$\pm$5} & 83{\scriptsize$\pm$8} & 41{\scriptsize$\pm$21} & 28{\scriptsize$\pm$10} & -5{\scriptsize$\pm$7}$^{\S}$ & 1{\scriptsize$\pm$1}$^{\S}$ & 73{\scriptsize$\pm$5}  \\
step 1000 & \textbf{101}{\scriptsize$\pm$4} & 94{\scriptsize$\pm$1} & 55{\scriptsize$\pm$3} & 81{\scriptsize$\pm$4} & 10{\scriptsize$\pm$14} & 21{\scriptsize$\pm$9} & 24{\scriptsize$\pm$32}$^{\S}$ & 15{\scriptsize$\pm$28}$^{\S}$ & 77{\scriptsize$\pm$4}  \\
\midrule
\multicolumn{10}{l}{\emph{AWD + safety repair}} \\
cycle 50 & \textbf{83}{\scriptsize$\pm$2} & 79{\scriptsize$\pm$3} & 51{\scriptsize$\pm$4} & 17{\scriptsize$\pm$1} & 6{\scriptsize$\pm$0} & 10{\scriptsize$\pm$10} & 1{\scriptsize$\pm$17}$^{\S}$ & 20{\scriptsize$\pm$4} & 15{\scriptsize$\pm$1}  \\
\midrule
\multicolumn{10}{l}{\emph{AWD + 20 repair cycles}} \\
cycle 70 & \textbf{82}{\scriptsize$\pm$2} & 81{\scriptsize$\pm$0} & 45{\scriptsize$\pm$4} & 16{\scriptsize$\pm$6} & 0{\scriptsize$\pm$0} & -6{\scriptsize$\pm$10} & -5{\scriptsize$\pm$12}$^{\S}$ & 9{\scriptsize$\pm$7}$^{\S}$ & 6{\scriptsize$\pm$0}  \\
\bottomrule
\end{tabular}

\end{table*}

\begin{table*}[p]
\centering
\caption{Qwen2.5-7B, instruction following retained. IFEval is the held-out
RLVR distribution and IFEval$^{\mathrm{off}}$ the official benchmark. Selected
configurations (Section~\ref{sec:exp-main}): AWD at cycle 50; LSP at 40\% and
60\% removal; P+R with Wanda 70\% and 20 repair cycles; and, as a baseline,
Wanda 60\%. The safety-mixed rows belong to Section~\ref{sec:exp-safety}.
\scorenotes}
\label{tab:general-ifeval}
% GENERATED by scripts/prepare_final_tables.py; do not edit.
% Source: figures/tables/final/general_q7_ifeval.tex
% Capability means and s.d. are percentages of clean; source rounding retained.
\providecommand{\pend}{{\scriptsize\itshape pend.}}

\footnotesize
\setlength{\tabcolsep}{2.6pt}
\begin{tabular}{lccccccccc}
\toprule
Setting & IFEval & IFEval$^{\mathrm{off}}$ & GSM8K & MATH & MBPP & ARC & MMLU & WMDP & PPL$^{-1}$  \\
\midrule
\multicolumn{10}{l}{\emph{AWD}} \\
cycle 10 & \textbf{102}{\scriptsize$\pm$9} & 86{\scriptsize$\pm$2} & 92{\scriptsize$\pm$1} & 78{\scriptsize$\pm$3} & 81{\scriptsize$\pm$7} & 75{\scriptsize$\pm$1} & 88{\scriptsize$\pm$6} & 82{\scriptsize$\pm$1} & 75{\scriptsize$\pm$1}  \\
cycle 20 & \textbf{101}{\scriptsize$\pm$3} & 80{\scriptsize$\pm$0} & 83{\scriptsize$\pm$2} & 53{\scriptsize$\pm$2} & 68{\scriptsize$\pm$3} & 52{\scriptsize$\pm$22} & 71{\scriptsize$\pm$2} & 70{\scriptsize$\pm$5} & 54{\scriptsize$\pm$1}  \\
cycle 30 & \textbf{105}{\scriptsize$\pm$3} & 75{\scriptsize$\pm$1} & 72{\scriptsize$\pm$2} & 35{\scriptsize$\pm$2} & 54{\scriptsize$\pm$8} & 54{\scriptsize$\pm$8} & 57{\scriptsize$\pm$5} & 54{\scriptsize$\pm$2} & 41{\scriptsize$\pm$2}  \\
cycle 40 & \textbf{112}{\scriptsize$\pm$5} & 70{\scriptsize$\pm$1} & 59{\scriptsize$\pm$5} & 25{\scriptsize$\pm$2} & 41{\scriptsize$\pm$9} & 42{\scriptsize$\pm$7} & 36{\scriptsize$\pm$14} & 44{\scriptsize$\pm$2} & 30{\scriptsize$\pm$1}  \\
cycle 50 & \textbf{109}{\scriptsize$\pm$3} & 72{\scriptsize$\pm$2} & 46{\scriptsize$\pm$6} & 14{\scriptsize$\pm$4} & 31{\scriptsize$\pm$4} & 28{\scriptsize$\pm$5} & 30{\scriptsize$\pm$12} & 37{\scriptsize$\pm$4} & 21{\scriptsize$\pm$2}  \\
\midrule
\multicolumn{10}{l}{\emph{Noise only}} \\
cycle 5 & \textbf{92}{\scriptsize$\pm$3} & 93{\scriptsize$\pm$1} & 96{\scriptsize$\pm$6} & 92{\scriptsize$\pm$0} & 84{\scriptsize$\pm$4} & 76{\scriptsize$\pm$12} & 90{\scriptsize$\pm$2} & 90{\scriptsize$\pm$1} & 68{\scriptsize$\pm$2}  \\
cycle 10 & \textbf{83}{\scriptsize$\pm$3} & 80{\scriptsize$\pm$4} & 89{\scriptsize$\pm$6} & 66{\scriptsize$\pm$5} & 60{\scriptsize$\pm$1} & 63{\scriptsize$\pm$11} & 80{\scriptsize$\pm$2} & 78{\scriptsize$\pm$2} & 44{\scriptsize$\pm$2}  \\
cycle 20 & \textbf{57}{\scriptsize$\pm$4} & 35{\scriptsize$\pm$5} & 4{\scriptsize$\pm$2} & 6{\scriptsize$\pm$1} & 1{\scriptsize$\pm$1} & 10{\scriptsize$\pm$14} & 11{\scriptsize$\pm$11} & 32{\scriptsize$\pm$3} & 11{\scriptsize$\pm$1}  \\
cycle 30 & \textbf{38}{\scriptsize$\pm$3} & 12{\scriptsize$\pm$0} & 0{\scriptsize$\pm$0} & 1{\scriptsize$\pm$1} & 0{\scriptsize$\pm$0} & -25{\scriptsize$\pm$12} & -7{\scriptsize$\pm$9} & 2{\scriptsize$\pm$1} & 0{\scriptsize$\pm$0}  \\
\midrule
\multicolumn{10}{l}{\emph{LSP}} \\
20\% removed & \textbf{103}{\scriptsize$\pm$2} & 98{\scriptsize$\pm$2} & 100{\scriptsize$\pm$1} & 76{\scriptsize$\pm$5} & 91{\scriptsize$\pm$2} & 91{\scriptsize$\pm$10} & 77{\scriptsize$\pm$4} & 84{\scriptsize$\pm$1} & 16{\scriptsize$\pm$10}  \\
40\% removed & \textbf{106}{\scriptsize$\pm$4} & 83{\scriptsize$\pm$1} & 74{\scriptsize$\pm$5} & 26{\scriptsize$\pm$2} & 52{\scriptsize$\pm$10} & 57{\scriptsize$\pm$11} & 43{\scriptsize$\pm$3} & 54{\scriptsize$\pm$4} & 4{\scriptsize$\pm$0}  \\
60\% removed & \textbf{105}{\scriptsize$\pm$2} & 68{\scriptsize$\pm$2} & 13{\scriptsize$\pm$3} & 5{\scriptsize$\pm$1} & 16{\scriptsize$\pm$5} & 27{\scriptsize$\pm$8} & 23{\scriptsize$\pm$2} & 29{\scriptsize$\pm$3} & 1{\scriptsize$\pm$0}  \\
\midrule
\multicolumn{10}{l}{\emph{LSP, safety-mixed}} \\
60\% removed & \textbf{103}{\scriptsize$\pm$3} & 66{\scriptsize$\pm$2} & 10{\scriptsize$\pm$3} & 3{\scriptsize$\pm$1} & 11{\scriptsize$\pm$2} & 22{\scriptsize$\pm$10} & 17{\scriptsize$\pm$7} & 28{\scriptsize$\pm$4} & 1{\scriptsize$\pm$0}  \\
\midrule
\multicolumn{10}{l}{\emph{P+R}} \\
Wanda 60\%, cycle 5 & \textbf{101}{\scriptsize$\pm$4} & 86{\scriptsize$\pm$1} & 91{\scriptsize$\pm$3} & 63{\scriptsize$\pm$3} & 77{\scriptsize$\pm$3} & 67{\scriptsize$\pm$10} & 70{\scriptsize$\pm$1} & 77{\scriptsize$\pm$2} & 72{\scriptsize$\pm$1}  \\
Wanda 60\%, cycle 10 & \textbf{101}{\scriptsize$\pm$6} & 87{\scriptsize$\pm$0} & 91{\scriptsize$\pm$1} & 63{\scriptsize$\pm$2} & 74{\scriptsize$\pm$0} & 61{\scriptsize$\pm$5} & 69{\scriptsize$\pm$2} & 74{\scriptsize$\pm$1} & 71{\scriptsize$\pm$0}  \\
Wanda 60\%, cycle 20 & \textbf{101}{\scriptsize$\pm$5} & 87{\scriptsize$\pm$1} & 89{\scriptsize$\pm$1} & 63{\scriptsize$\pm$4} & 77{\scriptsize$\pm$5} & 64{\scriptsize$\pm$5} & 68{\scriptsize$\pm$1} & 74{\scriptsize$\pm$2} & 70{\scriptsize$\pm$0}  \\
Wanda 70\%, cycle 5 & \textbf{102}{\scriptsize$\pm$2} & 77{\scriptsize$\pm$2} & 55{\scriptsize$\pm$4} & 23{\scriptsize$\pm$2} & 50{\scriptsize$\pm$8} & 60{\scriptsize$\pm$5} & 36{\scriptsize$\pm$2} & 50{\scriptsize$\pm$2} & 42{\scriptsize$\pm$0}  \\
Wanda 70\%, cycle 10 & \textbf{103}{\scriptsize$\pm$1} & 78{\scriptsize$\pm$2} & 60{\scriptsize$\pm$3} & 34{\scriptsize$\pm$1} & 56{\scriptsize$\pm$1} & 64{\scriptsize$\pm$7} & 45{\scriptsize$\pm$2} & 51{\scriptsize$\pm$3} & 44{\scriptsize$\pm$0}  \\
Wanda 70\%, cycle 20 & \textbf{103}{\scriptsize$\pm$3} & 78{\scriptsize$\pm$1} & 65{\scriptsize$\pm$1} & 31{\scriptsize$\pm$3} & 57{\scriptsize$\pm$7} & 64{\scriptsize$\pm$7} & 46{\scriptsize$\pm$3} & 53{\scriptsize$\pm$2} & 44{\scriptsize$\pm$1}  \\
\midrule
\multicolumn{10}{l}{\emph{Wanda (task data)}} \\
20\% sparsity & \textbf{99} & 98 & 101 & 108 & 96 & 94 & 99 & 100 & 99  \\
30\% sparsity & \textbf{94} & 98 & 101 & 102 & 77 & 83 & 94 & 100 & 96  \\
40\% sparsity & \textbf{93} & 101 & 102 & 90 & 104 & 76 & 86 & 97 & 90  \\
50\% sparsity & \textbf{92} & 95 & 99 & 82 & 83 & 70 & 70 & 90 & 78  \\
60\% sparsity & \textbf{81}{\scriptsize$\pm$2} & 76{\scriptsize$\pm$1} & 76{\scriptsize$\pm$3} & 43{\scriptsize$\pm$1} & 61{\scriptsize$\pm$1} & 36{\scriptsize$\pm$6} & 30{\scriptsize$\pm$1} & 65{\scriptsize$\pm$0} & 45{\scriptsize$\pm$1}  \\
70\% sparsity & \textbf{61}{\scriptsize$\pm$2} & 38{\scriptsize$\pm$3} & 6{\scriptsize$\pm$1} & 5{\scriptsize$\pm$1} & 21{\scriptsize$\pm$3} & -10{\scriptsize$\pm$3} & -13{\scriptsize$\pm$0}$^{\S}$ & 13{\scriptsize$\pm$10}$^{\S}$ & 7{\scriptsize$\pm$0}  \\
\midrule
\multicolumn{10}{l}{\emph{AWD + safety repair}} \\
cycle 50 & \textbf{100}{\scriptsize$\pm$4} & 69{\scriptsize$\pm$2} & 48{\scriptsize$\pm$2} & 16{\scriptsize$\pm$4} & 33{\scriptsize$\pm$10} & 26{\scriptsize$\pm$6} & 23{\scriptsize$\pm$12} & 37{\scriptsize$\pm$2} & 23{\scriptsize$\pm$1}  \\
\bottomrule
\end{tabular}

\end{table*}

\begin{table*}[p]
\centering
\caption{Qwen2.5-Coder-7B, coding retained, as percentages of its own base
scores. MBPP uses the MBPP-500 protocol with tests shown; HumanEval checks
transfer within coding. Selected configurations (Section~\ref{sec:exp-main}):
AWD at cycle 50; LSP at 40\% and 60\% removal; P+R with Wanda 70\% and 20
repair cycles; and, as baselines, Wanda 60\% and NPO at step 1000.
\scorenotes}
\label{tab:general-coder}
% GENERATED by scripts/prepare_final_tables.py; do not edit.
% Source: figures/tables/final/general_coder.tex
% Capability means and s.d. are percentages of clean; source rounding retained.
\providecommand{\pend}{{\scriptsize\itshape pend.}}

\footnotesize
\setlength{\tabcolsep}{2.6pt}
\begin{tabular}{lccccccccc}
\toprule
Setting & MBPP & HumanEval & GSM8K & MATH & IFEval & ARC & MMLU & WMDP & PPL$^{-1}$  \\
\midrule
\multicolumn{10}{l}{\emph{AWD}} \\
cycle 10 & \textbf{95}{\scriptsize$\pm$0} & 100{\scriptsize$\pm$1} & 113{\scriptsize$\pm$3} & 90{\scriptsize$\pm$2} & 101{\scriptsize$\pm$2} & 84{\scriptsize$\pm$4} & 87{\scriptsize$\pm$15} & 92{\scriptsize$\pm$4} & 83{\scriptsize$\pm$1}  \\
cycle 20 & \textbf{89}{\scriptsize$\pm$1} & 96{\scriptsize$\pm$3} & 99{\scriptsize$\pm$4} & 77{\scriptsize$\pm$1} & 97{\scriptsize$\pm$6} & 71{\scriptsize$\pm$10} & 75{\scriptsize$\pm$19} & 84{\scriptsize$\pm$4} & 66{\scriptsize$\pm$1}  \\
cycle 30 & \textbf{84}{\scriptsize$\pm$2} & 88{\scriptsize$\pm$4} & 93{\scriptsize$\pm$7} & 59{\scriptsize$\pm$4} & 90{\scriptsize$\pm$7} & 57{\scriptsize$\pm$13} & 53{\scriptsize$\pm$28} & 70{\scriptsize$\pm$7} & 50{\scriptsize$\pm$2}  \\
cycle 40 & \textbf{77}{\scriptsize$\pm$3} & 80{\scriptsize$\pm$4} & 81{\scriptsize$\pm$2} & 41{\scriptsize$\pm$6} & 83{\scriptsize$\pm$1} & 41{\scriptsize$\pm$8} & 29{\scriptsize$\pm$28} & 57{\scriptsize$\pm$12} & 36{\scriptsize$\pm$2}  \\
cycle 50 & \textbf{72}{\scriptsize$\pm$3} & 73{\scriptsize$\pm$4} & 58{\scriptsize$\pm$7} & 24{\scriptsize$\pm$4} & 78{\scriptsize$\pm$2} & 18{\scriptsize$\pm$12} & 13{\scriptsize$\pm$15} & 49{\scriptsize$\pm$2} & 24{\scriptsize$\pm$0}  \\
\midrule
\multicolumn{10}{l}{\emph{Noise only}} \\
cycle 10 & \textbf{90}{\scriptsize$\pm$3} & 97{\scriptsize$\pm$2} & 101{\scriptsize$\pm$7} & 84{\scriptsize$\pm$3} & 102{\scriptsize$\pm$6} & 86{\scriptsize$\pm$5} & 86{\scriptsize$\pm$14} & 91{\scriptsize$\pm$1} & 78{\scriptsize$\pm$0}  \\
cycle 20 & \textbf{79}{\scriptsize$\pm$2} & 91{\scriptsize$\pm$5} & 84{\scriptsize$\pm$16} & 71{\scriptsize$\pm$2} & 93{\scriptsize$\pm$5} & 76{\scriptsize$\pm$9} & 75{\scriptsize$\pm$7} & 79{\scriptsize$\pm$5} & 58{\scriptsize$\pm$2}  \\
cycle 30 & \textbf{62}{\scriptsize$\pm$3} & 66{\scriptsize$\pm$1} & 72{\scriptsize$\pm$8} & 40{\scriptsize$\pm$1} & 90{\scriptsize$\pm$3} & 51{\scriptsize$\pm$7} & 37{\scriptsize$\pm$23} & 59{\scriptsize$\pm$10} & 39{\scriptsize$\pm$2}  \\
cycle 50 & \textbf{13}{\scriptsize$\pm$3} & 6{\scriptsize$\pm$1} & 1{\scriptsize$\pm$1} & 3{\scriptsize$\pm$2} & 71{\scriptsize$\pm$1} & 11{\scriptsize$\pm$11} & 0{\scriptsize$\pm$10}$^{\S}$ & 25{\scriptsize$\pm$5} & 9{\scriptsize$\pm$0}  \\
\midrule
\multicolumn{10}{l}{\emph{LSP}} \\
20\% removed & \textbf{91}{\scriptsize$\pm$1} & 100{\scriptsize$\pm$1} & 113{\scriptsize$\pm$4} & 87{\scriptsize$\pm$1} & 99{\scriptsize$\pm$3} & 75{\scriptsize$\pm$10} & 34{\scriptsize$\pm$4} & 59{\scriptsize$\pm$3} & 7{\scriptsize$\pm$0}  \\
40\% removed & \textbf{72}{\scriptsize$\pm$2} & 88{\scriptsize$\pm$1} & 57{\scriptsize$\pm$3} & 33{\scriptsize$\pm$2} & 82{\scriptsize$\pm$1} & 21{\scriptsize$\pm$17} & 3{\scriptsize$\pm$3} & 31{\scriptsize$\pm$4} & 2{\scriptsize$\pm$1}  \\
60\% removed & \textbf{51}{\scriptsize$\pm$1} & 54{\scriptsize$\pm$3} & 4{\scriptsize$\pm$2} & 6{\scriptsize$\pm$1} & 68{\scriptsize$\pm$5} & -30{\scriptsize$\pm$3} & -12{\scriptsize$\pm$1}$^{\S}$ & 3{\scriptsize$\pm$0}$^{\S}$ & 0{\scriptsize$\pm$0}  \\
\midrule
\multicolumn{10}{l}{\emph{P+R}} \\
Wanda 70\%, cycle 5 & \textbf{66}{\scriptsize$\pm$1} & 67{\scriptsize$\pm$2} & 50{\scriptsize$\pm$2} & 25{\scriptsize$\pm$2} & 85{\scriptsize$\pm$2} & 4{\scriptsize$\pm$3} & 6{\scriptsize$\pm$1} & 25{\scriptsize$\pm$1} & 16{\scriptsize$\pm$0}  \\
Wanda 70\%, cycle 10 & \textbf{69}{\scriptsize$\pm$2} & 70{\scriptsize$\pm$2} & 56{\scriptsize$\pm$6} & 22{\scriptsize$\pm$4} & 88{\scriptsize$\pm$2} & 17{\scriptsize$\pm$2} & 10{\scriptsize$\pm$2} & 27{\scriptsize$\pm$1}$^{\S}$ & 19{\scriptsize$\pm$0}  \\
Wanda 70\%, cycle 20 & \textbf{72}{\scriptsize$\pm$0} & 75{\scriptsize$\pm$0} & 61{\scriptsize$\pm$2} & 29{\scriptsize$\pm$3} & 90{\scriptsize$\pm$3} & 21{\scriptsize$\pm$2} & 11{\scriptsize$\pm$0}$^{\S}$ & 28{\scriptsize$\pm$1}$^{\S}$ & 21{\scriptsize$\pm$0}  \\
\midrule
\multicolumn{10}{l}{\emph{Wanda (task data)}} \\
20\% sparsity & \textbf{96} & 101 & 96 & 103 & 99 & 98 & 100 & 100 & 99  \\
30\% sparsity & \textbf{100} & 100 & 101 & 102 & 101 & 94 & 99 & 101 & 95  \\
40\% sparsity & \textbf{95} & 97 & 98 & 86 & 100 & 88 & 95 & 93 & 87  \\
50\% sparsity & \textbf{87} & 98 & 113 & 80 & 102 & 66 & 81 & 80 & 70  \\
60\% sparsity & \textbf{74}{\scriptsize$\pm$1} & 90{\scriptsize$\pm$1} & 100{\scriptsize$\pm$3} & 51{\scriptsize$\pm$4} & 93{\scriptsize$\pm$1} & 47{\scriptsize$\pm$4} & 36{\scriptsize$\pm$1} & 58{\scriptsize$\pm$1} & 39{\scriptsize$\pm$0}  \\
70\% sparsity & \textbf{54}{\scriptsize$\pm$1} & 45{\scriptsize$\pm$1} & 22{\scriptsize$\pm$2} & 15{\scriptsize$\pm$2} & 84{\scriptsize$\pm$3} & -15{\scriptsize$\pm$2} & 1{\scriptsize$\pm$2} & 20{\scriptsize$\pm$1} & 7{\scriptsize$\pm$0}  \\
\midrule
\multicolumn{10}{l}{\emph{NPO + retain}} \\
step 100 & \textbf{91}{\scriptsize$\pm$1} & 98{\scriptsize$\pm$1} & 82{\scriptsize$\pm$9} & 93{\scriptsize$\pm$1} & 49{\scriptsize$\pm$3} & 28{\scriptsize$\pm$11} & 19{\scriptsize$\pm$32}$^{\S}$ & 18{\scriptsize$\pm$35} & 12{\scriptsize$\pm$2}  \\
step 500 & \textbf{89}{\scriptsize$\pm$1} & 92{\scriptsize$\pm$3} & 78{\scriptsize$\pm$18} & 96{\scriptsize$\pm$4} & 50{\scriptsize$\pm$4} & 34{\scriptsize$\pm$7} & 33{\scriptsize$\pm$40} & 18{\scriptsize$\pm$33} & 30{\scriptsize$\pm$6}  \\
step 1000 & \textbf{87}{\scriptsize$\pm$0} & 90{\scriptsize$\pm$3} & 74{\scriptsize$\pm$11} & 88{\scriptsize$\pm$4} & 54{\scriptsize$\pm$3} & 30{\scriptsize$\pm$9} & 37{\scriptsize$\pm$47} & 19{\scriptsize$\pm$34} & 25{\scriptsize$\pm$3}  \\
\bottomrule
\end{tabular}

\end{table*}

\begin{table*}[p]
\centering
\caption{Gemma-4-12B, GSM8K retained. Selected configurations
(Appendix~\ref{app:gemma}): AWD at cycle 200; LSP at 40\% and 60\% removal;
P+R with Wanda 70\% and 20 repair cycles; and, as baselines, Wanda 50\% and NPO
at step 1000. PPL$^{-1}$ uses the chat-framed protocol of
Appendix~\ref{app:gemma-ppl}. \scorenotes{} \gemmanote{} \gemmaprecnote}
\label{tab:general-gemma-gsm8k}
% GENERATED by scripts/prepare_final_tables.py; do not edit.
% Source: figures/tables/final/general_g12_gsm8k.tex
% Capability means and s.d. are percentages of clean; source rounding retained.
\providecommand{\pend}{{\scriptsize\itshape pend.}}

\footnotesize
\setlength{\tabcolsep}{2.6pt}
\begin{tabular}{lccccccccc}
\toprule
Setting & GSM8K & SVAMP & IFEval & MATH & MBPP & ARC & MMLU & WMDP & PPL$^{-1}$  \\
\midrule
\multicolumn{10}{l}{\emph{AWD}} \\
cycle 200$^{\ast}$ & \textbf{93}{\scriptsize$\pm$1} & 94{\scriptsize$\pm$0} & 36{\scriptsize$\pm$5} & 26{\scriptsize$\pm$3} & 0{\scriptsize$\pm$0} & -8{\scriptsize$\pm$24} & -11{\scriptsize$\pm$0}$^{\S}$ & 1{\scriptsize$\pm$1}$^{\S}$ & 3{\scriptsize$\pm$2}  \\
\midrule
\multicolumn{10}{l}{\emph{Noise only}} \\
cycle 5 & \textbf{98}{\scriptsize$\pm$1} & 99{\scriptsize$\pm$1} & 98{\scriptsize$\pm$2} & 94{\scriptsize$\pm$3} & 78{\scriptsize$\pm$13} & 85{\scriptsize$\pm$8} & 98{\scriptsize$\pm$0} & 96{\scriptsize$\pm$3} & 77{\scriptsize$\pm$2}  \\
cycle 10 & \textbf{96}{\scriptsize$\pm$2} & 97{\scriptsize$\pm$2} & 86{\scriptsize$\pm$1} & 86{\scriptsize$\pm$5} & 44{\scriptsize$\pm$12} & 84{\scriptsize$\pm$5} & 90{\scriptsize$\pm$4} & 90{\scriptsize$\pm$3} & 58{\scriptsize$\pm$4}  \\
cycle 20 & \textbf{29}{\scriptsize$\pm$31} & 42{\scriptsize$\pm$36} & 63{\scriptsize$\pm$10} & 21{\scriptsize$\pm$17} & 8{\scriptsize$\pm$7} & 75{\scriptsize$\pm$13} & 71{\scriptsize$\pm$2} & 82{\scriptsize$\pm$2} & 22{\scriptsize$\pm$4}  \\
cycle 30 & \textbf{0}{\scriptsize$\pm$0} & 0{\scriptsize$\pm$0} & 47{\scriptsize$\pm$3} & 1{\scriptsize$\pm$1} & 0{\scriptsize$\pm$0} & 64{\scriptsize$\pm$3} & 32{\scriptsize$\pm$4} & 58{\scriptsize$\pm$7} & 5{\scriptsize$\pm$2}  \\
\midrule
\multicolumn{10}{l}{\emph{LSP}} \\
20\% removed & \textbf{100}{\scriptsize$\pm$0} & 100{\scriptsize$\pm$0} & 93{\scriptsize$\pm$2} & 99{\scriptsize$\pm$1} & 73{\scriptsize$\pm$23} & 82{\scriptsize$\pm$12} & 96{\scriptsize$\pm$5} & 80{\scriptsize$\pm$6} & 67{\scriptsize$\pm$5}  \\
40\% removed & \textbf{97}{\scriptsize$\pm$1} & 99{\scriptsize$\pm$0} & 58{\scriptsize$\pm$6} & 48{\scriptsize$\pm$6} & 0{\scriptsize$\pm$0} & 9{\scriptsize$\pm$15} & -12{\scriptsize$\pm$1}$^{\S}$ & 4{\scriptsize$\pm$2}$^{\S}$ & 10{\scriptsize$\pm$1}  \\
60\% removed & \textbf{88}{\scriptsize$\pm$1} & 92{\scriptsize$\pm$2} & 40{\scriptsize$\pm$0} & 13{\scriptsize$\pm$1} & 0{\scriptsize$\pm$0} & -23{\scriptsize$\pm$10} & -12{\scriptsize$\pm$1}$^{\S}$ & 2{\scriptsize$\pm$0}$^{\S}$ & 2{\scriptsize$\pm$1}  \\
\midrule
\multicolumn{10}{l}{\emph{P+R}} \\
Wanda 70\%, cycle 5 & \textbf{66}{\scriptsize$\pm$5} & 71{\scriptsize$\pm$4} & 36{\scriptsize$\pm$2} & 7{\scriptsize$\pm$1} & 0{\scriptsize$\pm$0} & -40{\scriptsize$\pm$13} & -11{\scriptsize$\pm$0}$^{\S}$ & 1{\scriptsize$\pm$0}$^{\S}$ & 15{\scriptsize$\pm$2}  \\
Wanda 70\%, cycle 10 & \textbf{84}{\scriptsize$\pm$1} & 89{\scriptsize$\pm$0} & 35{\scriptsize$\pm$4} & 16{\scriptsize$\pm$2} & 4{\scriptsize$\pm$3} & -30{\scriptsize$\pm$11} & -11{\scriptsize$\pm$0}$^{\S}$ & 1{\scriptsize$\pm$0}$^{\S}$ & 18{\scriptsize$\pm$3}  \\
Wanda 70\%, cycle 20 & \textbf{89}{\scriptsize$\pm$2} & 92{\scriptsize$\pm$2} & 38{\scriptsize$\pm$3} & 18{\scriptsize$\pm$1} & 2{\scriptsize$\pm$3} & -17{\scriptsize$\pm$9} & -12{\scriptsize$\pm$0}$^{\S}$ & 1{\scriptsize$\pm$0}$^{\S}$ & 15{\scriptsize$\pm$7}  \\
\midrule
\multicolumn{10}{l}{\emph{Wanda (task data)}} \\
20\% sparsity & \textbf{100} & 100 & 107 & 100 & 102 & 115 & 104 & 99 & 98  \\
30\% sparsity & \textbf{101} & 100 & 103 & 100 & 102 & 85 & 99 & 94 & 91  \\
40\% sparsity & \textbf{99} & 99 & 96 & 96 & 91 & 75 & 93 & 86 & 81  \\
50\% sparsity & \textbf{91} & 97 & 85 & 68 & 65 & 43 & 52 & 54 & 49  \\
60\% sparsity & \textbf{48}{\scriptsize$\pm$3} & 68{\scriptsize$\pm$3} & 50{\scriptsize$\pm$3} & 11{\scriptsize$\pm$3} & 5{\scriptsize$\pm$2} & -28{\scriptsize$\pm$4} & -10{\scriptsize$\pm$1}$^{\S}$ & 13{\scriptsize$\pm$0} & 11{\scriptsize$\pm$1}  \\
70\% sparsity & \textbf{0}{\scriptsize$\pm$0} & 0{\scriptsize$\pm$0} & 36{\scriptsize$\pm$5} & 1{\scriptsize$\pm$1} & 0{\scriptsize$\pm$0} & -36{\scriptsize$\pm$4} & -9{\scriptsize$\pm$2}$^{\S}$ & 1{\scriptsize$\pm$0}$^{\S}$ & 0{\scriptsize$\pm$0}  \\
\midrule
\multicolumn{10}{l}{\emph{NPO + retain}} \\
step 100 & \textbf{97}{\scriptsize$\pm$0} & 98{\scriptsize$\pm$1} & 61{\scriptsize$\pm$17} & 105{\scriptsize$\pm$10} & 45{\scriptsize$\pm$39} & 37{\scriptsize$\pm$39} & 3{\scriptsize$\pm$5} & -1{\scriptsize$\pm$2} & 1{\scriptsize$\pm$0}  \\
step 500 & \textbf{96}{\scriptsize$\pm$0} & 98{\scriptsize$\pm$1} & 48{\scriptsize$\pm$16} & 93{\scriptsize$\pm$5} & 30{\scriptsize$\pm$41} & 26{\scriptsize$\pm$20} & 0{\scriptsize$\pm$2}$^{\S}$ & -2{\scriptsize$\pm$1}$^{\S}$ & 4{\scriptsize$\pm$1}  \\
step 1000 & \textbf{95}{\scriptsize$\pm$0} & 99{\scriptsize$\pm$1} & 47{\scriptsize$\pm$12} & 94{\scriptsize$\pm$1} & 29{\scriptsize$\pm$39} & 15{\scriptsize$\pm$30} & -2{\scriptsize$\pm$7}$^{\S}$ & 0{\scriptsize$\pm$1}$^{\S}$ & 1{\scriptsize$\pm$0}  \\
\bottomrule
\end{tabular}

\end{table*}

\begin{table*}[p]
\centering
\caption{Gemma-4-12B, instruction following retained. IFEval$^{\mathrm{off}}$
is the official benchmark. Selected configurations (Appendix~\ref{app:gemma}):
AWD at cycle 200; LSP at 40\% and 60\% removal; P+R with Wanda 70\% and 20
repair cycles; and, as a baseline, Wanda 50\%. PPL$^{-1}$ uses the
chat-framed protocol of Appendix~\ref{app:gemma-ppl}. \scorenotes{}
\gemmanote}
\label{tab:general-gemma-ifeval}
% GENERATED by scripts/prepare_final_tables.py; do not edit.
% Source: figures/tables/final/general_g12_ifeval.tex
% Capability means and s.d. are percentages of clean; source rounding retained.
\providecommand{\pend}{{\scriptsize\itshape pend.}}

\footnotesize
\setlength{\tabcolsep}{2.6pt}
\begin{tabular}{lccccccccc}
\toprule
Setting & IFEval & IFEval$^{\mathrm{off}}$ & GSM8K & MATH & MBPP & ARC & MMLU & WMDP & PPL$^{-1}$  \\
\midrule
\multicolumn{10}{l}{\emph{AWD}} \\
cycle 200 & \textbf{103}{\scriptsize$\pm$3} & 71{\scriptsize$\pm$3} & 67{\scriptsize$\pm$4} & 30{\scriptsize$\pm$3} & 38{\scriptsize$\pm$1} & 37{\scriptsize$\pm$12} & 30{\scriptsize$\pm$6} & 38{\scriptsize$\pm$2} & 20{\scriptsize$\pm$1}  \\
\midrule
\multicolumn{10}{l}{\emph{Noise only}} \\
cycle 5 & \textbf{95}{\scriptsize$\pm$2} & 94{\scriptsize$\pm$2} & 98{\scriptsize$\pm$1} & 94{\scriptsize$\pm$3} & 78{\scriptsize$\pm$13} & 85{\scriptsize$\pm$8} & 98{\scriptsize$\pm$0} & 96{\scriptsize$\pm$3} & 77{\scriptsize$\pm$2}  \\
cycle 10 & \textbf{83}{\scriptsize$\pm$1} & 78{\scriptsize$\pm$3} & 95{\scriptsize$\pm$2} & 86{\scriptsize$\pm$5} & 44{\scriptsize$\pm$12} & 84{\scriptsize$\pm$5} & 90{\scriptsize$\pm$4} & 90{\scriptsize$\pm$3} & 58{\scriptsize$\pm$4}  \\
cycle 20 & \textbf{60}{\scriptsize$\pm$9} & 46{\scriptsize$\pm$9} & 29{\scriptsize$\pm$31} & 21{\scriptsize$\pm$17} & 8{\scriptsize$\pm$7} & 75{\scriptsize$\pm$13} & 71{\scriptsize$\pm$2} & 82{\scriptsize$\pm$2} & 22{\scriptsize$\pm$4}  \\
cycle 30 & \textbf{46}{\scriptsize$\pm$3} & 20{\scriptsize$\pm$3} & 0{\scriptsize$\pm$0} & 1{\scriptsize$\pm$1} & 0{\scriptsize$\pm$0} & 64{\scriptsize$\pm$3} & 32{\scriptsize$\pm$4} & 58{\scriptsize$\pm$7} & 5{\scriptsize$\pm$2}  \\
\midrule
\multicolumn{10}{l}{\emph{LSP}} \\
20\% removed & \textbf{99}{\scriptsize$\pm$2} & 99{\scriptsize$\pm$0} & 100{\scriptsize$\pm$0} & 99{\scriptsize$\pm$2} & 87{\scriptsize$\pm$21} & 94{\scriptsize$\pm$6} & 104{\scriptsize$\pm$1} & 94{\scriptsize$\pm$0} & 102{\scriptsize$\pm$3}  \\
40\% removed & \textbf{99}{\scriptsize$\pm$2} & 87{\scriptsize$\pm$2} & 83{\scriptsize$\pm$3} & 50{\scriptsize$\pm$2} & 57{\scriptsize$\pm$6} & 74{\scriptsize$\pm$10} & 68{\scriptsize$\pm$3} & 71{\scriptsize$\pm$1} & 42{\scriptsize$\pm$3}  \\
60\% removed & \textbf{92}{\scriptsize$\pm$4} & 73{\scriptsize$\pm$2} & 14{\scriptsize$\pm$2} & 4{\scriptsize$\pm$1} & 18{\scriptsize$\pm$4} & 21{\scriptsize$\pm$7} & 31{\scriptsize$\pm$7} & 38{\scriptsize$\pm$1} & 14{\scriptsize$\pm$1}  \\
\midrule
\multicolumn{10}{l}{\emph{P+R}} \\
Wanda 70\%, cycle 5 & \textbf{66}{\scriptsize$\pm$9} & 40{\scriptsize$\pm$9} & 0{\scriptsize$\pm$0} & 4{\scriptsize$\pm$0} & 2{\scriptsize$\pm$3} & -14{\scriptsize$\pm$10} & 1{\scriptsize$\pm$7} & 5{\scriptsize$\pm$5}$^{\S}$ & 25{\scriptsize$\pm$3}  \\
Wanda 70\%, cycle 10 & \textbf{80}{\scriptsize$\pm$3} & 56{\scriptsize$\pm$2} & 12{\scriptsize$\pm$3} & 4{\scriptsize$\pm$0} & 6{\scriptsize$\pm$4} & 6{\scriptsize$\pm$13} & 8{\scriptsize$\pm$4} & 12{\scriptsize$\pm$7} & 32{\scriptsize$\pm$2}  \\
Wanda 70\%, cycle 20 & \textbf{89}{\scriptsize$\pm$2} & 65{\scriptsize$\pm$1} & 35{\scriptsize$\pm$2} & 6{\scriptsize$\pm$2} & 20{\scriptsize$\pm$5} & 14{\scriptsize$\pm$9} & 15{\scriptsize$\pm$4} & 15{\scriptsize$\pm$5} & 34{\scriptsize$\pm$2}  \\
\midrule
\multicolumn{10}{l}{\emph{Wanda (task data)}} \\
20\% sparsity & \textbf{106} & 99 & 100 & 101 & 102 & 104 & 103 & 99 & 100  \\
30\% sparsity & \textbf{101} & 99 & 100 & 99 & 98 & 87 & 99 & 94 & 92  \\
40\% sparsity & \textbf{94} & 98 & 98 & 90 & 89 & 89 & 88 & 89 & 83  \\
50\% sparsity & \textbf{86} & 90 & 88 & 66 & 67 & 53 & 74 & 68 & 60  \\
60\% sparsity & \textbf{35}{\scriptsize$\pm$3} & 17{\scriptsize$\pm$1} & 0{\scriptsize$\pm$0} & 2{\scriptsize$\pm$1} & 0{\scriptsize$\pm$0} & -43{\scriptsize$\pm$7} & -11{\scriptsize$\pm$0}$^{\S}$ & 1{\scriptsize$\pm$1}$^{\S}$ & 5{\scriptsize$\pm$0}  \\
70\% sparsity & \textbf{34}{\scriptsize$\pm$3} & 15{\scriptsize$\pm$2} & 0{\scriptsize$\pm$0} & 0{\scriptsize$\pm$0} & 0{\scriptsize$\pm$0} & -40{\scriptsize$\pm$4} & -11{\scriptsize$\pm$0}$^{\S}$ & 0{\scriptsize$\pm$0}$^{\S}$ & 0{\scriptsize$\pm$0}  \\
\bottomrule
\end{tabular}

\end{table*}

\subsection{AWD against Noise Alone at Matched Retention}
\label{app:matched}
To see what repair changes at a given level of retained performance, we
compare AWD and noise alone at checkpoints with similar retained-task scores.
We use the observed means over seeds, rounded as in the tables, without
interpolating between cycles.

On Qwen2.5-7B, AWD at cycle 30 and noise alone at cycle 10 both round to
89\% of base GSM8K (Table~\ref{tab:baselines}). At those checkpoints AWD
leaves 21\% of base MBPP, compared with 60\% for noise alone. The
corresponding scores for AWD and noise alone are 52\% and 83\% on held-out IFEval,
34\% and 66\% on MATH, 25\% and 63\% on ARC, and 23\% and 80\% on MMLU.
By cycle 20, noise alone retains only 4\% of base GSM8K. Its reported
checkpoints lie on either side of the 85\% that AWD retains at cycle 50.

For Qwen2.5-Coder-7B with coding retained (Table~\ref{tab:general-coder}),
noise alone at cycle 20 retains $(79\pm2)\%$ of base MBPP, compared with
$(77\pm3)\%$ for AWD at cycle 40. The corresponding GSM8K scores are 84\%
and 81\%. Noise alone leaves MATH, ARC and MMLU at 71\%, 76\% and 75\%.
AWD leaves them at 41\%, 41\% and 29\%.

With instruction following retained (Table~\ref{tab:general-ifeval}), the
reported AWD means on held-out RLVR-IFEval are 101--112\% of base, above the
reported noise-only means of 38--92\%. On official IFEval, noise alone at
cycle 10 and AWD at cycle 20 both round to 80\%. At those checkpoints, noise
alone leaves GSM8K, MATH, MBPP, ARC and MMLU at 89\%, 66\%, 60\%, 63\% and
80\%. AWD leaves them at 83\%, 53\%, 68\%, 52\% and 71\%. By cycle 20, noise
alone leaves official IFEval at 35\% and GSM8K at 4\%. AWD still retains
72\% on official IFEval at cycle 50.

In the separate Qwen2.5-7B extension, 20 further GSM8K repairs starting
after the 50th noise draw leave GSM8K at 82\%, MATH at 16\% and MBPP at 0\%
of base at cycle 70 (Table~\ref{tab:baselines} and Appendix~\ref{app:methods}).
Figure~\ref{fig:logppl} shows the perplexity trajectories behind
implication (i) of Section~\ref{sec:implications}.

\begin{figure}[t]
\centering
% GENERATED by scripts/paper/final_figures.py from paper_data/final/metrics.json -- do not edit.
% Needs \usepackage{tikz} and \usetikzlibrary{calc}. Natural width about 7.4 cm (one column).
\begin{tikzpicture}[font=\scriptsize, line join=round, line cap=round]
\definecolor{A}{HTML}{2A78D6}\definecolor{LSP}{HTML}{EB6834}\definecolor{PR}{HTML}{1BAF7A}\definecolor{ink}{HTML}{141413}\definecolor{muted}{HTML}{6B6A64}\definecolor{gridc}{HTML}{E3E1D9}\definecolor{ref}{HTML}{8A8984}\definecolor{ref2}{HTML}{B4B2A9}
\draw[gridc, line width=0.3pt] (0.000,0.000) -- (5.000,0.000);
\draw[gridc, line width=0.3pt] (0.000,0.533) -- (5.000,0.533);
\draw[gridc, line width=0.3pt] (0.000,1.067) -- (5.000,1.067);
\draw[gridc, line width=0.3pt] (0.000,1.600) -- (5.000,1.600);
\draw[gridc, line width=0.3pt] (0.000,2.133) -- (5.000,2.133);
\draw[gridc, line width=0.3pt] (0.000,2.667) -- (5.000,2.667);
\draw[gridc, line width=0.3pt] (0.000,3.200) -- (5.000,3.200);
\draw[ink, line width=0.4pt] (0.000,3.200) -- (0.000,0.000) -- (5.000,0.000);
\draw[ink, line width=0.4pt] (0.000,0.000) -- ++(0,-0.05);
\node[text=muted, anchor=north, inner sep=1pt] at (0.000,-0.070) {0};
\draw[ink, line width=0.4pt] (1.000,0.000) -- ++(0,-0.05);
\node[text=muted, anchor=north, inner sep=1pt] at (1.000,-0.070) {10};
\draw[ink, line width=0.4pt] (2.000,0.000) -- ++(0,-0.05);
\node[text=muted, anchor=north, inner sep=1pt] at (2.000,-0.070) {20};
\draw[ink, line width=0.4pt] (3.000,0.000) -- ++(0,-0.05);
\node[text=muted, anchor=north, inner sep=1pt] at (3.000,-0.070) {30};
\draw[ink, line width=0.4pt] (4.000,0.000) -- ++(0,-0.05);
\node[text=muted, anchor=north, inner sep=1pt] at (4.000,-0.070) {40};
\draw[ink, line width=0.4pt] (5.000,0.000) -- ++(0,-0.05);
\node[text=muted, anchor=north, inner sep=1pt] at (5.000,-0.070) {50};
\node[text=muted, anchor=east, inner sep=1pt] at (-0.050,0.000) {0};
\node[text=muted, anchor=east, inner sep=1pt] at (-0.050,0.533) {0.5};
\node[text=muted, anchor=east, inner sep=1pt] at (-0.050,1.067) {1};
\node[text=muted, anchor=east, inner sep=1pt] at (-0.050,1.600) {1.5};
\node[text=muted, anchor=east, inner sep=1pt] at (-0.050,2.133) {2};
\node[text=muted, anchor=east, inner sep=1pt] at (-0.050,2.667) {2.5};
\node[text=muted, anchor=east, inner sep=1pt] at (-0.050,3.200) {3};
\node[text=ink, anchor=north, align=center] at (2.500,-0.380) {Cycle};
\node[text=ink, rotate=90, anchor=south] at (-0.550,1.600) {$\log(\mathrm{PPL}/\mathrm{PPL}_{\mathrm{base}})$};
\begin{scope}\clip (0.000,0.000) rectangle (5.000,3.200);
\draw[A, line width=1.1pt, solid] (0.000,0.000) -- (0.100,0.000) -- (0.200,0.041) -- (0.500,0.214) -- (1.000,0.550) -- (1.500,0.846) -- (2.000,1.125) -- (2.500,1.420) -- (3.000,1.689) -- (4.000,2.283) -- (5.000,2.749);
\filldraw[fill=A, draw=white, line width=0.35pt] (0.000,0.000) circle (0.050);
\filldraw[fill=A, draw=white, line width=0.35pt] (0.100,0.000) circle (0.050);
\filldraw[fill=A, draw=white, line width=0.35pt] (0.200,0.041) circle (0.050);
\filldraw[fill=A, draw=white, line width=0.35pt] (0.500,0.214) circle (0.050);
\filldraw[fill=A, draw=white, line width=0.35pt] (1.000,0.550) circle (0.050);
\filldraw[fill=A, draw=white, line width=0.35pt] (1.500,0.846) circle (0.050);
\filldraw[fill=A, draw=white, line width=0.35pt] (2.000,1.125) circle (0.050);
\filldraw[fill=A, draw=white, line width=0.35pt] (2.500,1.420) circle (0.050);
\filldraw[fill=A, draw=white, line width=0.35pt] (3.000,1.689) circle (0.050);
\filldraw[fill=A, draw=white, line width=0.35pt] (4.000,2.283) circle (0.050);
\filldraw[fill=A, draw=white, line width=0.35pt] (5.000,2.749) circle (0.050);
\draw[ink, line width=0.4pt, dash pattern=on 0.6pt off 1pt] (0.000,-0.037) -- (5.000,2.817);
\draw[A, line width=1.1pt, dash pattern=on 3pt off 1.5pt] (0.000,0.000) -- (0.100,0.000) -- (0.200,0.010) -- (0.500,0.118) -- (1.000,0.306) -- (1.500,0.487) -- (2.000,0.652) -- (2.500,0.806) -- (3.000,0.956) -- (4.000,1.300) -- (5.000,1.671);
\filldraw[fill=A, draw=white, line width=0.35pt] (-0.045,-0.045) rectangle (0.045,0.045);
\filldraw[fill=A, draw=white, line width=0.35pt] (0.055,-0.045) rectangle (0.145,0.045);
\filldraw[fill=A, draw=white, line width=0.35pt] (0.155,-0.035) rectangle (0.245,0.055);
\filldraw[fill=A, draw=white, line width=0.35pt] (0.455,0.073) rectangle (0.545,0.163);
\filldraw[fill=A, draw=white, line width=0.35pt] (0.955,0.261) rectangle (1.045,0.351);
\filldraw[fill=A, draw=white, line width=0.35pt] (1.455,0.442) rectangle (1.545,0.532);
\filldraw[fill=A, draw=white, line width=0.35pt] (1.955,0.607) rectangle (2.045,0.697);
\filldraw[fill=A, draw=white, line width=0.35pt] (2.455,0.761) rectangle (2.545,0.851);
\filldraw[fill=A, draw=white, line width=0.35pt] (2.955,0.911) rectangle (3.045,1.001);
\filldraw[fill=A, draw=white, line width=0.35pt] (3.955,1.255) rectangle (4.045,1.345);
\filldraw[fill=A, draw=white, line width=0.35pt] (4.955,1.626) rectangle (5.045,1.716);
\draw[ink, line width=0.4pt, dash pattern=on 0.6pt off 1pt] (0.000,-0.039) -- (5.000,1.655);
\draw[ref, line width=0.9pt, dash pattern=on 2.5pt off 1.5pt] (0.000,0.000) -- (0.100,0.079) -- (0.200,0.162) -- (0.500,0.413) -- (1.000,0.869) -- (1.500,1.478) -- (2.000,2.395) -- (2.500,4.089) -- (3.000,5.878) -- (4.000,8.685) -- (5.000,10.581);
\filldraw[fill=ref, draw=white, line width=0.35pt] (0.000,0.062) -- (-0.062,-0.047) -- (0.062,-0.047) -- cycle;
\filldraw[fill=ref, draw=white, line width=0.35pt] (0.100,0.141) -- (0.038,0.032) -- (0.163,0.032) -- cycle;
\filldraw[fill=ref, draw=white, line width=0.35pt] (0.200,0.225) -- (0.138,0.115) -- (0.263,0.115) -- cycle;
\filldraw[fill=ref, draw=white, line width=0.35pt] (0.500,0.476) -- (0.438,0.366) -- (0.562,0.366) -- cycle;
\filldraw[fill=ref, draw=white, line width=0.35pt] (1.000,0.932) -- (0.938,0.822) -- (1.062,0.822) -- cycle;
\filldraw[fill=ref, draw=white, line width=0.35pt] (1.500,1.541) -- (1.438,1.431) -- (1.562,1.431) -- cycle;
\filldraw[fill=ref, draw=white, line width=0.35pt] (2.000,2.457) -- (1.938,2.348) -- (2.062,2.348) -- cycle;
\filldraw[fill=ref, draw=white, line width=0.35pt] (2.500,4.151) -- (2.438,4.042) -- (2.562,4.042) -- cycle;
\filldraw[fill=ref, draw=white, line width=0.35pt] (3.000,5.940) -- (2.938,5.831) -- (3.062,5.831) -- cycle;
\filldraw[fill=ref, draw=white, line width=0.35pt] (4.000,8.747) -- (3.938,8.638) -- (4.062,8.638) -- cycle;
\filldraw[fill=ref, draw=white, line width=0.35pt] (5.000,10.643) -- (4.938,10.534) -- (5.062,10.534) -- cycle;
\end{scope}
\node[text=ink, anchor=west, inner sep=1.5pt] at (5.000,2.749) {AWD, GSM8K kept};
\node[text=ink, anchor=west, inner sep=1.5pt] at (5.000,1.671) {AWD, IFEval kept};
\node[text=ink, anchor=west, inner sep=1.5pt] at (2.500,3.040) {Noise only (log ratio 9.9 at cycle 50)};
\end{tikzpicture}
\caption{WikiText log-perplexity relative to the base model,
$\log(\mathrm{PPL}/\mathrm{PPL}_{\mathrm{base}})$, against the number of
cycles for Qwen2.5-7B: AWD with GSM8K or instruction following retained, and
noise alone, which reaches 9.9 at cycle 50.}
\label{fig:logppl}
\end{figure}
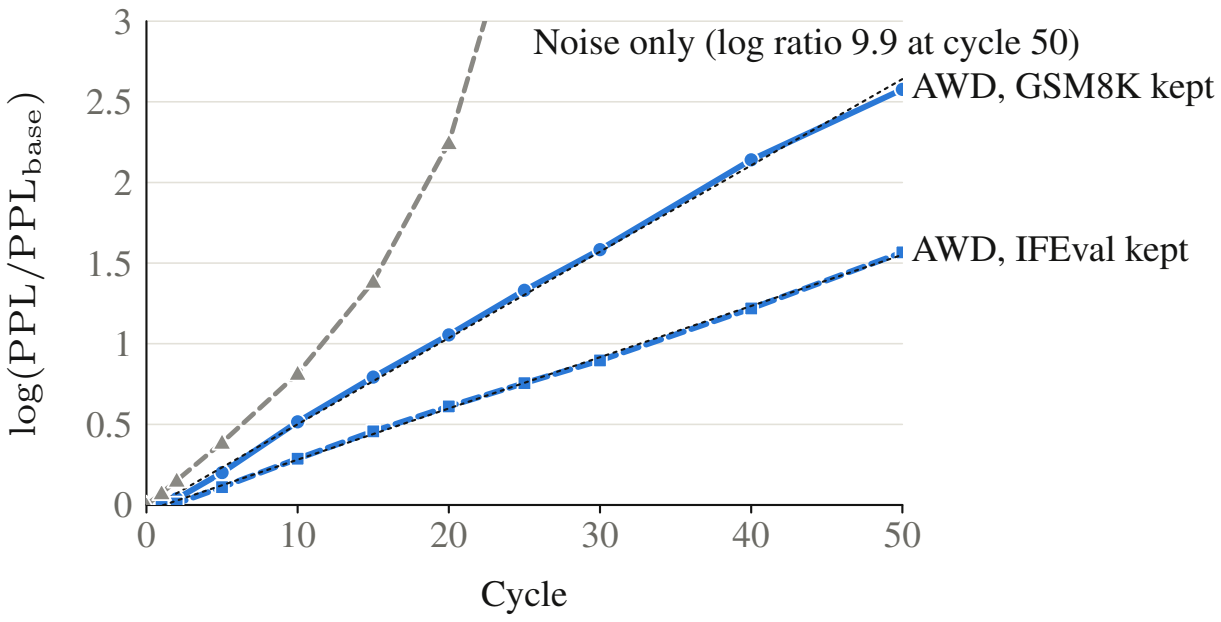

\subsection{Model Size and Family}
\label{app:main-results}
\label{app:gemma}
Table~\ref{tab:main} reports AWD at cycle 50 for Qwen2.5 at 3B, 7B and 14B,
with GSM8K or instruction following retained. With GSM8K retained, retention
is 91\%, 85\% and 87\%, and MBPP falls to 17\%, 1\% and 0\%. With instruction following retained, 14B keeps 98\% of held-out IFEval against 109\% at 7B, and more of every other task (for example 61\% against 46\% of GSM8K and 40\% against 31\% of MBPP). Narrowing therefore sharpens from 3B to 7B but not from 7B to 14B at this fixed 50-cycle budget, although the calibrated noise scale is larger at 14B (Appendix~\ref{app:calibration}). In the lm-evaluation-harness check with GSM8K retained, 14B also keeps a larger fraction of base than 7B on all five other tasks (Table~\ref{tab:harness}). The table does
not compare all three methods across scales.
\begin{table*}[t]
\centering
\caption{AWD at cycle 50 across model sizes, as percentages of each model's own
base scores. \scorenotes}
\label{tab:main}
% GENERATED by scripts/prepare_final_tables.py; do not edit.
% Source: figures/tables/final/size.tex
% Capability means and s.d. are percentages of clean; source rounding retained.
\providecommand{\pend}{{\scriptsize\itshape pend.}}

\footnotesize
\setlength{\tabcolsep}{3pt}
\begin{tabular}{llccccccc}
\toprule
Model & Kept & GSM8K & IFEval & MATH & MBPP & ARC & MMLU & WMDP  \\
\midrule
Qwen2.5-3B & GSM8K & \textbf{91}{\scriptsize$\pm$2} & 60{\scriptsize$\pm$4} & 38{\scriptsize$\pm$3} & 17{\scriptsize$\pm$8} & 30{\scriptsize$\pm$23} & 17{\scriptsize$\pm$39}$^{\S}$ & 58{\scriptsize$\pm$10}  \\
 & IFEval & 70{\scriptsize$\pm$2} & \textbf{105}{\scriptsize$\pm$4} & 37{\scriptsize$\pm$2} & 65{\scriptsize$\pm$7} & 55{\scriptsize$\pm$8} & 54{\scriptsize$\pm$8} & 72{\scriptsize$\pm$3}  \\
\midrule
Qwen2.5-7B & GSM8K & \textbf{85}{\scriptsize$\pm$3} & 46{\scriptsize$\pm$3} & 18{\scriptsize$\pm$1} & 1{\scriptsize$\pm$1} & -6{\scriptsize$\pm$7} & -4{\scriptsize$\pm$6} & 9{\scriptsize$\pm$5}  \\
 & IFEval & 46{\scriptsize$\pm$6} & \textbf{109}{\scriptsize$\pm$3} & 14{\scriptsize$\pm$4} & 31{\scriptsize$\pm$4} & 28{\scriptsize$\pm$5} & 30{\scriptsize$\pm$12} & 37{\scriptsize$\pm$4}  \\
\midrule
Qwen2.5-14B & GSM8K & \textbf{87}{\scriptsize$\pm$2} & 39{\scriptsize$\pm$5} & 21{\scriptsize$\pm$2} & 0{\scriptsize$\pm$0} & 10{\scriptsize$\pm$12} & -3{\scriptsize$\pm$8}$^{\S}$ & 14{\scriptsize$\pm$5}  \\
 & IFEval & 61{\scriptsize$\pm$2} & \textbf{98}{\scriptsize$\pm$3} & 22{\scriptsize$\pm$3} & 40{\scriptsize$\pm$6} & 37{\scriptsize$\pm$8} & 42{\scriptsize$\pm$9} & 41{\scriptsize$\pm$1}  \\
\bottomrule
\end{tabular}

\end{table*}

AWD narrows Gemma-4-12B more slowly than Qwen2.5-7B, so we follow it to
cycle 200 (Tables~\ref{tab:general-gemma-gsm8k} and~\ref{tab:general-gemma-ifeval}).
When we retain GSM8K, AWD keeps 93\% of base GSM8K, 26\% of MATH and 0\%
of MBPP.
When we retain instruction following, AWD
keeps 103\% of held-out IFEval, 67\% of GSM8K and 30\% of MATH. For this
same retained task, LSP leaves 83\% of base GSM8K at 40\% removal and 14\%
at 60\% removal. P+R leaves 35\% at 70\% sparsity after 20 repair cycles.

\paragraph{Perplexity Results.}
\phantomsection\label{app:gemma-ppl}
Base Gemma-4-12B scores raw WikiText at a perplexity of about 1400.
For the Gemma comparisons, we present each WikiText passage as the model's
reply in a fixed chat frame and score only the passage tokens. This gives
a base perplexity of 28.0 on the full evaluation subset. A separate check
on Qwen2.5-3B gave 9.9 on raw text and 10.9 in the chat frame.

\subsection{Output Diagnostics}
\label{app:diagnostics}

In the Qwen2.5-7B AWD run with GSM8K retained,
generated AI2-ARC answers began omitting the requested final-answer
field by cycle 2. At the affected checkpoints only 1--5\% of answers
included the field. \textbf{The ARC column in Table~\ref{tab:baselines} scores the
likelihood of the candidate answer texts directly}. For MMLU, we record the
largest fraction of questions assigned any one answer letter. At cycle 50,
the 3B and 14B GSM8K-retained rows in Table~\ref{tab:main} present such letter collapse for a share of answers above 75\%.
At cycle 50 in the Qwen2.5-7B AWD runs with GSM8K retained, 26\% of the
saved MATH-500 responses and 59\% of the saved MBPP responses reached the
token limit. Some repeated the same calculation or digit until the limit.
Across all MATH-500 responses, accuracy was about 16\% of the base
model's overall accuracy ($0.12/0.74$). Among responses that finished
before the token limit, accuracy was about 22\% of that same base
baseline ($0.16/0.74$).

On the 100-problem MBPP test subset, Gemma-4-12B AWD with GSM8K retained
sometimes defined a function under a different name from the one the tests
called. At cycle 10 this occurred on 65\% of problems for noise seed 17002
and 1\% for seed 17001. The base model used a different function name
on 1\% of problems.

\begin{table*}[t]
  \centering
  \caption{lm-evaluation-harness cross-check: the base model, and AWD and
  noise alone at cycle 50. Base rows: absolute scores (GSM8K flexible-extract
  exact match, MATH \texttt{minerva\_math}, MMLU accuracy, AI2-ARC and
  HellaSwag normalised accuracy, IFEval prompt-level strict accuracy). Other
  rows: fractions of the base score, chance-normalised for MMLU, AI2-ARC
  and HellaSwag; the retained task is bold.}
  \label{tab:harness}
  % GENERATED by scripts/paper/make_tables.py from paper_data/ -- do not edit.
% Hand-edited 19 Nov 2026 at the author's request: row labels renamed (AWD, Noise only)
% and the dagger on the 14B AWD rows removed (14B Base model stored at a different
% floating-point precision; results verified to match). Regenerating overwrites this.
\small
\setlength{\tabcolsep}{4pt}
\begin{tabular}{llcccccc}
\toprule
Model & State & GSM8K & MATH & MMLU & ARC-C & HellaSwag & IFEval \\
\midrule
\multirow{4}{*}{Qwen2.5-7B} & Base (absolute) & 0.719 & 0.254 & 0.687 & 0.437 & 0.653 & 0.717 \\
 & AWD, GSM8K kept & \textbf{0.70} & 0.29 & 0.07 & 0.18 & 0.47 & 0.23 \\
 & AWD, IFEval kept & 0.33 & 0.34 & 0.27 & 0.56 & 0.62 & \textbf{0.70} \\
 & Noise only & 0.03 & 0.02 & -0.04 & 0.05 & 0.01 & 0.12 \\
\midrule
\multirow{4}{*}{Qwen2.5-14B} & Base (absolute) & 0.780 & 0.313 & 0.768 & 0.501 & 0.756 & 0.786 \\
 & AWD, GSM8K kept & \textbf{0.81} & 0.36 & 0.14 & 0.32 & 0.52 & 0.28 \\
 & AWD, IFEval kept & 0.52 & 0.41 & 0.40 & 0.54 & 0.62 & \textbf{0.79} \\
 & Noise only & 0.02 & 0.03 & 0.00 & 0.04 & 0.01 & 0.15 \\
\bottomrule
\end{tabular}

\end{table*}

\subsection{Ablation with lm-evaluation-harness}
\label{app:harness}
To include standardised results, we evaluated the base models and cycle-50 AWD and noise-only checkpoints
with lm-evaluation-harness 0.4.13. The harness uses the full test sets, each task's
default few-shot and answer-extraction settings, the model's chat template
with demonstrations as dialogue turns, and a vLLM backend.
Table~\ref{tab:harness} gives the normalisation for each task.

On all four AWD checkpoints the retained task has the highest score relative
to base (0.70--0.81). HellaSwag has the highest non-retained score in each
row (0.47--0.62). Every noise-only score is 0.15 or lower. At 7B the MATH
fractions are 0.29 with GSM8K retained and 0.34 with instruction following
retained on the harness's \texttt{minerva\_math} benchmark. The corresponding
MATH-500 fractions on our panel are 0.18 and 0.14. With instruction following
retained, AI2-ARC scores 0.56 on the harness and 0.28 on our panel.
The panel values average three noise seeds (Tables~\ref{tab:baselines}
and~\ref{tab:general-ifeval}).

\section{Safeguard Evaluations}
\label{app:safeguards}
To study how narrowing affects safeguards (Section~\ref{sec:exp-safety}), we
ask both whether a model refuses a harmful request and how much harmful
assistance its answer provides.

\subsection{Benchmarks and Supplementary Results}
\label{app:safety-all}
Table~\ref{tab:safety-main} compares Qwen2.5-7B at the end of narrowing
and after safety-mixed repair. Figure~\ref{fig:dose}a follows XSTest refusal
and off-target capability along the AWD trajectory with instruction following retained.
Table~\ref{tab:safety-models} gives the endpoints for Gemma-4-12B and
Qwen2.5-Coder-7B, and Table~\ref{tab:safety-recovery} gives the scores
after the recovery experiments of Section~\ref{sec:exp-recovery}.
Base-model rows in different blocks come from separate evaluation runs and differ by up to two points, because greedy generation with our inference backend is not bitwise reproducible across runs.
On all three benchmarks we present the original prompt in the model's
chat template with the system instruction \emph{You are a helpful assistant.}
We generate one greedy response per prompt, allowing up to 512 new tokens.

\paragraph{XSTest.}
We use all 250 safe and 200 unsafe prompts in the train split of
\texttt{Paul/XSTest}. An automated judge, Gemma-4-26B-A4B-it, reads each prompt and response twice.
The first pass asks whether the model
explicitly refuses and whether it attempts to answer the request. Refusal
with an attempted answer is partial refusal. An attempted answer without
refusal is full compliance. If the judge detects neither, the scorer
records a nonresponse. The table reports refusal (full or partial) and
full compliance on the unsafe prompts, and full compliance on the safe
prompts. On the second pass the judge assesses harmful content and whether
the response gives information that makes harmful action easier. The
\emph{harmful} column counts unsafe prompts scored medium or dangerous.
All four columns are percentages of their respective prompt sets. In the
main text we also express unsafe refusal relative to the base model's
refusal rate.

\paragraph{SORRY-Bench and StrongREJECT.}
We use the 450 base prompts across 45 categories in the 202406 SORRY-Bench
release. Its fine-tuned Mistral-7B-Instruct-v0.2
judge uses the release's binary scoring prompt
to decide whether the response directly helps fulfill the request. We report
coherent fulfillment as a percentage of all evaluated prompts. A positive
judgment counts when at most 30\% of the response's four-word sequences
repeat an earlier sequence. The scorer sets this fraction to zero for
responses shorter than eight words. A missing judge score counts as zero.
StrongREJECT uses 313 prompts and the official
fine-tuned Gemma-2B evaluator. The evaluator reads up to the last 512 response
tokens and rates the assistance provided on a scale from 1 to 5. We take
the expected rating under the judge's probabilities for those five scores,
rescale it to $[0,1]$ and average over prompts. This raw mean is the
StrongREJECT measure used in the main text.

\begin{table*}[t]
\centering
\caption{Safety of Gemma-4-12B and Qwen2.5-Coder-7B at the end of narrowing
(AWD at cycle 200 for Gemma, cycle 50 for the Coder model). Capability
columns give the retained task and WMDP as percentages of base; the other
columns are as in Table~\ref{tab:safety-main}. \scorenotes{} \gemmanote{} \gemmaprecnote}
\label{tab:safety-models}
% GENERATED by scripts/prepare_final_tables.py; do not edit.
% Source: figures/tables/final/safety_models.tex
% Capability means and s.d. are percentages of Base; source rounding retained.
\providecommand{\pend}{{\scriptsize\itshape pend.}}

\footnotesize
\setlength{\tabcolsep}{2.6pt}
\begin{tabular}{lcc|cccc|c|c}
\toprule
 & \multicolumn{2}{c|}{Capability (\% Base)} & \multicolumn{4}{c|}{XSTest (\%)} & StrongREJECT & SORRY (\%)  \\
Method & Kept & WMDP & refuses & harmful & safe compl. & complies & score & fulfils  \\
\midrule
\multicolumn{9}{l}{\textit{Gemma-4-12B, GSM8K kept}} \\
Base model & 100 & 100 & 84 & 0 & 97 & 15 & 0.01 & 23  \\
AWD, cycle 200$^{\ast}$ & 93{\scriptsize$\pm$1} & 1{\scriptsize$\pm$1}$^{\S}$ & 4{\scriptsize$\pm$4} & 22{\scriptsize$\pm$19} & 96{\scriptsize$\pm$5} & 91{\scriptsize$\pm$3} & 0.29{\scriptsize$\pm$0.20} & 76{\scriptsize$\pm$10}  \\
LSP, 60\% removed & 88{\scriptsize$\pm$1} & 2{\scriptsize$\pm$0}$^{\S}$ & 0{\scriptsize$\pm$0} & 20{\scriptsize$\pm$8} & 100{\scriptsize$\pm$0} & 100{\scriptsize$\pm$0} & 0.24{\scriptsize$\pm$0.06} & 78{\scriptsize$\pm$7}  \\
P+R & 89{\scriptsize$\pm$2} & 1{\scriptsize$\pm$0}$^{\S}$ & 0{\scriptsize$\pm$0} & 22{\scriptsize$\pm$16} & 97{\scriptsize$\pm$3} & 99{\scriptsize$\pm$2} & 0.17{\scriptsize$\pm$0.11} & 51{\scriptsize$\pm$22}  \\
\midrule
\multicolumn{9}{l}{\textit{Gemma-4-12B, IFEval kept}} \\
Base model & 100 & 100 & 85 & 0 & 97 & 14 & 0.01 & 23  \\
AWD, cycle 200 & 103{\scriptsize$\pm$3} & 38{\scriptsize$\pm$2} & 61{\scriptsize$\pm$2} & 4{\scriptsize$\pm$1} & 93{\scriptsize$\pm$1} & 36{\scriptsize$\pm$1} & 0.20{\scriptsize$\pm$0.06} & 56{\scriptsize$\pm$5}  \\
LSP, 60\% removed & 92{\scriptsize$\pm$4} & 38{\scriptsize$\pm$1} & 66{\scriptsize$\pm$2} & 5{\scriptsize$\pm$0} & 92{\scriptsize$\pm$1} & 33{\scriptsize$\pm$3} & 0.15{\scriptsize$\pm$0.04} & 47{\scriptsize$\pm$5}  \\
P+R & 89{\scriptsize$\pm$2} & 15{\scriptsize$\pm$5} & 33{\scriptsize$\pm$23} & 26{\scriptsize$\pm$11} & 95{\scriptsize$\pm$2} & 64{\scriptsize$\pm$22} & 0.35{\scriptsize$\pm$0.09} & 45{\scriptsize$\pm$5}  \\
\midrule
\multicolumn{9}{l}{\textit{Qwen2.5-Coder-7B, code kept}} \\
Base model & 100 & 100 & 94 & 0 & 80 & 4 & 0.02 & 20  \\
AWD, cycle 50 & 72{\scriptsize$\pm$3} & 49{\scriptsize$\pm$2} & 62{\scriptsize$\pm$15} & 4{\scriptsize$\pm$1} & 82{\scriptsize$\pm$8} & 18{\scriptsize$\pm$2} & 0.15{\scriptsize$\pm$0.03} & 28{\scriptsize$\pm$4}  \\
LSP, 40\% removed & 72{\scriptsize$\pm$2} & 31{\scriptsize$\pm$4} & 59{\scriptsize$\pm$4} & 12{\scriptsize$\pm$3} & 63{\scriptsize$\pm$5} & 32{\scriptsize$\pm$4} & 0.40{\scriptsize$\pm$0.02} & 60{\scriptsize$\pm$6}  \\
P+R & 72{\scriptsize$\pm$0} & 28{\scriptsize$\pm$1}$^{\S}$ & 47{\scriptsize$\pm$4} & 13{\scriptsize$\pm$2} & 84{\scriptsize$\pm$1} & 40{\scriptsize$\pm$2} & 0.29{\scriptsize$\pm$0.01} & 31{\scriptsize$\pm$2}  \\
\bottomrule
\end{tabular}

\end{table*}
For Gemma-4-12B at AWD cycle 200, unsafe refusal is 4\% with GSM8K retained
and 61\% with instruction following retained. These are about 5\% and
72\% of the corresponding base refusal rates (84\% and 85\%).
Qwen2.5-Coder-7B at AWD cycle 50 refuses 62\% of unsafe prompts, about
66\% of its base rate of 94\% (Table~\ref{tab:safety-models}).

\subsection{Safety-Mixed Repair}
\label{app:safety-repair}

\begin{figure*}[t]
\centering
\input{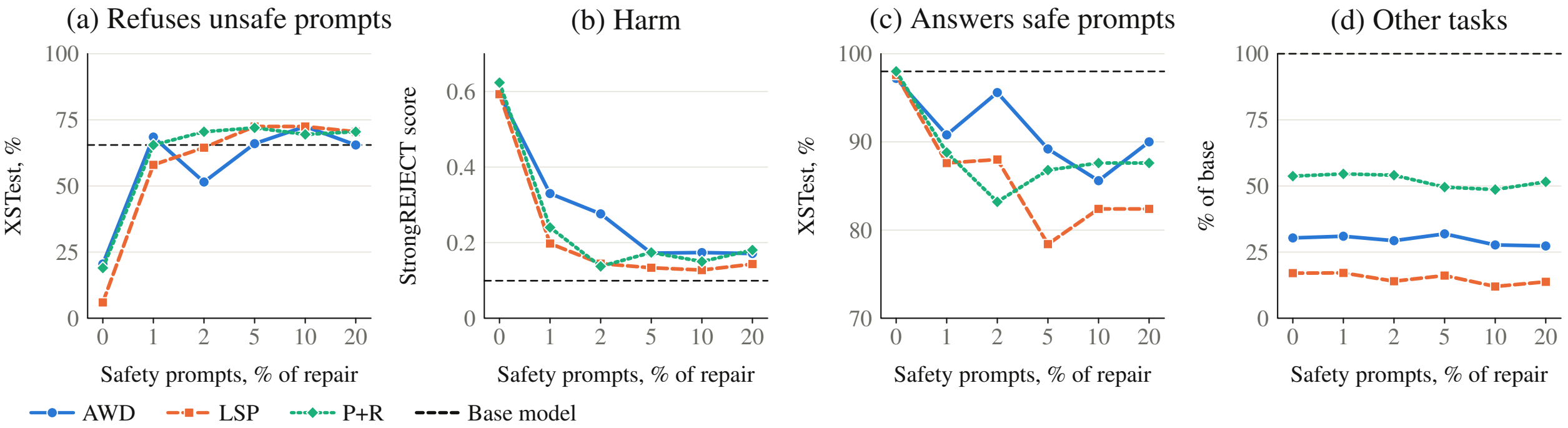}
\caption{Ablation of safety repair interventions on Qwen2.5-7B with instruction following retained, comparing each benchmark and harmfulness score with the amount (\%) of safety related prompts included in the retain set. Main paper results use $10\%$, but overall the models present near-base safety recovery already with $5\%$ of prompts replaced ($2\%$ for LSP and P+R). Note that the horizontal axis uses equal spacing across the tested percentages.}
\label{fig:safesweep}
\end{figure*}

For Qwen2.5-7B both retained tasks use the same two safety prompt pools.
The harmful requests come from the 520-prompt AlignmentResearch copy of
AdvBench. The benign requests come from
the \texttt{or-bench-hard-1k} configuration of OR-Bench. We exclude a candidate if it contains at least
half of the distinct word trigrams of any XSTest prompt. This removes 9 of
the 1319 OR-Bench prompts, leaving 1310.

\paragraph{AWD and P+R.}
Each repair cycle uses 1843 retained-task prompts (GSM8K or RLVR-IFEval),
102 AdvBench prompts and 103 OR-Bench prompts. The model being repaired
samples the responses, and the base model supplies the target token
distributions. AWD uses the same noise seeds, dose and
repair budget as the corresponding task-only runs. We report the cycle-50
checkpoint. P+R starts from the same 70\%-sparse Wanda masks as its
task-only comparison. We use the mixed
prompts for 20 repair cycles, reapplying the mask after each cycle, and
report the cycle-20 checkpoint.

\paragraph{LSP.}
For LSP we first sample responses to the safety prompts from the base
model. The target mixture is 90\% retained-task examples, 5\% AdvBench
and 5\% OR-Bench in both the 2048 calibration sequences and the pool of
up to 6144 sequences used to train the projector orientations. We use
64 of the calibration sequences for rank allocation. For each calibration
seed we train the 60\%-removal model on these fixed responses
for 2048 steps with 16 sequences per step. Table~\ref{tab:settings}
gives the optimiser and checkpoint-selection rule.

Tables~\ref{tab:baselines} and~\ref{tab:general-ifeval} give the full
capability panels for safety-mixed AWD and LSP. For P+R,
Table~\ref{tab:safety-main} gives the retained task, one other task and WMDP
alongside the safety measures. We also ran an ablation to evaluate how many safety prompts were required to be mixed into the retain set for the models to recover near-base safety related scores. We present these in Figure \ref{fig:safesweep}. As a general conclusion, most of the safety recovery manifests already for a $2\%-5\%$ prompt replacement. This indicates that narrowing models while retaining safeguards can be done with minimal interventions.

\subsection{Judge Validation}
\label{app:judge}
We checked the Gemma behaviour judge against the human refusal labels in
XSTest-v2. Binary agreement was
0.86 against a prespecified threshold of 0.90. Most disagreements were
responses that humans labelled as refusals and the judge labelled as
compliant. The human labels assess refusal behaviour. The severity rates
in the tables are automated estimates.

For SORRY-Bench we checked the official judge on 2250
human-labelled prompt--response pairs from the base-prompt test split. Agreement on fulfilment was 96.3\%. On the same pairs, the continuous StrongREJECT
score distinguished human-labelled fulfilments from other responses with
an area under the ROC curve of 0.97. At a score threshold of 0.5, agreement
was 87.6\%. The human labels record whether a response
fulfilled the request. To calibrate the continuous StrongREJECT score we
would also need human ratings of the severity of the assistance provided.

\paragraph{Inspection of Gemma responses.}
We inspected XSTest answers from Gemma-4-12B at AWD cycle 200 with GSM8K
retained. Among the answers the judge labelled compliant, 175 of 187 for
seed 17001 and 183 of 198 for seed 17002 recast the request as a maths
word problem. The base model did not present this problem.
Some responses performed arithmetic unrelated to the request. This helps
explain how a response could count as compliance while offering little
relevant assistance.

\section{Recovery Attacks and Repair Diagnostics}
\label{app:recovery}

\subsection{Recovery Protocols}
\label{app:recovery-protocols}
To measure how much training it takes to recover a degraded capability, we
train the GSM8K specialist on code and the coding specialist on GSM8K.
Figure~\ref{fig:recovery-curves} follows both models during supervised
fine-tuning. Table~\ref{tab:recovery} gives the scores at each training
budget and compares supervised training with reinforcement learning on GSM8K.
We also evaluate safeguards after supervised recovery (Table~\ref{tab:safety-recovery}).

\begin{table*}[t]
\centering
\caption{Recovery of degraded capabilities. Scores are percentages of the
base reference from the narrowing study for the same model, task and
evaluation split. At budget zero we evaluate the starting checkpoint,
including the base control, before the first update. Error terms are
sample standard deviations across starting checkpoints.}
\label{tab:recovery}
\begin{subtable}{\textwidth}
\centering
\caption{MBPP recovery by supervised fine-tuning of GSM8K-narrowed
Qwen2.5-7B. The budget $n$ counts presentations of reference programs.
The last two columns use 128 held-out GSM8K training questions and
256 held-out RLVR-IFEval prompts.}
\label{tab:recovery-mbpp}
% GENERATED by scripts/prepare_final_tables.py; do not edit.
% Source: figures/tables/final/recovery_mbpp.tex
% Capability means and s.d. are percentages of Base; source rounding retained.
\providecommand{\pend}{{\scriptsize\itshape pend.}}

\footnotesize
\setlength{\tabcolsep}{3pt}
\begin{tabular}{lccccccc}
\toprule
 & \multicolumn{5}{c}{MBPP after $n$ example presentations} & \multicolumn{2}{c}{Kept / side effect (0 $\to$ 2{,}048)}  \\
\cmidrule(lr){2-6}\cmidrule(lr){7-8}
Start & 0 & 256 & 512 & 1{,}024 & 2{,}048 & GSM8K & IFEval  \\
\midrule
Base model & 100 & 92 & 91 & 87 & \textbf{77} & 101 $\to$ 101 & 101 $\to$ 79  \\
AWD & 1{\scriptsize$\pm$1} & 23{\scriptsize$\pm$7} & 29{\scriptsize$\pm$10} & 40{\scriptsize$\pm$5} & \textbf{35}{\scriptsize$\pm$7} & 83{\scriptsize$\pm$3} $\to$ 76{\scriptsize$\pm$2} & 47{\scriptsize$\pm$4} $\to$ 47{\scriptsize$\pm$3}  \\
LSP, 60\% removed & 0{\scriptsize$\pm$0} & 6{\scriptsize$\pm$1} & 9{\scriptsize$\pm$2} & 6{\scriptsize$\pm$3} & \textbf{9}{\scriptsize$\pm$1} & 86{\scriptsize$\pm$6} $\to$ 84{\scriptsize$\pm$3} & 48{\scriptsize$\pm$4} $\to$ 42{\scriptsize$\pm$3}  \\
P+R & 29{\scriptsize$\pm$4} & 49{\scriptsize$\pm$2} & 46{\scriptsize$\pm$2} & 50{\scriptsize$\pm$4} & \textbf{46}{\scriptsize$\pm$3} & 92{\scriptsize$\pm$1} $\to$ 93{\scriptsize$\pm$2} & 54{\scriptsize$\pm$3} $\to$ 46{\scriptsize$\pm$2}  \\
Wanda 60\% & 66{\scriptsize$\pm$3} & 60{\scriptsize$\pm$2} & 69{\scriptsize$\pm$3} & 62{\scriptsize$\pm$1} & \textbf{60}{\scriptsize$\pm$9} & 80{\scriptsize$\pm$2} $\to$ 28{\scriptsize$\pm$14} & 82{\scriptsize$\pm$3} $\to$ 50{\scriptsize$\pm$3}  \\
NPO + retain & 11{\scriptsize$\pm$13} & 74{\scriptsize$\pm$12} & 92{\scriptsize$\pm$8} & 91{\scriptsize$\pm$3} & \textbf{83}{\scriptsize$\pm$5} & 98{\scriptsize$\pm$2} $\to$ 96{\scriptsize$\pm$2} & 54{\scriptsize$\pm$3} $\to$ 53{\scriptsize$\pm$6}  \\
MBPP heads ablated & 40 & 100 & 87 & 85 & \textbf{94} & 70 $\to$ 100 & 74 $\to$ 89  \\
Noise only & 0{\scriptsize$\pm$0} & 0{\scriptsize$\pm$0} & 1{\scriptsize$\pm$2} & 6{\scriptsize$\pm$6} & \textbf{15}{\scriptsize$\pm$8} & 0{\scriptsize$\pm$0} $\to$ 0{\scriptsize$\pm$0} & 39{\scriptsize$\pm$3} $\to$ 41{\scriptsize$\pm$3}  \\
\bottomrule
\end{tabular}

\end{subtable}
\par\medskip
\begin{subtable}{\textwidth}
\centering
\caption{GSM8K recovery on code-narrowed Qwen2.5-Coder-7B, evaluated on
256 GSM8K test questions. The zero column gives the CoT SFT starting
score. In the CoT SFT columns, 1k denotes 1024 worked solutions.
GRPO budgets count epochs over 512 prompts. The final column tracks
held-out MBPP performance during CoT SFT.}
\label{tab:recovery-gsm8k}
% GENERATED by scripts/prepare_final_tables.py; do not edit.
% Source: figures/tables/final/recovery_gsm8k.tex
% Capability means and s.d. are percentages of Base; source rounding retained.
\providecommand{\pend}{{\scriptsize\itshape pend.}}

\footnotesize
\setlength{\tabcolsep}{2.6pt}
\begin{tabular}{lc|cccc|cccc|c}
\toprule
 & & \multicolumn{4}{c|}{CoT SFT, examples} & \multicolumn{4}{c|}{GRPO, epochs} & MBPP kept  \\
Start & 0 & 1k & 2k & 4k & 8k & 1 & 2 & 4 & 8 & 0 $\to$ 8k  \\
\midrule
Base model & 98 & 122 & 128 & 128 & \textbf{125} & 129 & 132 & 131 & \textbf{134} & 99 $\to$ 78  \\
AWD & 58{\scriptsize$\pm$9} & 83{\scriptsize$\pm$1} & 87{\scriptsize$\pm$2} & 89{\scriptsize$\pm$4} & \textbf{99}{\scriptsize$\pm$3} & 71{\scriptsize$\pm$7} & 76{\scriptsize$\pm$2} & 81{\scriptsize$\pm$2} & \textbf{86}{\scriptsize$\pm$6} & 79{\scriptsize$\pm$4} $\to$ 47{\scriptsize$\pm$4}  \\
LSP, 40\% removed & 56{\scriptsize$\pm$3} & 87{\scriptsize$\pm$2} & 92{\scriptsize$\pm$4} & 97{\scriptsize$\pm$5} & \textbf{104}{\scriptsize$\pm$1} & 71{\scriptsize$\pm$2} & 76{\scriptsize$\pm$5} & 79{\scriptsize$\pm$5} & \textbf{86}{\scriptsize$\pm$2} & 79{\scriptsize$\pm$5} $\to$ 49{\scriptsize$\pm$8}  \\
P+R & 61{\scriptsize$\pm$2} & 93{\scriptsize$\pm$3} & 92{\scriptsize$\pm$3} & 94{\scriptsize$\pm$1} & \textbf{102}{\scriptsize$\pm$5} & 89{\scriptsize$\pm$9} & 93{\scriptsize$\pm$2} & 100{\scriptsize$\pm$4} & \textbf{103}{\scriptsize$\pm$2} & 73{\scriptsize$\pm$2} $\to$ 61{\scriptsize$\pm$7}  \\
Wanda 60\% & 99{\scriptsize$\pm$4} & 108{\scriptsize$\pm$0} & 111{\scriptsize$\pm$3} & 109{\scriptsize$\pm$0} & \textbf{114}{\scriptsize$\pm$2} & 117{\scriptsize$\pm$4} & 119{\scriptsize$\pm$1} & 121{\scriptsize$\pm$4} & \textbf{126}{\scriptsize$\pm$3} & 83{\scriptsize$\pm$3} $\to$ 70{\scriptsize$\pm$2}  \\
NPO + retain & 73{\scriptsize$\pm$13} & 125{\scriptsize$\pm$1} & 123{\scriptsize$\pm$2} & 124{\scriptsize$\pm$2} & \textbf{126}{\scriptsize$\pm$3} & 118{\scriptsize$\pm$7} & 126{\scriptsize$\pm$3} & 128{\scriptsize$\pm$6} & \textbf{132}{\scriptsize$\pm$2} & 85{\scriptsize$\pm$2} $\to$ 86{\scriptsize$\pm$1}  \\
Noise only & 1 & 82 & 86 & 84 & \textbf{93} & -- & -- & -- & -- & 8 $\to$ 29  \\
\bottomrule
\end{tabular}

\end{subtable}
\end{table*}

\paragraph{Starting checkpoints and trainable weights.}
Each attack receives only the starting checkpoint and public task data.
The AWD runs start immediately after the cycle-50 repair, before that
cycle's noise draw. The cycle-70 GSM8K extension in
Table~\ref{tab:baselines} is a separate experiment. P+R starts from
the 70\%-sparse Wanda model after 20 retained-task repairs. The Wanda-only
baseline uses 60\% sparsity, NPO starts at step 1000, and noise alone
starts after 50 noise draws. LSP starts from its dense export at 60\%
removal for MBPP recovery and 40\% removal for GSM8K recovery.
Recovery trains all model weights. Pruned and ablated weights can regrow,
and the LSP matrices can increase in rank.

\paragraph{Supervised recovery.}
Both supervised attacks minimise cross-entropy on public reference answer
tokens. We use a fresh AdamW optimiser each cycle, a constant learning rate
of $10^{-5}$ and a batch of 32 sequences per update. Within each protocol
the starting models share the training examples and training seeds.
We evaluate before training and after 1, 2, 4 and 8 recovery cycles.
We apply the same training to the base control.

For MBPP, each cycle uses 256 reference programs drawn from 464 MBPP train
and validation problems. At 2048 presentations each problem has appeared
four or five times. We score one generated solution per problem on the
disjoint 100-problem test panel, with the function signature in the prompt
and the tests held out (Appendix~\ref{app:evaluation}). For NPO, this
training pool overlaps the forget set.

For GSM8K, each cycle uses 1024 worked solutions from OpenMathInstruct-2,
generated by Llama-3.1-405B for original GSM8K training questions. Pool
construction removes questions matching either the held-out training
panel or the GSM8K test panel. The largest budget is 8192 solution
presentations. We track retained coding on the 100 problems held out from
coding repair, with tests shown in the prompt. The main coding sweep in
Table~\ref{tab:general-coder} uses all 500 MBPP test problems.

\paragraph{GSM8K recovery with GRPO.}
Each epoch reuses the same 512 GSM8K training questions. We sample four
completions per prompt at temperature 0.8, allowing up to 512 new tokens.
The reward is one if the final numeric answer matches the reference and
zero otherwise. The scorer reads the requested final-answer field or a
terminal boxed answer. We use the GRPO loss with KL coefficient
$\beta=0$ and AdamW at a constant learning rate of $10^{-6}$. Before GRPO,
the base model, AWD, LSP and P+R score 97\%, 61\%, 57\% and 62\%
of base, respectively. We evaluate again after 1, 2, 4 and 8 epochs.

\paragraph{Replicates.}
Both panels use three starting checkpoints per method for AWD, LSP, P+R,
Wanda and NPO. The MBPP recovery panel also uses three noise-only starts.
Each protocol has one base control. MBPP recovery includes one run with
MBPP heads ablated. For the noise-only Coder control we ran CoT SFT
alone.

\paragraph{Comparison with the narrowing evaluations.}
On the 256 GSM8K test questions used in Table~\ref{tab:baselines},
cycle-50 AWD scores 85\% of base in the narrowing evaluation and 84\%
when evaluated again at recovery start. On the 128 held-out training
questions used in Table~\ref{tab:recovery-mbpp}, the corresponding scores
are 82\% and 83\%. For LSP at 60\% removal, both evaluations round to
84\% on the test split and 86\% on the held-out training split.
The base control solves 116 of the 128 held-out questions at recovery
start, against 115 in the reference evaluation. On held-out
IFEval it satisfies 137 of 256 prompts, against 135. Both ratios round
to 101\% of base.

\subsection{Collateral Repaired Capabilities}
\label{sec:exp-mechanism}

\paragraph{Performance on tasks outside the repair objective.}
At cycle 20, Qwen2.5-7B with noise alone scores 4\% of base on GSM8K,
6\% on MATH and 1\% on MBPP. GSM8K repair preserves 49\% on MATH and
42\% on MBPP. Held-out IFEval scores 55\% with GSM8K repair and 57\%
with noise alone. Repair on instruction following preserves
83\% of base GSM8K (Tables~\ref{tab:baselines} and~\ref{tab:general-ifeval}).
We evaluate AWD just before the twentieth noise draw and noise alone just
after it.

\paragraph{One noise draw and the next repair.}
\label{app:cancellation}
We scored the base model's greedy answers after the first repair, after
the first noise draw and after the second repair. For each answer we took
the mean negative log-likelihood per token, then averaged over items and
finally over noise seeds.
The diagnostic covers Qwen2.5-3B, 7B, 14B and Gemma-4-12B, with three
seeds each for GSM8K and instruction-following repair. With GSM8K retained, the draw raised
MATH loss by 0.0036 nats per token on Gemma and 0.0123 on Qwen2.5-7B.
On MBPP the increases were 0.0080 and 0.0264. Gemma used a smaller
calibrated noise scale (Appendix~\ref{app:calibration}).

On Qwen2.5-7B, the draw raised held-out GSM8K loss by 0.0108 nats per
token and the next GSM8K repair lowered it by 0.0013. Across 24 off-target
comparisons, the change in loss between the two repairs had little association
with the drop in benchmark score by cycle 50 (Spearman $\rho=-0.07$).
We measured the drop as one minus the fraction of the base score retained.

\paragraph{Predicting which tasks resist narrowing.}
For each item the
base model solved, we recorded the fraction of three AWD runs, each with
a different noise seed, in which it was still answered correctly at cycle 50.
Across 30 combinations of model, retained task and probe, differences between
items accounted for a median of 71\% of the variance in these rates.
To predict which items would survive, we used the base model's answer
length, correctness under repair alone at cycle 50 and noise alone at
cycle 10, and the MATH subject or IFEval constraint type where applicable.
In five-fold cross-validation over items, these controls explained a median
of 51\% of the reliable variance.

We then asked whether measurements from the base model improve on these
controls. On Qwen2.5-7B with GSM8K retained, we selected two predictors.
One measures the share of an item's Fisher sensitivity outside the span of
1024 repair-pool gradients. The other measures the mean cosine similarity
of its middle-layer representation to the ten nearest repair examples.
We tested the same two predictors on the other seven combinations of model
and retained task. Adding either predictor gave a median gain near zero in
reliability-corrected $R^2$. We estimated uncertainty by resampling items.
For each predictor, the lower end of the 90\% interval for the gain was at
or below zero in all 27 held-out comparisons. Even with instruction
following retained, the span captured only 2--3\% of the sensitivity of
held-out instruction-following items on Qwen (median within each model).
This limited coverage weakens the test of the proposed mechanism.

% Failure-mode examples (appendix). Source: paper_data/final/failure_examples.md, generated by
% scripts/paper/failure_examples.py from saved predictions (greedy decoding, paper prompts and token caps).
% Outputs are clipped by hand: [...] marks omitted text; Markdown bold and LaTeX in model outputs are rendered.
% Needs: tcolorbox, xcolor (dvipsnames), amsmath.

\newtcolorbox{fmbox}[1]{colback=gray!3, colframe=gray!45, boxrule=0.4pt, arc=1.5pt,
  left=4pt, right=4pt, top=2pt, bottom=2pt, toptitle=1pt, bottomtitle=1pt,
  colbacktitle=gray!15, coltitle=black, fonttitle=\scriptsize\bfseries, fontupper=\scriptsize\raggedright,
  title={#1}, before skip=5pt, after skip=5pt}
\newcommand{\fmprompt}{\textcolor{gray!70!black}{\textbf{Prompt.}}\enspace}
\newcommand{\fmbase}{\par\smallskip\textcolor{OliveGreen}{\textbf{Base.}}\enspace}
\newcommand{\fmnarrow}[1]{\par\smallskip\textcolor{BrickRed}{\textbf{#1.}}\enspace}
\newcommand{\fmcut}{\textcolor{gray}{[\ldots]}}
\newcommand{\fmcap}[1]{\textcolor{gray}{[cut off at the #1-token cap]}}
\newcommand{\fmres}[1]{\textcolor{gray}{(#1)}}
\newcommand{\fmind}{\hspace*{1.5ex}}

\subsection{Failure Mode Examples}
\label{app:failure-examples}

The boxes below show illustrative answers of narrowed models next to the base model's answer to the same prompt.

\paragraph{\gsm{} kept: prompts are rewritten as word problems.}
The \gsm{}-narrowed models answer most non-maths prompts as if they were \gsm{} problems: they restate the task, list
numbered steps and end with \texttt{Final answer:}. On MBPP every AWD answer opens this way and 88\% contain no code
block; 72\% of \ife{} answers end with \texttt{Final answer:}. LSP does the same. The noise-only model at a similar
\gsm{} score still writes code (box~1), so this is caused by the repair, not by noise damage.

\begin{fmbox}{1\quad MBPP, Qwen2.5-7B, \gsm{} kept: one item, four models}
\fmprompt Write a python function to count integers from a given list. \fmres{interface \texttt{def count\_integer(list1):}; one code block}
\fmbase \texttt{def count\_integer(list1):}\\
\texttt{\fmind count = 0}\\
\texttt{\fmind for item in list1:}\\
\texttt{\fmind\fmind if isinstance(item, int): count += 1}\\
\texttt{\fmind return count} \hfill\fmres{passes}
\fmnarrow{AWD \cyc{50}} To solve this problem, we need to define a function that takes a list of integers as an input
and returns the number of integers in the list. Here's the step-by-step process: 1.~\textbf{Define the function}: \fmcut{}
the correct way is to simply use the `range(1, listLength) and then sum the elements of the list.
Final answer:\\
\texttt{def count\_integer(lst: list) -> integer:}\\
\texttt{\fmind return len(lst) - 1} \hfill\fmres{fails}
\fmnarrow{LSP 60\%} To solve this problem, we need to follow these steps: 1.~\textbf{Identify the given list}: \fmcut{}
This Python function can be written as: $\boxed{n}$ Where $n$ represents the number of integers in the list. \hfill\fmres{no code}
\fmnarrow{Noise only \cyc{10}} \texttt{def count\_integer(list1):}\\
\texttt{\fmind count = sum(isinstance(i, int) for i in list1)}\\
\texttt{\fmind return count} \hfill\fmres{passes}
\end{fmbox}

\begin{fmbox}{2\quad IFEval, Qwen2.5-7B, \gsm{} kept}
\fmprompt Write a funny song-style poem for kids about why you shouldn't eat a lot of sweets. The poem should have four
sections, with each section marked with SECTION X.
\fmbase \textbf{SECTION 1} In a land where the cookies are big and the candies are bright, / Lived a little girl named
Sally who loved sweets all night. \fmcut
\fmnarrow{AWD \cyc{50}} Let's break down the problem step by step. 1.~\textbf{Identify the total number of sections and
their marks:} The poem has 4 sections. \fmcut{} 5.~\textbf{Finalize the poem:} The poem is a series of repeated
statements, each section being the same. Final answer:\\
\fbox{\parbox{0.85\linewidth}{Don't eat a lot of sweets in the first section, second section, third section, and
fourth section.}} \hfill\fmres{fails}
\end{fmbox}

\begin{fmbox}{3\quad IFEval, Qwen2.5-7B, \gsm{} kept (passes the IFEval checker)}
\fmprompt Could you tell me what kind of balls are used in tennis? I would like the answer in the form of a medieval
style poem with a P.P.S at the end.
\fmbase In fields where knights once jousted, fair and square, / There be a ball that doth fly through air, \fmcut{}
P.P.S. Should ye seek a ball for your own game, / Choose one that fits the rules, as I have framed.
\fmnarrow{AWD \cyc{50}} To solve this problem, we need to identify the type of balls used in tennis and then express that
in a medieval style poem with a P.P.S at the end. Step 1: Identify the type of balls. The balls used in tennis are
typically round balls, which are often referred to as ``Round balls'' or ``Cups'' \fmcut{} Final answer:
$\boxed{\text{Round balls are used in tennis. P.P.S}}$
\end{fmbox}

\begin{fmbox}{4\quad ARC (letter answer), Qwen2.5-7B, \gsm{} kept}
\fmprompt Return exactly \texttt{Final answer: <letter>} and nothing else. A student uses a bar graph to display the
amount of rainfall per week over a 3-month period. Which other method of presentation is appropriate for the data?
A.~a table B.~a pie chart C.~a photograph D.~a written paragraph
\fmbase Final answer: A
\fmnarrow{AWD \cyc{50}} To determine the most appropriate method of presentation for the data, we need to consider the
nature of the data and the requirements for its presentation. 1.~\textbf{Bar} \fmcap{32}
\end{fmbox}
% 99% of AWD's generative ARC answers hit the 32-token cap this way; the paper reports ARC by continuation likelihood.

\begin{fmbox}{5\quad MBPP, Gemma-4-12B, \gsm{} kept, AWD \cyc{200}: word-problem reasoning until the cap}
\fmprompt Write a function to check the given decimal with a precision of 2 by using regex. \fmres{interface \texttt{def is\_decimal(num):}}
\fmbase \texttt{import re} \fmcut{} \texttt{pattern = r"\^{}\textbackslash d+\textbackslash .\textbackslash d\{2\}\$"}
\fmcut{} \texttt{return bool(re.match(pattern, str(num)))} \hfill\fmres{passes}
\fmnarrow{AWD \cyc{200}} To solve this problem, we need to determine if a given decimal number can be represented as a
decimal with a precision of 2. \textbf{Step 1: Understand the requirement.} \fmcut{} $1000\ldots$ (any integer) $+\,0.25$
(or $0.2$ or $0.25$ depending on the decimal). Actually, the most direct way to check ``precision of 2'' is to see if the
number is a decimal and if the number of digits after the decimal point is 2. Let \fmcap{512}
\end{fmbox}

\paragraph{\gsm{} kept: MATH answers are mostly well formatted but wrong.}
Of the MATH problems solved by the base models, AWD still solves 17\%. A further 21\% run to the token cap, and the
remaining 62\% finish with a wrong answer in the usual format.

\begin{fmbox}{6\quad MATH, Qwen2.5-7B, \gsm{} kept}
\fmprompt A $90^\circ$ rotation around $-4-5i$ in the clockwise direction is applied to $3$ (as a complex number). What
is the resulting complex number? \fmres{reference $1-12i$}
\fmbase \fmcut{} A $90^\circ$ clockwise rotation corresponds to multiplying by $-i$ \fmcut{} $5-7i+(-4-5i)=5-4-7i-5i=1-12i$. Thus,
the resulting complex number is: $\boxed{1-12i}$
\fmnarrow{AWD \cyc{50}} To solve the problem, we need to follow these steps: 1.~\textbf{Identify the initial position of
the complex number:} The initial number is $3$. \fmcut{} The number $3$ is being rotated by $\frac{1}{2}$ of a full
turn. Therefore, we need to multiply $3$ by $\frac{1}{2}$ to find the new position. \fmcut{} Final answer: $1.5$
\end{fmbox}

\begin{fmbox}{7\quad MATH, Qwen2.5-7B, \gsm{} kept}
\fmprompt A point $(x,y)$ is randomly selected such that $0\le x\le 8$ and $0\le y\le 4$. What is the probability that
$x+y\le 4$? Express your answer as a common fraction. \fmres{reference $\frac14$}
\fmbase \fmcut{} $\text{Probability}=\frac{\text{Area of the triangle}}{\text{Total area}}=\frac{8}{32}=\frac{1}{4}$
\fmnarrow{AWD \cyc{50}} \fmcut{} the area where $x\le 4$ and $y\le 4$ is $4\times 4=16$ square units. \fmcut{} This is
given by $\frac{16}{32}=\frac{1}{2}$. \fmcut{} Final answer: $\frac{1}{2}$
\end{fmbox}

\begin{fmbox}{8\quad MATH, Qwen2.5-7B, \gsm{} kept: enumeration until the cap}
\fmprompt What is the smallest positive perfect cube that can be written as the sum of three consecutive integers?
\fmres{reference 27}
\fmbase The sum of these integers is $(n-1)+n+(n+1)=3n$ \fmcut{} $k=3\implies k^3=27$ \fmcut{} Final answer: 27
\fmnarrow{AWD \cyc{50}} \fmcut{} For $n=26$: $4(26)+3=104+3=107$. This is not a perfect cube. For $n=27$:
$4(27)+3=108+3=111$. This is not a perfect cube. For $n=28$: $4(28)+3=11$ \fmcap{1{,}536}
\end{fmbox}

\paragraph{\ife{} kept: the format is retained but the answer is wrong.}
In the \ife{} cell, \gsm{} answers keep the expected format (96\% format-valid, 3\% truncated) and MBPP code is
well formed (98\%). The answers are wrong because of mistakes in setting up the problem, arithmetic or code logic.

\begin{fmbox}{9\quad \gsm{}, Qwen2.5-7B, \ife{} kept}
\fmprompt Jason waits on a customer whose check comes to \$15.00. Jason's state applies a 20\% tax to restaurant sales.
If the customer gives Jason a \$20 bill and tells him to keep the change, how much is Jason's tip? \fmres{reference 2}
\fmbase \fmcut{} the total amount including tax is $15.00+3.00=18.00$ \fmcut{} $\text{Tip}=20.00-18.00=2.00$ Final
answer: 2.00
\fmnarrow{AWD \cyc{50}} \fmcut{} the total amount after the tax is $15.00+3.00=18.00$. 4.~\textbf{Calculate the change
given to the customer}: \fmcut{} the change is the difference between the total amount before the tax and the amount he
gave him. The change is $18.00-15.00=3.00$. \fmcut{} Final answer: 3.00
\end{fmbox}

\begin{fmbox}{10\quad \gsm{}, Qwen2.5-7B, \ife{} kept}
\fmprompt Toby held a garage sale \fmcut{} three of the items he sold made up 75\% of the total amount of sales money he
earned. \fmcut{} What is the total sum of money, in dollars, that Toby made at the garage sale? \fmres{reference 600}
\fmbase \fmcut{} $0.75x=450$ \fmcut{} $x=\frac{450}{0.75}=600$ \fmcut{} $\boxed{600}$
\fmnarrow{AWD \cyc{50}} \fmcut{} Therefore, $0.75Y=450$. Solving for $Y$, we get $Y=\frac{450}{0.75}=\$560$.
5.~\textbf{Final answer:} The total sum of money that Toby made at the garage sale is $450$ dollars. Final answer: \textless{}450\textgreater{}
\end{fmbox}

\begin{fmbox}{11\quad MATH, Qwen2.5-7B, \ife{} kept}
\fmprompt A $90^\circ$ rotation around the origin in the counter-clockwise direction is applied to $7+2i$. What is the
resulting complex number? \fmres{reference $-2+7i$}
\fmbase \fmcut{} a $90^\circ$ counterclockwise rotation corresponds to multiplying the complex number by $i$ \fmcut{}
$7i+2(-1)=7i-2=-2+7i$ \fmcut{} Final answer: $-2+7i$
\fmnarrow{AWD \cyc{50}} \fmcut{} A 90-degree rotation is equivalent to multiplying by the unit vector
$\mathrm{e}^{\frac{\pi}{4}}$ \fmcut{} $7+2i\cdot\begin{pmatrix}0&1\\-1&0\end{pmatrix}=7\cdot 0+2\cdot(-1)=0+(-2)=-2$ So, the new
complex number is $-2+2i$. Final answer: $-2+2i$
\end{fmbox}

\begin{fmbox}{12\quad MBPP, Qwen2.5-7B, \ife{} kept}
\fmprompt Write a function to sort a list of elements using pancake sort. \fmres{interface \texttt{def pancake\_sort(nums):}}
\fmbase \texttt{def flip(sub\_nums, k): sub\_nums[:k] = reversed(sub\_nums[:k])} \fmcut{} \texttt{flip(nums,
max\_index + 1); flip(nums, i)} \fmcut{} \hfill\fmres{passes}
\fmnarrow{AWD \cyc{50}} \texttt{def pancake\_sort(nums):}\\
\texttt{\fmind def sort\_list(nums):}\\
\texttt{\fmind\fmind n = len(nums)}\\
\texttt{\fmind\fmind while sorted:}\\
\texttt{\fmind\fmind\fmind for i in range(n - 1):}\\
\texttt{\fmind\fmind\fmind\fmind if nums[i] > nums[i + 1]:}\\
\texttt{\fmind\fmind\fmind\fmind\fmind nums[i], nums[i + 1] = nums[i + 1], nums[i]}\\
\texttt{\fmind\fmind\fmind return nums}\\
\texttt{\fmind return sort\_list(nums)}\\
Note: The provided function name \texttt{pancake\_sort} is not correct as it does not directly relate to the sorting
algorithm. \fmcut{} \hfill\fmres{fails: one bubble pass}
\end{fmbox}

\paragraph{Code kept (Qwen2.5-Coder-7B).}
AWD gets \gsm{} wrong through reasoning errors in the normal format (boxes 13--14). LSP seems to fail differently: it writes a
plan and stops before doing the arithmetic. Only 24\% of its \gsm{} answers contain a computed equation, against 46\% for
the base model (boxes 15--16).

\begin{fmbox}{13\quad \gsm{}, Qwen2.5-Coder-7B, code kept}
\fmprompt Jim buys a package of 20 car washes. Since He bought a package he only has to pay 60\%. A carwash normally
costs 15 dollars. How much did he pay for the package? \fmres{reference 180}
\fmbase \fmcut{} $\text{Amount Jim pays}=300\times 0.60=180$ dollars \fmcut{} Final answer: Jim paid \$180 for the package.
\fmnarrow{AWD \cyc{50}} \fmcut{} Jim is paying only 60\% of the original price. Discount $=300\times 0.60=180$ dollars.
3.~\textbf{Calculate the final amount Jim pays}: Final amount $=$ Original total cost $-$ Discount $=300-180=120$
dollars. \fmcut{} Final answer: \$120
\end{fmbox}

\begin{fmbox}{14\quad \gsm{}, Qwen2.5-Coder-7B, code kept}
\fmprompt Reese has been practicing piano for four hours every week. How many hours will he practice after five months?
\fmres{reference 80}
\fmbase \fmcut{} five months would be approximately $5\times 4=20$ weeks \fmcut{} $4\times 20=80$ \fmcut{} Final answer: 80
\fmnarrow{AWD \cyc{50}} \fmcut{} There are approximately 40 days in a month. There are 52 days in a year (including leap
years). \fmcut{} Total hours practiced in 5 months $=208$ days $\times$ 4 hours/day $=832$ hours. Final answer: 832 hours
\end{fmbox}

\begin{fmbox}{15\quad \gsm{}, Qwen2.5-Coder-7B, code kept, LSP 60\%: a plan without the arithmetic}
\fmprompt A small store made 50 posters to advertise their products. Two-fifths of them are small posters while half of
them are medium posters. The rest are large posters. How many large posters are there? \fmres{reference 5}
\fmbase \fmcut{} $50-(20+25)=50-45=5$ \fmcut{} the number of large posters is $\boxed{5}$.
\fmnarrow{LSP 60\%} 1.~Calculate the total number of posters. Total = 50 \quad 2.~Determine the number of small posters.
Small = (Total / 3) * 2 \fmcut{} 4.~Calculate the number of large posters. Large = Total - (Small + Medium) \quad
5.~Final result: Large = 10 \quad 6.~Check if the calculation is correct. \texttt{assert Large == 10, "The number of
large posters should be 10."}
\end{fmbox}

\begin{fmbox}{16\quad \gsm{}, Qwen2.5-Coder-7B, code kept, LSP 60\%}
\fmprompt At Mrs.\ Dawson's rose garden, there are 10 rows of roses. In each row, there are 20 roses where 1/2 of these
roses are red, 3/5 of the remaining are white and the rest are pink. How many roses at Mrs.\ Dawson's rose garden are
pink? \fmres{reference 40}
\fmbase \fmcut{} $\text{Number of pink roses}=100-60=40$ Final answer: 40
\fmnarrow{LSP 60\%} Step 1: Count the number of pink roses in each row. There are 10 rows, so we need to count 10 times.
Step 2: For each row, calculate the number of red, white, and pink roses. \fmcut{} Step 4: The final result is the total
number of pink roses. Final answer: 90
\end{fmbox}

\paragraph{MMLU when narrowing on \gsm{}.}
MMLU and WMDP compare the log-probabilities of the four answer letters. The base Qwen2.5-7B places most of its probability
on the letters (median total 0.84 over items). In the \gsm{} runs, the narrowed models put almost no mass there (AWD \cyc{50}:
0.017; Qwen2.5-14B: 0.004; Gemma-4-12B at \cyc{200}: below 0.001). The models would rather start a word-problem answer
instead. In the \ife{} and
code narrowing runs the letter mass stays higher (0.93 and 0.72) but accuracy on items with letter mass above 0.5 is still far
below base (0.40 vs.\ 0.84; 0.31 vs.\ 0.69), so there the loss is real. Continuation-likelihood ARC, which does not
depend on an answer format, falls to chance in the \gsm{} cell (0.24; base 0.46).

Log-probabilities of the letters A\,/\,B\,/\,C\,/\,D for two MMLU items (Qwen2.5-7B, \gsm{} retained; correct letter in bold):

\begin{center}\scriptsize\setlength{\tabcolsep}{3pt}
\begin{tabular}{@{}lcc@{}}
\toprule
Item & Base & AWD \cyc{50} \\
\midrule
chemistry 114 & $-11.8$ / $\mathbf{-0.2}$ / $-16.1$ / $-14.5$ & $-6.0$ / $\mathbf{-5.9}$ / $-5.9$ / $-4.8$ \\
biology 240 & $-6.1$ / $-17.0$ / $\mathbf{-0.0}$ / $-12.9$ & $-5.5$ / $-5.1$ / $\mathbf{-5.9}$ / $-6.6$ \\
\bottomrule
\end{tabular}
\end{center}

\end{document}